\documentclass{article}

\usepackage{microtype,graphicx,booktabs,threeparttable,multirow}
\usepackage{hyperref}
\usepackage[preprint]{icml2027}
\usepackage{amsmath,amssymb,amsthm}
\newtheorem{proposition}{Proposition}
\hypersetup{pdfauthor={Anonymous},pdfcreator={LaTeX}}
\pdftrailerid{}

\newcommand{\msAnswerFlip}{0.10}

\newcommand{\msBudgetK}{20}
\newcommand{\msBudgetT}{5}
\newcommand{\msCaseDirect}{6.99}
\newcommand{\msCaseFinalMass}{0.99}
\newcommand{\msCaseGate}{3.63}
\newcommand{\msCaseInitialMass}{0.64}
\newcommand{\msCaseSecondMass}{0.93}
\newcommand{\msCaseStatic}{5.80}
\newcommand{\msCellMassThreshold}{0.90}
\newcommand{\msClearCap}{0.25}
\newcommand{\msClearFraction}{0.04}
\newcommand{\msConfidence}{95}
\newcommand{\msConfigN}{81}
\newcommand{\msConfigWins}{81}
\newcommand{\msCorrelatedSeverity}{0.30}
\newcommand{\msDropout}{0.15}
\newcommand{\msEigAcc}{54.5}
\newcommand{\msFineEastShift}{6}
\newcommand{\msFlipHigh}{40}
\newcommand{\msFlipLow}{20}
\newcommand{\msFlipMid}{30}
\newcommand{\msFourAcc}{49.5}
\newcommand{\msGateAcc}{57.0}

\newcommand{\msGateOff}{47.2}

\newcommand{\msGridDivisor}{1.5}
\newcommand{\msHolmWins}{64}
\newcommand{\msHumanAnswers}{1,600}
\newcommand{\msHumanCore}{40}

\newcommand{\msHumanKappa}{0.804}

\newcommand{\msImageErrors}{23}
\newcommand{\msImageProbe}{77}
\newcommand{\msIndoorBeta}{10.11}
\newcommand{\msIndoorBoth}{41.18}
\newcommand{\msIndoorClear}{39.15}
\newcommand{\msIndoorConfigs}{19}
\newcommand{\msIndoorFar}{3}
\newcommand{\msIndoorFrozen}{9.93}

\newcommand{\msIndoorNear}{1.5}
\newcommand{\msIndoorNoise}{0.2}
\newcommand{\msIndoorRadius}{1.5}

\newcommand{\msIndoorTestN}{542}
\newcommand{\msIndoorWidth}{0.20}

\newcommand{\msMetricErrors}{18}
\newcommand{\msNlN}{200}
\newcommand{\msNonzeroHigh}{95.6}
\newcommand{\msNonzeroLow}{77.4}

\newcommand{\msNpmCellR}{50.86}
\newcommand{\msNpmMedian}{5.657}

\newcommand{\msNuBase}{54.75}

\newcommand{\msNuFinal}{65.58}
\newcommand{\msNuOffBase}{14.69}
\newcommand{\msNuOffFinal}{37.23}
\newcommand{\msOffN}{125}
\newcommand{\msOutdoorFar}{18}
\newcommand{\msOutdoorMiddle}{10}
\newcommand{\msOutdoorNear}{5}
\newcommand{\msOutdoorNoise}{1.0}
\newcommand{\msOutdoorOld}{34}
\newcommand{\msOutdoorRadius}{5}
\newcommand{\msOutdoorWidth}{0.75}
\newcommand{\msOutsideEastMax}{54.20}
\newcommand{\msOutsideEastMin}{5.68}
\newcommand{\msOutsideNorthMax}{15.03}
\newcommand{\msOutsideNorthMin}{-21.98}
\newcommand{\msOutsideViewN}{4}
\newcommand{\msPandaConfigs}{28}

\newcommand{\msPandaSigma}{3.047}
\newcommand{\msPoseCount}{82,558}
\newcommand{\msProbeN}{100}
\newcommand{\msRlBayes}{48.0}
\newcommand{\msRlDelta}{9.00}
\newcommand{\msRlDirect}{17.5}
\newcommand{\msRlDistinct}{5}
\newcommand{\msRlHi}{14.25}
\newcommand{\msRlLo}{3.68}
\newcommand{\msRlOrigins}{138}
\newcommand{\msRlP}{0.00643}
\newcommand{\msSftDistinct}{8}

\newcommand{\msSigLevel}{0.05}

\newcommand{\msSwitchK}{3}
\newcommand{\msTextProbe}{42}

\newcommand{\msTrainN}{456}
\newcommand{\msViewRadius}{12}
\newcommand{\msWinsForty}{1}
\newcommand{\msWinsThirty}{4}
\newcommand{\msWinsTwenty}{5}

\newcommand{\censusNPMCellSize}{20}

\newcommand{\censusNPMPosesPerCell}{4}
\newcommand{\censusNPMAxisOffset}{4}

\newcommand{\censusIndoorFivePct}{95.59}
\newcommand{\censusIndoorTaskPct}{63.24}

\newcommand{\pSixBInBoundsN}{175}

\newcommand{\pSixBShiftCopyQEightN}{196}

\newcommand{\pSixCommonAstraDirectDelta}{15.71}

\newcommand{\pSixCommonGrpoDirectDelta}{31.11}

\newcommand{\pSixDivRateMax}{78.3}
\newcommand{\pSixDivRateMin}{51.6}
\newcommand{\pSixDivTotalRows}{14}
\newcommand{\pSixFullCopyAstra}{191}

\newcommand{\pSixFullCopyQThirtyTwo}{200}

\newcommand{\pSixHighConfMax}{52.9}
\newcommand{\pSixHighConfMin}{18.1}

\newcommand{\pSixKittiMatchedDelta}{1.48}

\newcommand{\pSixKittiN}{11,505}

\newcommand{\pSixKittiSameBroken}{294}
\newcommand{\pSixKittiSameDelta}{22.52}

\newcommand{\pSixKittiSameN}{8,039}

\newcommand{\pSixKittiSameRescued}{2,104}

\newcommand{\pSixNlMatchedBroken}{10}

\newcommand{\pSixNlMatchedP}{0.424}
\newcommand{\pSixNlMatchedRescued}{15}

\newcommand{\pSixNpmSameDelta}{59.49}

\newcommand{\pSixSthreeTestCenterHit}{183}
\newcommand{\pSixSthreeTestCtwofHit}{241}

\newcommand{\pSixSthreeTestOffDelta}{14.29}
\newcommand{\pSixSthreeTestOffHi}{20.91}
\newcommand{\pSixSthreeTestOffLo}{7.39}
\newcommand{\pSixSthreeTestOffP}{0.000135}
\newcommand{\pSixSthreeTestPersistAbsDelta}{5.35}
\newcommand{\pSixSthreeTestStaticHit}{214}

\newcommand{\pSixTrainDistinct}{118}

\newcommand{\pSevenUnique}{120}

\newcommand{\pSevenStepMatches}{278}
\newcommand{\pSevenStepCount}{318}

\newcommand{\pSevenPoolHighMiss}{12}
\newcommand{\pSevenPoolHighN}{47}

\newcommand{\pSevenPoolCellECE}{25.24}
\newcommand{\pSevenPoolPoseECE}{9.27}

\newcommand{\pSevenExtHighMiss}{5}
\newcommand{\pSevenExtHighN}{11}

\newcommand{\pSevenAuthorPairs}{120}
\newcommand{\pSevenExtAurcCell}{0.452}
\newcommand{\pSevenExtAurcBall}{0.337}

\newcommand{\contrastCoverage}{80}
\newcommand{\contrastStrictRadius}{3}
\newcommand{\contrastStrictRescued}{1,166}
\newcommand{\contrastStrictBroken}{821}
\newcommand{\contrastStrictNet}{345}

\newcommand{\contrastMissTotal}{86}
\newcommand{\contrastAbsent}{31}
\newcommand{\contrastWrong}{48}
\newcommand{\contrastWithin}{7}

\newcommand{\contrastRiskMin}{0.25}
\newcommand{\contrastRiskMax}{4.36}
\newcommand{\contrastHumanAurcCell}{0.272}
\newcommand{\contrastHumanAurcBall}{0.235}

\newcommand{\contrastcenterBase}{24.0}
\newcommand{\contrastcenterBall}{57.0}

\newcommand{\scarGrpoDecoder}{+30.5}
\newcommand{\scarGrpoPolicy}{+4.5}

\newcommand{\scarAstraPolicy}{+8.0}

\newcommand{\scarRep}{+4.5}

\newcommand{\scarSharedGrpoAllP}{0.188}

\newcommand{\scarSharedAstraAllP}{0.0259}

\newcommand{\scarGrpoFrozenSummaryHits}{82}

\newcommand{\scarGrpoFrozenSummaryGain}{+23.5}
\newcommand{\scarGrpoFrozenGeometryGain}{+7.0}

\newcommand{\scarGrpoFrozenAllAcc}{41.0}

\newcommand{\scarAstraFrozenDirectHits}{74}
\newcommand{\scarAstraFrozenSummaryHits}{94}
\newcommand{\scarAstraFrozenFullHits}{89}

\newcommand{\LearnerMinAll}{52.5}
\newcommand{\LearnerMaxAll}{55.5}

\newcommand{\reviewInBoundsHits}{171}
\newcommand{\reviewGRPODirectHits}{35}
\newcommand{\reviewGRPOBayesHits}{96}
\newcommand{\reviewFiveNet}{170}
\newcommand{\reviewPureHitGap}{0.63}

\newcommand{\reviewIndoorEigGap}{0.18}
\newcommand{\reviewNpmCellAurc}{0.359}
\newcommand{\reviewNpmBallAurc}{0.379}
\icmltitlerunning{Decoupling Question Selection from Coordinate Decoding in Language-Based 3D Localization}
\begin{document}
\twocolumn[
\icmltitle{Decoupling Question Selection from Coordinate Decoding\texorpdfstring{\\}{ }in Language-Based 3D Localization}
\begin{icmlauthorlist}
\icmlauthor{Shuhan Dong, Ruotong Xu, Zhenyu Li}{anon}
\end{icmlauthorlist}
\icmlaffiliation{anon}{Qilu University of Technology (Shandong Academy of Sciences)}
\icmlcorrespondingauthor{Zhenyu Li}{lizhenyu@qlu.edu.cn}
\icmlkeywords{language-based 3D localization, question selection, coordinate decoding, Bayesian decision theory}
\vskip 0.3in
]
\printAffiliationsAndNotice{}

\begin{abstract}
In language-based 3D localization, returning the center of the correct map cell often suffices for a hit.
This shortcut and differences in how systems decode coordinates from answers make it difficult to assess the value of follow-up questions.
To isolate the contribution of question selection, we hold retrieval fixed, replay identical dialogues across decoders, and compare questioning policies with a shared Bayesian decoder.
We propose Val-Gated C2F, a coarse-to-fine policy that first maximizes expected information gain and then maximizes the expected increase in hit probability.
In simulations across five benchmarks, C2F outperformed the static baseline on all 81 fixed retrieval rankings.
On 200 outdoor queries, a fine-tuned vision--language model predicted only five distinct local offsets.
Replaying its dialogues with Bayesian decoding raised five-meter accuracy from 17.5\% to 41.0\% using the same scene summaries and to 48.0\% with full map geometry.
Under the same prior and decoder, the difference between C2F and pure information gain was not statistically significant (57.0\% vs.\ 54.5\%, $p = 0.424$).
These results show that decoding alone can yield substantial gains.
Benchmarks should compare questioning policies with a common decoder and report accuracy separately for cases where predicting the cell center would fail.
\end{abstract}

\setlength{\dbltextfloatsep}{10pt plus 2pt minus 2pt}\setlength{\dblfloatsep}{8pt plus 1pt minus 1pt}\begingroup\setlength{\parskip}{3pt plus .5pt minus 1pt}
\section{Introduction}
\label{sec:intro}
Two people stand on opposite sides of a north--south wall at a street corner. Both describe the same trees and parked cars. A localizer can tell them apart by asking \emph{``Is the wall east of you?''} Yet if both stand within five meters of the same map cell center, it can score two hits at that threshold by returning the center twice. What does a hit tell us about the value of a question?

In language-based 3D localization, a speaker describes a scene and a system estimates where the speaker stands on a point-cloud map. Many systems first retrieve map cells and then predict a position in each cell~\citep{text2pos,text2loc,text2locpp}. When several places fit the description, the system can ask about nearby landmarks~\citep{langloc}. To assess what it learns, we need to know how well it could do before asking and how it uses the answers.

\begin{figure*}[t]
\centering
\includegraphics{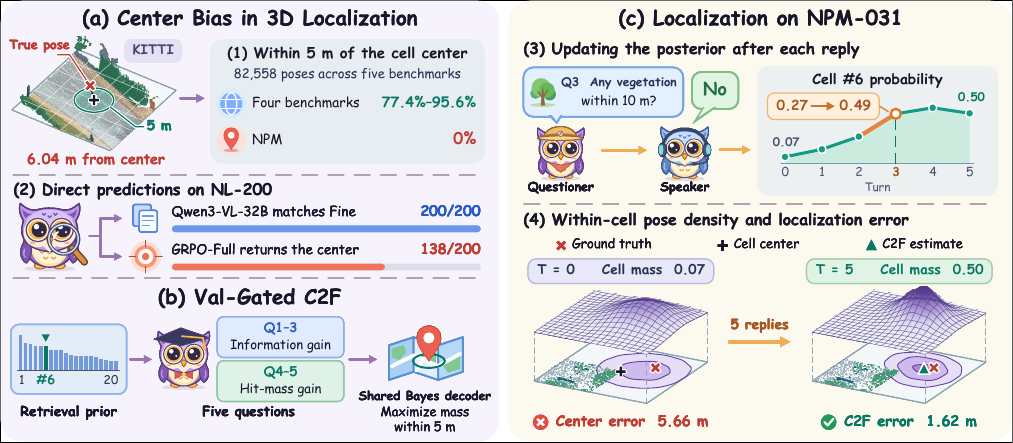}
\caption{(a)~The KITTI pose lies outside the \msOutdoorRadius~m circle around its cell center. Bars count Fine matches and origin predictions on NL-\msNlN{}. (b)~Val-Gated C2F switches from information gain to hit mass. (c)~For NPM-031, the curve tracks the posterior probability of candidate \#6. Surface height shows pose density conditional on that cell. The cell-center baseline has an error of 5.66~m versus 1.62~m for C2F.}
\label{fig:overview}
\end{figure*}
\begin{table*}[t]
\centering
\caption{Most poses lie within five meters of their cell center on four benchmarks, but none do on NPM. Each pose contributes once, using its horizontal distance to the center of its annotated cell. Pooled percentages weight poses. NM indicates that the five-domain census records domain medians only. Wins count positive changes in overall noisy localization accuracy on TEST, or Area 5 room-held-out VAL for S3DIS. NPM places 4 poses per 20~m tile at normalized coordinates $\{0.3,0.7\}^2$: all lie 5.657~m from center. On the same S3DIS poses, the center covers 520/544 (95.59\%) at 5~m and 344/544 (63.24\%) at the task radius of 1.5~m.}
\label{tab:b1-overview}
\footnotesize
\setlength{\tabcolsep}{3pt}
\renewcommand{\arraystretch}{1.08}
\begin{tabular}{@{}llrrrrrr@{}}
\toprule
Benchmark & Census & Cells & Poses & $\leq 5$ m (\%) & Median (m) & $>5$ m (\%) & C2F wins \\
\midrule
KITTI & All splits & 17,001 & 43,499 & 77.37 & 4.019 & 22.63 & \textbf{12/12} \\ 
NPM & All splits & 91 & 364 & 0.00 & 5.657 & 100.00 & \textbf{11/11} \\ 
nuScenes & All splits & 6,944 & 30,151 & 83.68 & 2.779 & 16.32 & \textbf{11/11} \\ 
S3DIS & Area 5 VAL & 68 & 544 & 95.59 & 1.223 & 4.41 & \textbf{19/19} \\ 
PandaSet & All splits & 779 & 8,000 & 88.31 & 2.698 & 11.69 & \textbf{28/28} \\ 
\midrule
Pooled & As above & 24,883 & 82,558 & 80.51 & NM & 19.49 & \textbf{81/81} \\ 
\bottomrule
\end{tabular}
\end{table*}

How often does the correct cell center suffice? We measure the distance from each of \msPoseCount{} positions to its annotated cell center (Table~\ref{tab:b1-overview}). On four of five benchmarks, \msNonzeroLow\% to \msNonzeroHigh\% of positions lie within five meters of the center. On NPM, none do. A baseline that returns the center finds the correct cell on \msNpmCellR\% of NPM queries yet fails to score a single hit.

A second difficulty arises when the decoder discards evidence from the replies. On \msNlN{} outdoor queries (NL-\msNlN{}), a fine-tuned vision--language model, GRPO-Full, predicted only five distinct offsets and returned the cell center \msRlOrigins{} times. In \msOffN{} cases, the speaker stood over five meters from the annotated cell center. We kept every question and reply fixed and changed how we decoded the answers. With only the scene summaries shown to the model, a Bayesian decoder raised five-meter accuracy from \msRlDirect\% to \scarGrpoFrozenAllAcc\%. Access to full map geometry raised it further to \msRlBayes\%.

\emph{How much does accuracy change when only the question selection policy changes?} We fix the ranking of \msBudgetK{} cells, the spatial prior, the reply model and the decoder (Fig.~\ref{fig:overview}). Each policy asks a stationary speaker five questions. After each reply, the decoder updates a joint distribution over cells and positions. It returns the point with the most posterior mass within the scoring radius.

Our coarse-to-fine policy, \emph{Val-Gated C2F}, uses validation accuracy to choose either the center or a learned position as the prior anchor. It asks three questions to maximize expected information gain. For each of the last two turns, it selects the question with the largest expected gain in hit probability, allowing the best prediction to vary with the reply. In the wall example, one prediction is optimal for both replies, so the question has zero value under this criterion.

With simulated replies, C2F outperforms the static baseline on all \msConfigWins{} fixed rankings. On NL-\msNlN{}, C2F scores \msGateAcc\% versus \msEigAcc\% for pure information gain under the same prior and decoder. It corrects \pSixNlMatchedRescued{} misses and loses \pSixNlMatchedBroken{} hits. The paired difference is not statistically significant ($p=\pSixNlMatchedP$).

We make three contributions.
\begin{itemize}
\setlength{\itemsep}{2pt plus 5pt}\setlength{\parskip}{0pt}\setlength{\topsep}{2pt}
\item \textbf{Benchmark analysis.} We bound the chance of a hit at the correct cell center and report accuracy separately where that center misses.
\item \textbf{Controlled evaluation.} We replay dialogues across decoders and compare policies with a common decoder. We also test C2F and pure information gain with replies from five map readers.
\item \textbf{Question selection.} We derive the late-turn criterion from one-step Bayes risk and show exactly when an informative question has zero value for localization.
\end{itemize}

\section{Related Work}
\label{sec:related}

\textbf{From retrieval to coordinates.}
Place recognition ranks regions of a map by how well they match a query. The sensors and the way a model pools local features both affect the ranking~\citep{li2025place,li2026a2gc}. A text query can leave two kinds of ambiguity. Many streets may have a tree next to a bench, and many points on one street may fit that description. Text2Pos first retrieves map cells, then matches phrases to objects in each cell and predicts an offset from each match~\citep{text2pos}. Text2Loc fuses text and submap features through cross-attention to predict a point directly~\citep{text2loc}. Text2Loc++ extends this approach to more varied descriptions~\citep{text2locpp}.

Other methods change how the system scores a match. They vary the negative examples used in training~\citep{mncl}, fuse text with point-cloud features~\citep{mambaplace,des4pos} or model partial matches with a Cauchy mixture~\citep{cmmloc}. PosEviLoc asks whether the spatial clues in a query can all hold at the same point in a cell~\citep{poseviloc}. SCAR checks the evidence at each predicted point and uses it to rerank the candidates~\citep{scar}. A change in rank can thus improve the final estimate even when the offset in each cell stays fixed. We hold the ranked list fixed when comparing question policies.

\textbf{Shortcuts in evaluation.}
A model can exploit a pattern in a benchmark to solve a task without using the intended evidence~\citep{geirhos2020}. In visual question answering, \citet{goyal2017} paired similar images for which the same question has different answers. This design tests how much a model relies on the wording alone. In localization, the geometry of the map lets us identify a shortcut before we run a model. For each query, we can check whether the center of the correct cell lies within the hit radius. We can then score a model on the cases in which the center misses. This split reveals how well it uses clues about where the speaker stands within a cell.

\textbf{Dialogue and spatial reasoning.}
ScanQA asks an agent to answer questions about a 3D scene. SQA3D also requires it to reason from a given point of view~\citep{scanqa,sqa3d}. Embodied agents can draw on memories of a scene or explore it to gather evidence for an answer~\citep{yang2025vsi,leo,openeqa,exploreconfident}. In dialogue localization the agent asks the questions. In the task of \citet{hahn-etal-2020-localization}, an observer can move while a partner locates them on a map. DiaLoc updates the estimate at each turn~\citep{dialoc}. DialogueVPR uses successive exchanges to refine the rank of candidate places~\citep{dialoguevpr}.

LangLoc scores indoor poses on a floor grid using object visibility, then asks targeted questions to update a Bayesian posterior~\citep{langloc}. We study what a reply contributes when the speaker stays in place. An answer can shift the estimate from one side of a street to the other without changing which cell ranks first. Cell recall alone misses this change. We replay the same dialogue across decoders to measure how accurately each recovers the position from those replies.

\textbf{Information and decision value.}
Active localization chooses actions that reduce uncertainty about a robot's pose~\citep{foxactive}. A common objective in Bayesian experimental design is the expected drop in entropy after an observation~\citep{lindley,chaloner1995,foster2019,houlsby2011}. The value of information also depends on what the agent can do with the answer and the cost of a wrong decision~\citep{howard1966,krause2009}. For a fixed hit radius, what matters is how much probability a single prediction can cover. For example, a reply can rule out half the points in a room even when one prediction already covers the entire room. Our late-turn rule evaluates each question by averaging the best hit probability over possible replies and subtracting its current value.
\par\endgroup

\section{Separating Question Selection and Decoding}
\label{sec:protocol}
A policy chooses the next question from the available landmarks and reply history. A decoder maps the resulting dialogue to a coordinate. In a decoder comparison, we replay the same transcript. In a policy comparison, each policy receives answers to its own questions from the same reply model.

\subsection{When Does the Cell Center Suffice?}
A hit requires horizontal error at most $R$. Let $d=\|X-\mathbf{c}_C\|_2$ be the distance from position $X$ to the center of its annotated cell $C$. Table~\ref{tab:b1-overview} uses five meters for KITTI-360, NPM3D, nuScenes and PandaSet~\citep{kitti360,npm3d,nuscenes,pandaset} and S3DIS Area~5 validation rooms~\citep{s3dis}. Task evaluation uses $R=\msOutdoorRadius$~m outdoors and $\msIndoorRadius$~m indoors.

\begin{proposition}[Hits at the correct cell center]\label{prop:center}
Let $r_1=\Pr(\hat C=C)$ be exact-cell recall and $\rho=\Pr(d\le R)$. For a policy that returns $\mathbf{c}_{\hat C}$, the probability $A_{\rm same}$ of selecting the correct cell and scoring a hit satisfies the sharp Fr\'echet bounds
\begin{equation}
\max(0,r_1+\rho-1)\le A_{\rm same}\le\min(r_1,\rho)
\label{eq:frechet}
\end{equation}
where $A_{\rm same}=\Pr(\hat C=C\ \wedge\ d\le R)$. On \emph{off-center} queries ($d>R$), the correct cell center always misses.
\end{proposition}

NPM places \censusNPMPosesPerCell{} positions per \censusNPMCellSize~m cell at offsets of $\pm\censusNPMAxisOffset$~m on each axis, all $\msNpmMedian$~m from the center. On S3DIS VAL, reducing $R$ from five to \msIndoorRadius~m lowers $\rho$ from \censusIndoorFivePct\% to \censusIndoorTaskPct\%. No audited position lies exactly at $d=R$. The bound counts only hits in which the reported cell is correct.

\textbf{Information available to the policy.}
Only the retriever reads the description. Policies receive calibrated scores, permuted IDs, cell widths, noisy landmarks and learned position estimates (Fine). We withhold scene IDs, $X$ and $C$ and test for leakage by replaying replies. Each turn selects an unused direction or distance question about the nearest instance of a landmark class. NL-\msNlN{} renders these questions in words. We perturb landmarks with Gaussian noise (\msOutdoorNoise~m outdoors, \msIndoorNoise~m indoors), drop them with probability \msDropout{} and replace a reply with a random alternative with probability \msAnswerFlip{}.

\subsection{Bayesian Decoding and Question Selection}
\label{sec:method}

\begin{table*}[t]
\centering
\caption{Five questions improve on the static anchor across frozen retrieval rankings. All and Off give overall and off-center hit rates (\%), at 5 m outdoors and 1.5 m indoors. Off uses a center offset of at least this radius (strictly greater on PandaSet). R@1 is exact-cell recall (\%). $\Delta$ is C2F minus Static Gated. $p_H$ uses a two-sided paired geographic-unit test with Holm correction across backbones within each domain. Both KITTI backbones have $p_B=2.29\!\times\!10^{-5}$ on the 20-block geographic subset. Des4Pos* denotes the independent reimplementation. Parentheses identify backbone checkpoints. }
\label{tab:backbones-main}
\setlength{\tabcolsep}{2.6pt}\renewcommand{\arraystretch}{1.04}
\begin{tabular*}{\textwidth}{@{\extracolsep{\fill}}llrrrrrrrr@{}}
\toprule
\multicolumn{10}{@{}l}{\textbf{A. Representative frozen backbones across five domains}} \\
\multirow{2}{*}{Split} & \multirow{2}{*}{Backbone} & \multicolumn{3}{c}{Static Gated} & \multicolumn{3}{c}{Val-Gated C2F} & \multirow{2}{*}{$\Delta$ (pp)} & \multirow{2}{*}{$p_H$} \\
\cmidrule(lr){3-5}\cmidrule(lr){6-8}
 &  & All & Off & R@1 & All & Off & R@1 &  &  \\
\midrule
KITTI TEST & Text2Loc++ SCAR & 60.54 & 46.74 & 47.99 & \textbf{77.10} & 68.26 & 60.50 & +16.56 & 1 \\ 
KITTI TEST & MNCL SCAR & 59.73 & 44.82 & 48.90 & \textbf{78.28} & 69.69 & 62.55 & +18.55 & 1 \\ 
NPM TEST & Text2Loc SCAR & 26.72 & 26.72 & 31.03 & \textbf{55.17} & 55.17 & 60.34 & +28.45 & 0.00153 \\ 
NPM TEST & Des4Pos* SCAR & 23.28 & 23.28 & 27.59 & \textbf{41.38} & 41.38 & 45.69 & +18.10 & 0.0101 \\ 
nuScenes TEST & Des4Pos* SCAR & 52.51 & 0.00 & 60.11 & \textbf{65.49} & 32.91 & 72.39 & +12.98 & $3.98\!\times\!10^{-26}$ \\ 
nuScenes TEST & Text2Loc SCAR & 54.75 & 14.69 & 62.18 & \textbf{65.58} & 37.23 & 72.89 & +10.83 & $1.20\!\times\!10^{-23}$ \\ 
S3DIS VAL & Text2Loc++ SCAR & 32.90 & 0.00 & 45.77 & \textbf{41.18} & 23.50 & 56.80 & +8.27 & 0.00546 \\ 
S3DIS VAL & Des4Pos* SCAR & 26.47 & 13.50 & 39.89 & \textbf{37.13} & 28.00 & 47.61 & +10.66 & $4.78\!\times\!10^{-5}$ \\ 
PandaSet TEST & Text2Loc (1) SCAR & 51.25 & 0.00 & 56.75 & \textbf{70.00} & 26.79 & 76.85 & +18.75 & $1.67\!\times\!10^{-6}$ \\ 
PandaSet TEST & PosEviLoc no-direction & 5.00 & 0.00 & 9.95 & \textbf{15.95} & 11.16 & 19.60 & +10.95 & $6.10\!\times\!10^{-5}$ \\ 
\bottomrule
\end{tabular*}\par\smallskip
\begin{tabular*}{\textwidth}{@{\extracolsep{\fill}}llrrrrrrrrrrrr@{}}
\toprule
\multicolumn{14}{@{}l}{\textbf{B. Four policies on matched domain anchors}} \\
\multirow{2}{*}{Split} & \multirow{2}{*}{Backbone} & \multicolumn{3}{c}{Static Gated} & \multicolumn{3}{c}{Cell} & \multicolumn{3}{c}{Center-prior EIG} & \multicolumn{3}{c}{Val-Gated C2F} \\
\cmidrule(lr){3-5}\cmidrule(lr){6-8}\cmidrule(lr){9-11}\cmidrule(lr){12-14}
 &  & All & Off & R@1 & All & Off & R@1 & All & Off & R@1 & All & Off & R@1 \\
\midrule
KITTI TEST & Text2Loc++ SCAR & 60.54 & 46.74 & 47.99 & 50.40 & 0.00 & 60.87 & 64.96 & 48.77 & 61.84 & \textbf{77.10} & 68.26 & 60.50 \\ 
NPM TEST & Text2Loc SCAR & 26.72 & 26.72 & 31.03 & 0.00 & 0.00 & 50.86 & 34.48 & 34.48 & 58.62 & \textbf{55.17} & 55.17 & 60.34 \\ 
nuScenes TEST & Des4Pos* SCAR & 52.51 & 0.00 & 60.11 & 62.62 & 0.00 & 71.88 & 65.07 & 32.36 & 72.17 & \textbf{65.49} & 32.91 & 72.39 \\ 
S3DIS VAL & Text2Loc++ SCAR & 32.90 & 0.00 & 45.77 & 34.93 & 0.00 & 49.45 & 40.62 & 26.50 & 55.15 & \textbf{41.18} & 23.50 & 56.80 \\ 
PandaSet TEST & Text2Loc (1) SCAR & 51.25 & 0.00 & 56.75 & 67.95 & 0.00 & 74.85 & 69.65 & 26.79 & 76.40 & \textbf{70.00} & 26.79 & 76.85 \\ 
\bottomrule
\end{tabular*}\par\smallskip

\end{table*}

\paragraph{Joint prior.}
Cell $i$ among the top $K=\msBudgetK$ has logit $u_i$, side length $s_i$ and feasible positions $\{\mathbf{g}_{im}\}_{m=1}^{M_i}$. We fit temperature $\tau$ by minimizing validation log loss when the pool contains $C$. Training displacements determine the spread $\sigma$ ($\msPandaSigma$~m on PandaSet). The anchor $\hat{\mathbf{a}}_i$ is the center unless Fine improves static validation accuracy. For state $z=(i,m)$, let $d_{im}=\|\mathbf{g}_{im}-\hat{\mathbf{a}}_i\|_2$. The prior is
\begin{equation}
 p_0(i,m)=
 \frac{e^{u_i/\tau}}{\sum_j e^{u_j/\tau}}
 \frac{e^{-d_{im}^2/(2\sigma^2)}}{\sum_{n=1}^{M_i} e^{-d_{in}^2/(2\sigma^2)}} .
 \label{eq:prior}
\end{equation}
The second factor sums to one within each cell, preserving its retrieval probability regardless of grid density. Static~Gated returns $\hat{\mathbf{a}}_1$ without asking a question.

\textbf{Reply model.}
Questions test east, north or distance (\msOutdoorNear{}, \msOutdoorMiddle{}, \msOutdoorFar{}~m outdoors and \msIndoorNear{}, \msIndoorFar{}~m indoors). The likelihood $L_0$ assigns \emph{unknown} probability 0.015 for a present class and 0.970 otherwise. For a present class, a logistic function of signed distance to the decision boundary divides the remaining mass between yes and no. With reply error rate $\epsilon$, $L=(1-\epsilon)L_0+\epsilon(1-L_0)/2$. Answer $y_t$ to question $a_t$ yields
\begin{equation}
 p_t(i,m)=
 \frac{p_{t-1}(i,m)\,L(y_t\mid a_t,(i,m))}
 {\sum_{j,n}p_{t-1}(j,n)\,L(y_t\mid a_t,(j,n))}.
 \label{eq:update}
\end{equation}
An \emph{unknown} reply can distinguish cells that differ in whether the queried class is present.

\paragraph{Early questions.}
At turns $t\le k$, we select the unused question $a$ with the highest expected information gain (EIG)~\citep{lindley},
\begin{equation}
 I_a=H(P_a)-\sum_z p(z)\,H\!\left(L(\cdot\mid a,z)\right),
 \label{eq:eig}
\end{equation}
where $p=p_{t-1}$ and $P_a(y)=\sum_z p(z)L(y\mid a,z)$. The second term discounts uncertainty due to reply noise.

\textbf{Coordinate decoding.}
Let $B_R(x)$ contain the states within $R$ of a feasible prediction $x$, including states in overlapping cells in the same map frame. The best achievable hit probability is
\begin{equation}
 V(p)=\max_x\sum_{z\in B_R(x)}p(z).
 \label{eq:ball}
\end{equation}
\textbf{Late questions.}
For $t>k$, we maximize the expected increase in $V$. For reply $y$, the predictive probability $P_a(y)$ cancels the denominator in the posterior $p^{a,y}$, giving
\begin{equation}
 U_a=\sum_y\max_x\sum_{z\in B_R(x)}p(z)L(y\mid a,z)-V(p).
 \label{eq:ehg}
\end{equation}
Each reply can change the optimal coordinate, so we maximize separately for each $y$. We set $k=\msSwitchK$ and $T=\msBudgetT$. The final coordinate attains $V(p_T)$. We report the cell maximizing $\sum_m p_T(i,m)$ separately.

\begin{proposition}[One-step Bayes value of a question]\label{prop:utility}
For a fixed finite prediction set $\mathcal{X}$ and loss $\mathbf{1}\{\|X-x\|_2>R\}$, the expected one-step reduction in Bayes risk is
\begin{equation}
 U_a=\mathbb{E}_{y\sim P_a}\!\left[V(p^{a,y})\right]-V(p)\ge 0,
 \label{eq:voi}
\end{equation}
with equality exactly when one prediction is optimal for every reply of positive probability. Two noiseless binary questions can satisfy $I_{a_1}=\ln 2>I_{a_2}>0$ and $U_{a_1}=0<U_{a_2}$.
\end{proposition}

The result justifies the one-step objective under the model. We evaluate the switch time empirically.

\textbf{Indoor geometry.}
A one-meter obstacle clearance removes most feasible positions in small rooms. We scale clearance with cell width,
\begin{equation}
 r_{\mathrm{clear}}(s_i)=\min(\msClearCap\,\mathrm m,\,\msClearFraction{}s_i),
 \label{eq:clearance}
\end{equation}
and keep the node with the greatest clearance if none qualify. We combine position noise in quadrature with $\max(\beta_{\min}, h_i/(\msGridDivisor\sqrt{2}))$ for grid spacing $h_i$. We set $\beta_{\min}$ to \msIndoorWidth~m indoors and \msOutdoorWidth~m outdoors.

\section{Experiments}
\label{sec:experiments}

\begin{table*}[t]
\centering
\caption{Question policies and decoders on 200 outdoor TEST queries (125 off-center). Both Summary-C2F rows ask identical questions. All and Off report Acc@5\,m. Each VLM uses the same question trajectory for both decoders. $\Delta$ is C2F minus the row on all queries (pp). Intervals resample geographic units within domains at fixed domain weights. $p$ is two-sided exact McNemar (unadjusted). All SFT/GRPO rows are LoRA adapters on Qwen3-VL-8B (low- vs.\ -Full denote low-budget vs.\ full 456-episode training sets). Latency reports CPU kernel time for native policies, batch-1 GPU time for trained adapters, batch-amortized GPU time for zero-shot open VLMs.}\label{tab:nl200}
\footnotesize\setlength{\tabcolsep}{5pt}\renewcommand{\arraystretch}{1.03}
\begin{tabular*}{\textwidth}{@{\extracolsep{\fill}}lrrrrr@{}}
\toprule
Method & All (\%) & Off (\%) & C2F $-$ row [95\% CI] & $p$ & ms/turn \\
\midrule
\multicolumn{6}{@{}l}{\textbf{Direct coordinate decoding (VLMs)}} \\
Qwen3-VL-8B zero-shot & 4.5 & 3.2 & 52.5 [39.63, 60.67] & $1.76\times10^{-28}$ & 433.80 \\ 
Qwen3-VL-8B low-SFT & 3.0 & 0.8 & 54.0 [48.22, 59.11] & $1.71\times10^{-31}$ & 579.41 \\ 
Qwen3-VL-8B low-GRPO & 5.0 & 1.6 & 52.0 [45.44, 57.71] & $3.63\times10^{-29}$ & 598.06 \\ 
Qwen3-VL-8B SFT-Full & 15.0 & 1.6 & 42.0 [35.35, 47.34] & $1.96\times10^{-22}$ & 714.97 \\ 
Qwen3-VL-8B GRPO-Full & 17.5 & 4.8 & 39.5 [33.66, 44.56] & $5.3\times10^{-21}$ & 687.80 \\ 
InternVL3-8B & 10.0 & 8.8 & 47.0 [37.83, 54.36] & $4.47\times10^{-23}$ & 372.05 \\ 
Qwen3-VL-32B & 30.0 & 17.6 & 27.0 [21.87, 33.27] & $4.18\times10^{-11}$ & 1688.75 \\ 
GPT-6.2 Astra & 37.0 & 26.4 & 20.0 [15.00, 38.51] & $2.78\times10^{-7}$ & 214.78 \\ 
\midrule
\multicolumn{6}{@{}l}{\textbf{Shared implicit-pose Bayesian decoding and native policies}} \\
Qwen3-VL-8B zero-shot + Bayes & 40.5 & 28.0 & 16.5 [8.58, 21.40] & $8.7\times10^{-6}$ & 433.80 \\ 
Qwen3-VL-8B low-SFT + Bayes & 41.0 & 26.4 & 16.0 [9.93, 21.00] & $5.61\times10^{-6}$ & 579.41 \\ 
Qwen3-VL-8B low-GRPO + Bayes & 41.5 & 29.6 & 15.5 [8.06, 20.84] & $3.31\times10^{-5}$ & 598.06 \\ 
Qwen3-VL-8B SFT-Full + Bayes & 45.0 & 34.4 & 12.0 [5.62, 17.17] & 0.0012 & 714.97 \\ 
Qwen3-VL-8B GRPO-Full + Bayes & 48.0 & 36.0 & 9.0 [3.68, 14.25] & 0.00643 & 687.80 \\ 
InternVL3-8B + Bayes & 39.0 & 24.8 & 18.0 [12.76, 22.75] & $4.04\times10^{-7}$ & 372.05 \\ 
Qwen3-VL-32B + Bayes & 41.0 & 28.8 & 16.0 [8.63, 20.75] & $1.4\times10^{-5}$ & 1688.75 \\ 
GPT-6.2 Astra + Bayes & 44.5 & 32.0 & 12.5 [8.17, 17.22] & 0.000247 & 214.78 \\ 
\addlinespace[2pt]
Static Fine & 33.5 & 23.2 & 23.5 [18.42, 30.03] & $2.05\times10^{-9}$ & 0 turns \\ 
Cell & 22.0 & 0.0 & 35.0 [29.97, 40.31] & $4.25\times10^{-17}$ & 0.02 \\ 
Joint EIG (matched prior) & 54.5 & 44.0 & 2.5 [$-$6.57, 6.10] & 0.424 & 0.12 \\ 
Learned-Q & 55.5 & 44.8 & 1.5 [$-$6.57, 4.36] & 0.678 & 0.41 \\ 
Summary-C2F (summary decoder) & 49.0 & 36.0 & 8.0 [4.46, 11.17] & 0.007 & --- \\ 
Summary-C2F + Full Bayes & 52.5 & 40.0 & 4.5 [$-$1.28, 8.19] & 0.108 & 2.10 \\ 
\textbf{Val-Gated C2F (full)} & \textbf{57.0} & \textbf{47.2} & Ref. & Ref. & 1.56 \\ 
\bottomrule
\end{tabular*}

\end{table*}

\subsection{Localization Beyond the Cell Center}
\label{sec:five-domain}
We first compare the full five-question system with a static prediction. Both use the same retrieval ranking and prior. C2F improves on Static~Gated for all \msConfigN{} rankings (\msOutdoorOld{} across KITTI, NPM and nuScenes TEST, \msPandaConfigs{} on PandaSet TEST and \msIndoorConfigs{} on S3DIS VAL). Rankings share queries within domains. Of these gains, \msHolmWins{} pass the within-domain Holm correction~\citep{holm} at $\alpha=\msSigLevel$. On KITTI, using three drives gives $p_H=1$, while using 20 spatial blocks gives $p_B=2.29\times10^{-5}$.

\textbf{Off-center accuracy.}
On nuScenes, Text2Loc SCAR improves from \msNuBase\% to \msNuFinal\% overall and from \msNuOffBase\% to \msNuOffFinal\% off-center (Table~\ref{tab:backbones-main}A). On independent S3DIS TEST, Text2Loc++ SCAR with C2F scores \pSixSthreeTestCtwofHit/\msIndoorTestN{} hits versus \pSixSthreeTestStaticHit{} for Static~Gated and \pSixSthreeTestCenterHit{} for Static~Center. The off-center gain over Static~Gated is \pSixSthreeTestOffDelta{} percentage points (pp), with a 95\% room-cluster interval of $[\pSixSthreeTestOffLo,\pSixSthreeTestOffHi]$ (McNemar $p=\pSixSthreeTestOffP$).

\textbf{Agreement on the cell.}
Cell asks five questions and returns a cell center. On \pSixKittiSameN{} KITTI queries where Cell and C2F report the same cell, C2F corrects \pSixKittiSameRescued{} misses and loses \pSixKittiSameBroken{} hits (+\pSixKittiSameDelta~pp). The corresponding gains are \pSixNpmSameDelta~pp on NPM and 0.24~pp on PandaSet. The dialogues may still differ.

\subsection{Separating Question Selection from Decoding}
\label{sec:nl-arena}

\begin{table*}[t]
\centering
\caption{On 200 outdoor TEST queries, direct 32B and Astra outputs frequently matched the displayed Fine anchor; trained 8B outputs concentrated at a few offsets. Hit given cell, median error and outside-cell counts use correct-cell queries. Fine match compares both displayed axes after frame alignment. $^{*}$C2F has 199 comparable outputs and one unaligned frame; the count gives confirmed matches. Center and distinct $xy$ count origins and unique local offsets. }\label{tab:direct-mechanism}
\scriptsize\setlength{\tabcolsep}{3.5pt}\renewcommand{\arraystretch}{1.10}
\begin{tabular}{@{}lrrrrrrrr@{}}
\toprule
& Cell R@1 & Hit given cell & Median & Fine match & Fine match & Outside & Center & Distinct \\
Method & $n/N$ (\%) & $n/N$ (\%) & (m) & correct cell & all 200 & $n/N$ & $n/N$ & $xy$ \\
\midrule
Qwen3-VL-8B zero-shot & 6/200 (3.0) & 4/6 (66.7) & 4.845 & 6/6 (100.0) & 190/200 & 0/6 & 0/200 & 200 \\ 
Qwen3-VL-8B SFT-Full & 54/200 (27.0) & 30/54 (55.6) & 4.627 & 0/54 (0.0) & 0/200 & 0/54 & 178/200 & 8 \\ 
Qwen3-VL-8B GRPO-Full & 58/200 (29.0) & 32/58 (55.2) & 4.407 & 0/58 (0.0) & 0/200 & 0/58 & 138/200 & 5 \\ 
Qwen3-VL-32B & 62/200 (31.0) & 50/62 (80.6) & 2.950 & 62/62 (100.0) & 200/200 & 0/62 & 0/200 & 200 \\ 
GPT-6.2 Astra & 81/200 (40.5) & 60/81 (74.1) & 2.963 & 78/81 (96.3) & 191/200 & 0/81 & 1/200 & 200 \\ 
\textbf{Val-Gated C2F} & \textbf{100/200 (50.0)} & \textbf{93/100 (93.0)} & \textbf{2.587} & 0/100 (0.0) & 0/200$^{*}$ & 0/100 & 13/200 & 160 \\ 
\bottomrule
\end{tabular}
\end{table*}

\begin{figure*}[!t]
\centering
\includegraphics{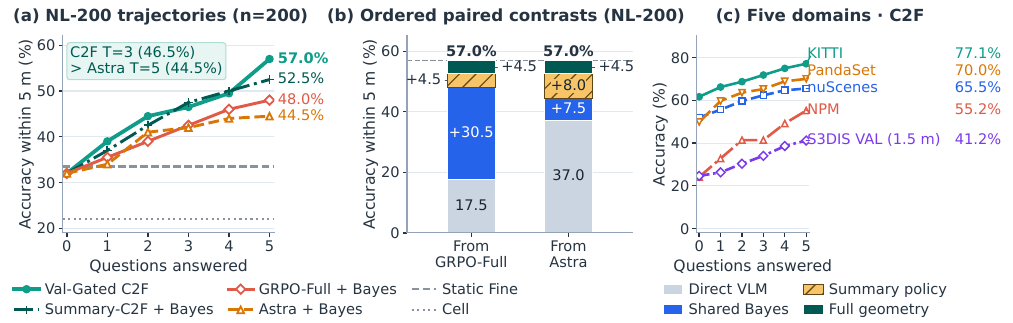}
\caption{(a)~Four NL-\msNlN{} trajectories; C2F reaches \msFourAcc\% at turn four, and the dotted Cell line marks its five-turn endpoint ($22.0\%$, varying $17.5$--$22.5\%$ across turns; Table~\ref{tab:nl200}). (b)~Ordered paired contrasts (decoder, questioner, representation); each step depends on prior substitutions, and GRPO-Full's \scarGrpoDecoder~pp Shared-Bayes gain sums \scarGrpoFrozenSummaryGain~pp (summary Bayes) and \scarGrpoFrozenGeometryGain~pp (full geometry). (c)~Five-domain C2F (\msOutdoorRadius~m outdoors, \msIndoorRadius~m on S3DIS VAL; prior at $T=0$).}
\label{fig:turns}
\end{figure*}

NL-\msNlN{} contains 100 KITTI, 50 NPM and 50 nuScenes TEST queries, including \msOffN{} off-center. We test Qwen3-VL~\citep{qwen3vl}, InternVL3~\citep{internvl3}, GPT-6.2~Astra and Qwen3-VL-8B LoRA adapters~\citep{lora} trained with SFT or GRPO~\citep{grpo} on reduced or full (\msTrainN-episode) training sets (Table~\ref{tab:nl200}).

\textbf{Change the decoder, keep the dialogue.}
On GRPO-Full dialogues, direct prediction scores \reviewGRPODirectHits{} hits. Bayesian decoding of the same summaries scores \scarGrpoFrozenSummaryHits{} (\scarGrpoFrozenSummaryGain~pp). Adding full geometry brings the count to \reviewGRPOBayesHits{} (\scarGrpoFrozenGeometryGain~pp more). On Astra dialogues, the corresponding counts are \scarAstraFrozenDirectHits, \scarAstraFrozenSummaryHits{} and \scarAstraFrozenFullHits{}. Relative to summary decoding, full geometry helps GRPO-Full but costs Astra five hits (Fig.~\ref{fig:turns}).

\textbf{Change the questions, keep the decoder.}
Summary-C2F plans from the same rounded priors and local landmark summaries shown to the language models. With the full Bayesian decoder, it gains \scarGrpoPolicy~pp over GRPO-Full ($p=\scarSharedGrpoAllP$) and \scarAstraPolicy~pp over Astra ($p=\scarSharedAstraAllP$). Giving the planner all retained landmarks and aligned coordinates adds \scarRep~pp. These increments depend on the order of substitutions.

Full C2F reaches \msGateAcc\% overall and \msGateOff\% off-center. Its \msRlDelta~pp gain over GRPO-Full with Bayesian decoding (\msConfidence\% CI $[\msRlLo,\msRlHi]$, McNemar $p=\msRlP$~\citep{mcnemar,fagerland}) includes the richer planning inputs. With matched priors, EIG reaches \msEigAcc\%. Four learned policies score \LearnerMinAll--\LearnerMaxAll\% with the shared decoder.

\textbf{Which coordinates do models return?}
Qwen3-VL-32B and Astra match Fine on \pSixFullCopyQThirtyTwo{} and \pSixFullCopyAstra{} of \msNlN{} queries, respectively, including incorrect cells (Table~\ref{tab:direct-mechanism}). We test sensitivity to moving Fine only on the 8B family. With dialogues fixed, zero-shot 8B follows a \msFineEastShift~m eastward shift on \pSixBShiftCopyQEightN/\msNlN{} queries (\reviewInBoundsHits/\pSixBInBoundsN{} in bounds). Neither trained adapter follows it. Despite \pSixTrainDistinct{} distinct training offsets, SFT-Full and GRPO-Full return only \msSftDistinct{} and \msRlDistinct{}, respectively. On shared correct cells, C2F gains \pSixCommonAstraDirectDelta~pp over Astra Direct and \pSixCommonGrpoDirectDelta~pp over GRPO-Full Direct.

\begin{figure*}[!t]
\centering
\includegraphics{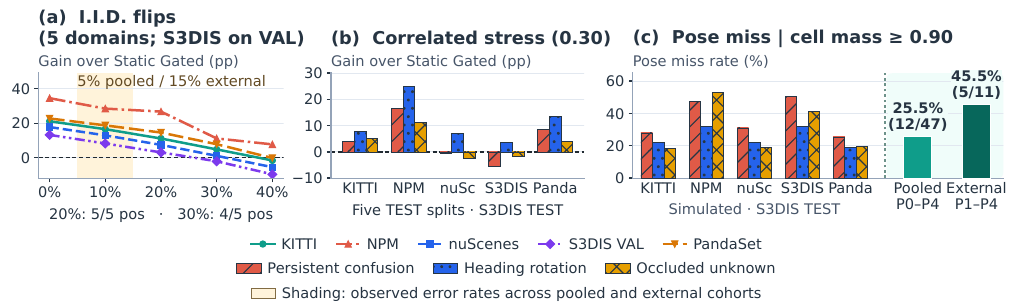}
\caption{C2F under simulated and human reply errors. (a)~Gain over Static Gated with i.i.d.\ flips and 15\% dropout (S3DIS VAL). Shading spans observed reply-error rates across both policies, pooled to external Core. (b)~Gains under three correlated stress modes at severity 0.30 on five TEST splits (S3DIS TEST). (c)~Pose misses among C2F predictions with top-cell mass $\geq 0.90$. Both human rates fall within the simulated \pSixHighConfMin\%--\pSixHighConfMax\% range. Pooled includes the external Core.}
\label{fig:noise}
\end{figure*}

\begin{figure*}[!t]
\centering
\includegraphics{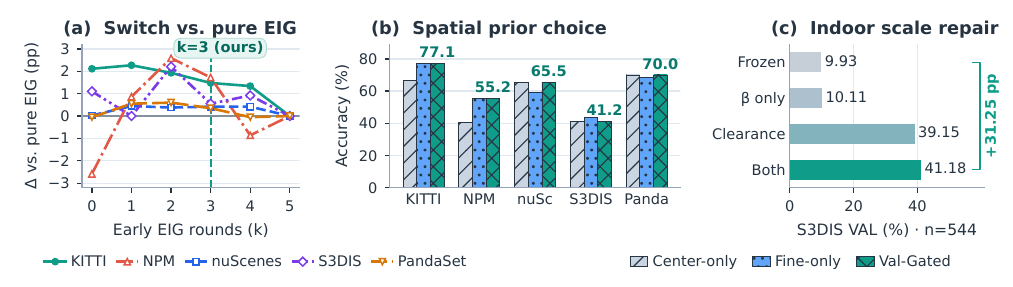}
\caption{Matched-prior mechanism ablations on primary splits (outdoor TEST, S3DIS VAL): (a)~utility-switch turn $k$ relative to matched-prior pure EIG ($k=5$); (b)~Center-only, Fine-only, and Val-Gated priors; and (c)~indoor clearance vs.\ likelihood-width repairs.}
\label{fig:mechanism}
\end{figure*}

\subsection{Question Objectives and Robustness}
\label{sec:ablations}

\textbf{When to switch.}
Given identical late-turn beliefs, EIG and expected hit-mass gain select different questions on \pSixDivRateMin--\pSixDivRateMax\% of queries. Optimizing hit mass increases its expected value in all \pSixDivTotalRows{} comparisons, but observed accuracy varies. On KITTI, $k=3$ gains \pSixKittiMatchedDelta~pp over pure EIG and trails pure hit-mass selection by \reviewPureHitGap~pp. On S3DIS TEST it trails EIG by \reviewIndoorEigGap~pp. These comparisons use the same prior, unlike the center-prior EIG baseline in Table~\ref{tab:backbones-main}B.

\textbf{Scoring radius.}
Rescoring \pSixKittiN{} fixed KITTI predictions at \contrastStrictRadius~m gives C2F \contrastStrictNet{} more hits than EIG (\contrastStrictRescued{} gained, \contrastStrictBroken{} lost), compared with \reviewFiveNet{} at \msOutdoorRadius~m (three-drive $p=0.25$). The questions and coordinates are unchanged.

\textbf{Prior and grid.}
Validation selects the stronger anchor in four domains (Fig.~\ref{fig:mechanism}). On S3DIS VAL, adjusting likelihood width alone raises accuracy from \msIndoorFrozen\% to \msIndoorBeta\%. Adjusting clearance alone gives \msIndoorClear\%, and both give \msIndoorBoth\%.

\textbf{Reply errors.}
With independent error rates of \msFlipLow\%, \msFlipMid\% and \msFlipHigh\%, C2F improves on Static~Gated in \msWinsTwenty, \msWinsThirty{} and \msWinsForty{} of five domains, respectively (Fig.~\ref{fig:noise}). We also simulate persistent confusion, $180^\circ$ heading errors and occlusion. At severity \msCorrelatedSeverity{}, persistent confusion puts C2F \pSixSthreeTestPersistAbsDelta~pp below Static~Gated on S3DIS TEST. Across these tests, even predictions with cell probability at least 0.90 miss the target radius \pSixHighConfMin--\pSixHighConfMax\% of the time.

\subsection{Human Replies and Localization Confidence}
\label{sec:case}

\begin{figure*}[!t]
\centering
\includegraphics{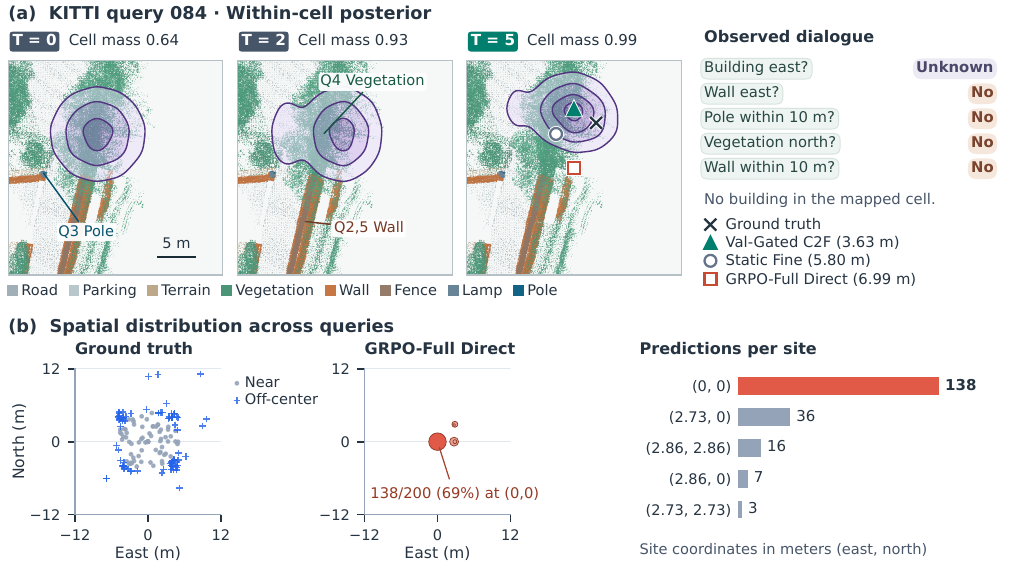}
\caption{(a)~Posterior evolution on KITTI query~084 with final errors of \msCaseGate~m (C2F), \msCaseStatic~m (Static~Fine), and \msCaseDirect~m (GRPO-Full Direct). Contours ($2,6,12,18\times 10^{-3}\,\mathrm{m}^{-2}$, width $1.45$~m; east right, north up) trace belief. (b)~Bubble area and bar length encode Direct prediction counts. Both maps share a metric scale. \msOutsideViewN{} of \msNlN{} ground truths fall outside the $\pm\msViewRadius$~m zoom window (E $\msOutsideEastMin$--$\msOutsideEastMax$~m; N $\msOutsideNorthMin$--$\msOutsideNorthMax$~m).}
\label{fig:case}
\end{figure*}

On KITTI query~084, the second reply rules against a wall to the east. Correct-cell probability rises from \msCaseInitialMass{} initially to \msCaseSecondMass{} after two turns. It reaches \msCaseFinalMass{} after five. C2F's error is \msCaseGate~m versus \msCaseStatic~m for Static Fine and \msCaseDirect~m for GRPO-Full Direct (Fig.~\ref{fig:case}).

\textbf{Paired map-reading pilot.}
Five readers gave \msHumanAnswers{} replies on \pSevenUnique{} distinct queries. The interface hid policy labels. One author completed \pSevenAuthorPairs{} paired trials. Four external readers each completed ten pairs in counterbalanced order on a subset of \msHumanCore{} queries (Core). Agreement on identical questions at the same turn was \pSevenStepMatches/\pSevenStepCount{} ($\kappa=\msHumanKappa$). The table reports five-meter hits and C2F wins/losses against EIG. Neither exact McNemar test establishes a policy advantage.
\par\smallskip
{\centering\small\setlength{\tabcolsep}{2pt}
\begin{tabular}{@{}lrrrrrr@{}}\toprule
Cohort & Pairs & \shortstack[r]{Static\\Gated} & \shortstack[r]{Joint\\EIG} & \shortstack[r]{Val-Gated\\C2F} & W/L & \shortstack[r]{Exact\\$p$}\\\midrule
Pooled & 160 & 54 & 84 & 88 & 7/3 & 0.344\\
External Core & 40 & 12 & 16 & 19 & 3/0 & 0.250\\
\bottomrule\end{tabular}
\par}
\smallskip\noindent
\textbf{Confidence in a hit.} Even at cell probability $\ge\msCellMassThreshold$, C2F missed \pSevenPoolHighMiss/\pSevenPoolHighN{} targets in the pool and \pSevenExtHighMiss/\pSevenExtHighN{} in the external subset. Cell confidence predicts cell correctness. Ball mass $V(p_T)$ predicts a hit. Their expected calibration errors~\citep{guo2017} therefore concern different events (pooled \pSevenPoolCellECE{} and \pSevenPoolPoseECE~pp, respectively).

We rank predictions by each score and measure misses among retained predictions. Ball mass lowers the area under the risk--coverage curve (AURC)~\citep{geifman2019} from \contrastHumanAurcCell{} to \contrastHumanAurcBall{} in the pool and \pSevenExtAurcCell{} to \pSevenExtAurcBall{} externally.

\section{Interpreting Localization Gains}
\label{sec:discussion}

\textbf{Cell and position errors.}
On the same five-turn C2F dialogues, returning the reported cell center gives \contrastcenterBase\% accuracy and maximizing ball mass gives \contrastcenterBall\%. The entire difference arises after the final reply.
A scoring ball can span cells. On NL-\msNlN{}, 21 of 114 C2F hits report the wrong cell. Of \contrastMissTotal{} misses, \contrastAbsent{} lack the true cell in the pool, \contrastWrong{} include it but select another cell, and \contrastWithin{} report the correct cell.

\textbf{Selective prediction.}
At \contrastCoverage\% coverage, ball mass reduces risk by \contrastRiskMin--\contrastRiskMax~pp across five domains. On NPM the advantage reverses at 90\% and AURC rises from \reviewNpmCellAurc{} to \reviewNpmBallAurc{}. A confidence score needs validation at the intended radius and coverage~\citep{traub2024}.

\textbf{Spatial judgments.}
In a separate \msProbeN-item GeoQA probe, calibrated images raise Astra's accuracy from \msTextProbe\% to \msImageProbe\%. Metric questions still account for \msMetricErrors{} of \msImageErrors{} errors.

\section{Conclusion}
\label{sec:conclusion}
A follow-up question can resolve a spatial ambiguity without improving localization accuracy. We show that its one-step value is zero exactly when the same prediction is optimal for every possible reply. This distinction motivates Val-Gated C2F, which first reduces uncertainty and then selects questions for their expected gain in hit probability. In simulations across five benchmarks, C2F outperformed the static baseline on all 81 fixed retrieval rankings. Decoupling question selection from coordinate decoding revealed how much spatial information the original decoder left unused. On NL-200, we kept every GRPO-Full question and reply fixed. Bayesian decoding raised five-meter accuracy from 17.5\% to 41.0\% using the same scene summaries and to 48.0\% with full map geometry. To measure the contribution of question selection, benchmarks should compare policies under a common prior and decoder and report accuracy separately for off-center locations, where returning the correct cell center cannot yield a hit.

\section*{Impact Statement}
This paper presents work whose goal is to advance the field of Machine Learning. There are many potential societal consequences of our work, none of which we feel must be specifically highlighted here.

\section*{AI Use Statement}
In addition to evaluating pretrained vision-language models (e.g., Qwen3-VL-8B) strictly as experimental subjects within our benchmark, no generative AI tools were used during the preparation or completion of this work.

\bibliographystyle{icml2027}
{\expandafter\def\expandafter\UrlBreaks\expandafter{\UrlBreaks\do-}
\bibliography{references}}
\end{document}


\twocolumn[
\icmltitle{Decoupling Question Selection from Coordinate Decoding\texorpdfstring{\\}{ }in Language-Based 3D Localization\texorpdfstring{\\}{ -- }Supplementary Material}
\begin{icmlauthorlist}
\icmlauthor{Anonymous Authors}{anon}
\end{icmlauthorlist}
\icmlaffiliation{anon}{Anonymous Institution}
\icmlcorrespondingauthor{Anonymous Authors}{anonymous@example.org}
\vskip 0.3in
]
\printAffiliationsAndNotice{}

\linespread{1.095}\small
\setlength{\parskip}{3pt plus .4pt minus .3pt}
\setlength{\abovedisplayskip}{4pt}
\setlength{\belowdisplayskip}{4pt}
\setlength{\abovedisplayshortskip}{2pt}
\setlength{\belowdisplayshortskip}{3pt}
\setlength{\intextsep}{6pt plus 1pt minus 1pt}
\captionsetup{skip=4pt,font=small}
\makeatletter
\renewcommand{\paragraph}{\@startsection{paragraph}{4}{\z@}{.95ex plus .25ex minus .15ex}{-.75em}{\small\bfseries}}
\makeatother
\section{When Does a Question Change the Optimal Decision?}

\paragraph{Proof of Proposition 1.}
Let $A=\{\hat C=C\}$ and $D=\{\|X-\mathbf c_C\|_2\le R\}$, with $\Pr(A)=r_1$ and $\Pr(D)=\rho$. A center prediction selects the correct cell and hits the target exactly on $A\cap D$. Since $A\cap D$ is a subset of both events, its probability is at most $\min(r_1,\rho)$. The identity $\Pr(A\cap D)=r_1+\rho-\Pr(A\cup D)$ gives the lower bound $\max(0,r_1+\rho-1)$.

To see that both bounds are sharp, take any $t$ in the interval. Assign probabilities $t,r_1-t,\rho-t,1-r_1-\rho+t$ to $A\cap D$, $A\cap D^c$, $A^c\cap D$ and $A^c\cap D^c$, respectively. These four numbers are nonnegative, sum to one and preserve the two marginals. The first event is disjoint from $D^c$, so its conditional probability on off-center queries is zero whenever $\rho<1$.\nobreak\hfill\mbox{\, $\square$}

At five meters, $\rho=\msPandaNearRho$ on PandaSet (rounded) and $\rho=\msNpmNearRho$ on NPM. Even perfect cell recall would give zero same-cell hits on NPM. An overlapping cell can still yield a hit in world coordinates. The five-meter census uses a common radius across domains. The indoor task uses \msIndoorRadius{}~m.

\paragraph{Proof of Proposition 2.}
For each prediction $x$ in a nonempty fixed finite set $\mathcal X$, define $b_x(z)=\mathbf 1\{z\in B_R(x)\}$ and $M_x(p)=\sum_z p(z)b_x(z)$. The Bayes risk under loss $1-b_x(z)$ is $1-V(p)$, where $V(p)=\max_{x\in\mathcal X}M_x(p)$. An answer $y$ of positive probability yields $p^{a,y}(z)=p(z)L(y\mid a,z)/P_a(y)$. We can choose the prediction after seeing $y$, so the expected risk after asking $a$ is $\sum_y P_a(y)[1-V(p^{a,y})]$. Subtracting from $1-V(p)$ and canceling the posterior normalizer gives
\begin{equation*}
 U_a=\sum_y\max_{x\in\mathcal X}\sum_z p(z)L(y\mid a,z)b_x(z)-V(p).
\end{equation*}
A zero-probability answer contributes zero.

Each $M_x$ is linear, so their pointwise maximum $V$ is convex. Averaging the posteriors recovers the prior since $\sum_y P_a(y)p^{a,y}(z)=p(z)\sum_y L(y\mid a,z)=p(z)$. Jensen's inequality gives
\begin{equation*}
 V(p)=V\!\left(\sum_yP_a(y)p^{a,y}\right)
 \le\sum_yP_a(y)V(p^{a,y}).
\end{equation*}
To establish when equality holds, fix $x^*\in\arg\max_x M_x(p)$. By linearity the gain is $\sum_yP_a(y)[V(p^{a,y})-M_{x^*}(p^{a,y})]$. Every bracket is nonnegative. Thus zero gain requires $x^*$ to maximize the posterior hit probability after every answer with positive probability. Conversely, if a common maximizer exists, it also maximizes the weighted average. Using it before and after the reply yields zero gain. The argument permits ties.

\paragraph{A reversal of the two rankings.}
Let the states and prediction sites be $z_1=-1$, $z_2=1$ and $z_3=20$, with probabilities $(0.5,0.3,0.2)$ and $R=5$. A ball at either of the first two sites covers both, while a ball at the third covers only that site. Hence $V(p)=0.8$. For a noiseless binary question with positive-answer probability $q$, information gain is $H(q)=-q\ln q-(1-q)\ln(1-q)$.

Question $a_1$ tests $z=z_1$. A positive answer identifies $z_1$. A negative answer leaves probabilities $0.6$ and $0.4$ on $z_2$ and $z_3$. Predicting $z_1$ is optimal either way. Thus $I_{a_1}=\ln 2\approx0.6931$ nats and $U_{a_1}=0.5(1)+0.5(0.6)-0.8=0$. Question $a_2$ tests $z=z_3$. Either reply permits a prediction that covers every remaining state, giving $I_{a_2}=H(0.8)\approx0.5004$ nats and $U_{a_2}=1-0.8=0.20$. The less informative question has greater decision value.\nobreak\hfill\mbox{\, $\square$}

\section{Interpreting the Retrieval Comparisons}
Tables~\ref{tab:backbones-a}--\ref{tab:backbones-e} compare static and active predictions on identical queries and candidate pools. All measures the fraction within the scoring radius in a common map frame. Off restricts the denominator to positions beyond that radius from the annotated cell center. Exact-cell R@1 scores the cell identifier. Overlap allows a correct coordinate even when the reported cell is wrong, so restricting the metric to correct cells would discard some hits.

\paragraph{Dependence across rankings.}
Coarse and SCAR rankings can reorder the same candidates~\citep{scar}. Many rows share queries and a retrieval backbone. We test paired differences over geographic units within a domain and apply Holm correction to the family specified in each table. The KITTI drive and block analyses use different units and correction families. The \msNuConfigs{} nuScenes rankings exclude MNCL+SCAR because the archived TEST identifiers needed to reconstruct it were unavailable.

\paragraph{Which prior is fixed?}
The five-domain EIG comparison in Table~2B uses a center prior. In Table~3, Fig.~4a and Table~S6, pure EIG ($k=5$) and C2F share the Val-Gated prior. Only the latter comparisons isolate the switch in objective.

\paragraph{Retrieval inputs.}
For Des4Pos* we freeze the reimplementation weights because the available release lacked runnable STE/CRA/Mamba components and author weights. KITTI and NPM use scan geometry. The PandaSet PosEviLoc refiner had seen validation objects. Its no-direction variant omits the reference-derived direction feature at inference. We exclude rankings that inherit candidates from that feature.

\paragraph{Where census cells and poses come from.}
{\footnotesize\raggedright
\begin{tabular}{@{}p{.16\linewidth}@{\hspace{.025\linewidth}}p{.37\linewidth}@{\hspace{.025\linewidth}}p{.40\linewidth}@{}}
\toprule
Domain & \rightskip=0pt plus 1fil\relax \rightskip=0pt plus 1fil\relax \rightskip=0pt plus 1fil\relax Cell source & \rightskip=0pt plus 1fil\relax \rightskip=0pt plus 1fil\relax \rightskip=0pt plus 1fil\relax Query pose source\\
\midrule
KITTI & \rightskip=0pt plus 1fil\relax \rightskip=0pt plus 1fil\relax \rightskip=0pt plus 1fil\relax KITTI360Pose scan submaps & \rightskip=0pt plus 1fil\relax \rightskip=0pt plus 1fil\relax \rightskip=0pt plus 1fil\relax Annotated positions from drive pose records\\
NPM & \rightskip=0pt plus 1fil\relax \rightskip=0pt plus 1fil\relax \rightskip=0pt plus 1fil\relax Tiles of the NPM3D point cloud & \rightskip=0pt plus 1fil\relax \rightskip=0pt plus 1fil\relax \rightskip=0pt plus 1fil\relax Fixed grid of within-tile offsets\\
nuScenes & \rightskip=0pt plus 1fil\relax \rightskip=0pt plus 1fil\relax \rightskip=0pt plus 1fil\relax Cells at retained trajectory anchors & \rightskip=0pt plus 1fil\relax \rightskip=0pt plus 1fil\relax \rightskip=0pt plus 1fil\relax Observations assigned to their nearest retained anchor\\
S3DIS & \rightskip=0pt plus 1fil\relax \rightskip=0pt plus 1fil\relax \rightskip=0pt plus 1fil\relax One cell per annotated room & \rightskip=0pt plus 1fil\relax \rightskip=0pt plus 1fil\relax \rightskip=0pt plus 1fil\relax Room center and positions interpolated toward instance centers\\
PandaSet & \rightskip=0pt plus 1fil\relax \rightskip=0pt plus 1fil\relax \rightskip=0pt plus 1fil\relax Sequence cells with annotated cuboid geometry & \rightskip=0pt plus 1fil\relax \rightskip=0pt plus 1fil\relax \rightskip=0pt plus 1fil\relax Per-frame positions from the sequence pose records\\
\bottomrule
\end{tabular}\par}

\section{Geometric Evidence in Calibrated Images}
The GeoQA probe isolates what a model can infer about marked objects in a known scene. Both conditions provide the same question and choices. The image condition adds a bird's-eye projection and two perspective color views with depth maps. Public scale and camera calibration allow conversion from pixels to meters. We use the original unfiltered KITTI and NPM TEST sample.

For Astra, we recorded the text answers before presenting grouped image sheets in one blind session. Some views were enlarged and selected pixel distances were converted to meters using public calibration. The open models used independent greedy decoding. Table~\ref{tab:probe} reports accuracy and balanced accuracy. The latter first weights observed answer classes equally within each task and then weights tasks equally. For a numeric item, the class is the rank of the correct value among the sorted choices. Astra answered \supProbeText{} of \supProbeN{} items correctly with text and \supProbeVision{} with images.

\paragraph{Q1. Metric geometry.}
The image condition gave \supCentroidHit/\supCentroidN{} correct centroid distances, \supHeightHit/\supHeightN{} signed heights and \supClearHit/\supClearN{} minimum surface distances. For extended objects, the closest sampled points can lie far from either centroid. On \supAdjacent{} metric errors the model chose an adjacent numeric option. Metric questions accounted for \supMetricMiss/\supProbeMiss{} image errors (\supMetricShare\%).

\paragraph{Q2. Visibility.}
A sampled-surface occlusion test defines the target. Answering yes to every text question scored \supVisText/\supVisN{}. With images, Astra scored \supVisHit/\supVisN{} but achieved higher balanced accuracy. It identified every occluded example and missed some visible ones. Class imbalance explains the reversal.

\paragraph{Q3. Ranking and heading.}
The model orders marked instances by distance and reports the sector of a specified instance under the displayed heading. Images increased accuracy from \supRankText/\supRankN{} to \supRankHit/\supRankN{}. The final sector alone cannot distinguish a ranking error from a heading error.

\paragraph{Q4. Conditional questions.}
An unmet premise or ambiguous referent calls for abstention. The text condition always abstained, scoring \supUnanswerable/\supCondN{}. With images, Astra answered all \supAnswerable{} answerable items correctly and abstained on all \supUnanswerable{} others. Invalid outputs count as misses. The open models did not reproduce Astra's aggregate gain. The probe concerns static geometric judgments and does not test adaptive question selection.

\section{Indoor Grids and Held-Out Rooms}
The outdoor clearance rule can remove almost all feasible positions in small S3DIS rooms~\citep{s3dis}. Of the \supPool{} validation queries whose source room was retrieved, only \supOldSupport{} had an eligible node within the scoring radius under the outdoor grid. The indoor grid raised this count to \supNewSupport{}. We use ground truth to check support only after constructing each grid.

Table~\ref{tab:s3dis-diagnosis} varies obstacle clearance and the minimum width of the observation model separately. Clearance accounts for most of the improvement on this ranking. Together the changes correct \supRescued{} misses and introduce \supBroken{} new ones, a net gain of \supGain{} percentage points. Panel~B resamples rooms as units because queries from a room share geometry.

\paragraph{Validation and test protocols.}
The 19-backbone sweep uses the original room-held-out gates (Table~2, Fig.~4b, Table~\ref{tab:backbones-d} and Table~S3A). For Text2Loc++ SCAR that archive selects Center, with \supStaticCenter/\supIndoorVal{} hits (32.90\%). The independent TEST run uses \supSigmaSamples{} training positions to estimate $\sigma=\supSigma$\,m and all validation offsets to set $\tau=\supTau$ and choose the prior. On those validation queries, Fine scores \supStaticFine{} hits versus \supStaticCenter{} for Center (Table~S5A). With the Fine gate fixed, C2F scores \supTestHit/\supTestN{} on TEST (\supTestAcc\%) and \supOffHit/\supOffN{} off-center (\supOffAcc\%).

\section{Training the Language Model to Ask Questions}
\paragraph{Data splits.}
The Qwen3-VL-8B-Instruct adapter uses \supTrainN{} training queries (\supKittiTrain{} KITTI, \supNpmTrain{} NPM, \supNusTrain{} nuScenes) and \supValN{} validation queries, only \supKittiVal{} of them from KITTI. Drive \texttt{0010} overlapped a fixed evaluation sample. We removed it from adapter calibration and assigned upstream training drive \texttt{0007} to adapter validation. We retained only queries whose entire candidate list lay on the same side of the split. The upstream retriever had seen \texttt{0007}. Neither split includes PandaSet or S3DIS.

\paragraph{Supervised initialization.}
During supervised fine-tuning (SFT) and reinforcement learning, we freeze the base model and vision parameters. LoRA adapters~\citep{lora} act on the language attention query, key, value and output projections and the feed-forward gate, up and down projections. Both stages use BF16, rank \supRank{}, $\alpha=\supAlpha$, dropout \supDropout{}, AdamW with weight decay \supWeightDecay{}, \supWarmup\% warmup, cosine decay, gradient clipping at norm \supGradClip{} and seed \supSeed{}. Peak learning rates are \supSftLR{} for SFT and \supRlLR{} for GRPO.

Each of \supSftEpochs{} SFT epochs supervises \supQuestions{} question choices and a final coordinate per query. We accumulate \supAccTurns{} outputs per update for \supSftSteps{} steps per epoch. Validation averages unrestricted question validity and coordinate validity, then weights domains equally. Both epochs attain full validity. Macro token negative log-likelihood falls from \supMacroNllOne{} to \supMacroNllTwo{}, breaking the tie in favor of epoch \supSftSelected{}.

\paragraph{Trajectory sampling and reward.}
Starting from that checkpoint, group relative policy optimization (GRPO)~\citep{grpo} samples \supRollouts{} independent trajectories per training group. The model chooses questions from the remaining public menu and generates a free-form coordinate that we parse. Let $h_B$ and $h_D$ indicate final hits under the Bayesian and direct decoders, $\Delta m$ the increase in posterior mass within the true hit ball, and $v=-1$ for an invalid coordinate or $1$ for a valid one. The controller returns a scalar reward
\[
R=\supBayesWeight h_B+\supDirectWeight h_D+\supMassWeight\,\Delta m+\supValidWeight v .
\]
The worker receives this value only after completing the training trajectory. Within each group we center rewards and divide by their population standard deviation. Groups with negligible variance have zero advantage. We apply the clipped likelihood ratio to generated tokens, average over tokens within an output and weight question and coordinate outputs equally. We use \supPpo{} PPO pass, clipping width \supClip{}, KL coefficient \supKL{} and gradient accumulation over \supAccGroups{} groups.

Each of \supRlEpochs{} epochs comprises \supGroups{} groups and \supRlSteps{} optimizer steps. Before the first GRPO validation we fixed the second epoch's roster, giving priority to unseen queries in each domain. The run covers every training query and samples \supAllTrajectories{} trajectories. Mean training reward increases from \supRewardOne{} to \supRewardTwo{}.

\paragraph{Checkpoint selection.}
The table gives five-meter accuracy (\%) on the same validation queries after each GRPO epoch. We maximize the equal-domain Bayesian mean and break ties using the direct score.
\begin{center}
\small
\setlength{\tabcolsep}{3pt}
\begin{tabular}{@{}lrrrrr@{}}
\toprule
 & & \multicolumn{2}{c}{Bayes} & \multicolumn{2}{c}{Direct}\\
\cmidrule(lr){3-4}\cmidrule(lr){5-6}
Domain & $n$ & Ep.~1 & Ep.~2 & Ep.~1 & Ep.~2\\
\midrule
KITTI & \supKittiVal & \supKittiBayesOne & \supKittiBayesTwo & \supKittiDirectOne & \supKittiDirectTwo\\
NPM & \supNpmVal & \supNpmBayesOne & \supNpmBayesTwo & \supNpmDirectOne & \supNpmDirectTwo\\
nuScenes & \supNusVal & \supNusBayesOne & \supNusBayesTwo & \supNusDirectOne & \supNusDirectTwo\\
\midrule
Macro & & \supMacroBayesOne & \supMacroBayesTwo & \supMacroDirectOne & \supMacroDirectTwo\\
\bottomrule
\end{tabular}
\end{center}
This rule selects epoch \supRlSelected{}. The Bayesian score is unchanged on NPM and falls on nuScenes. KITTI alone drives the increase in the macro score, so the choice is sensitive to its small validation set. Evaluation uses a separate fixed query set.

\section{Access to Ground Truth and Replay Checks}
\paragraph{Information flow.}
The retriever receives the original description. The question policy sees structured candidates, public map features and past replies. The vision--language model (VLM) receives candidate-local summaries and a menu of questions (Appendix~H). The simulator consults the hidden position only after the policy selects a question. A separate scorer evaluates the final coordinate in the map frame. During training, the adapter worker accepts public prompts, teacher actions, answers to selected questions and scalar training rewards. The controller retains private positions, simulator state and evaluation keys. TEST inference starts after validation fixes the checkpoints.

\paragraph{Changing the scoring key.}
We recorded the actions and replies from the original PandaSet run. We then changed the private scoring record and replayed the answers to a fresh planner. Holding replies fixed prevents an altered answer from legitimately changing the next action. We compared hashes of the actions and predictions and checked that the altered key could change the hit labels. For each selected adapter checkpoint we repeated a synthetic episode with perturbed hidden truth. Prompt digests and raw outputs agreed at every question and at the final prediction. These checks cover the tested inputs and execution paths.

\paragraph{Decoding order.}
On fixed validation prefixes, greedy decoding at batch size \supBatchRequested{} differed from single-item decoding in \supSftMismatch/\supBatchChecks{} SFT and \supRlMismatch/\supBatchChecks{} GRPO comparisons. We therefore evaluated adapters one item at a time. The Direct and Bayes conditions share each realized dialogue. We saved the raw outputs and predictions before an independent scoring process read the key. For a budget of $t$ turns, replay stops at turn $t$ and hides all later answers.

\section{Candidate Pools, Grid Resolution and Cost}
Table~\ref{tab:pool-grid} varies the number of retrieved cells and the spacing of grid nodes on one ranking per domain. A configuration is nondominated within a split if no other configuration matches or improves both accuracy and speed while strictly improving at least one. A finer grid changes the support of the position distribution. A larger pool retains more candidate cells but also changes the available questions. Consequently accuracy can fall even when the original candidates remain in the pool. CPU timings cover question selection and exclude retrieval, sensing and the wait for a reply.

\section{Controls for Question Selection and Decoding}
\paragraph{Center and learned coordinates.}
Table~\ref{tab:phase6a-ledger}A scores Center and Fine on the same top-ranked cell. Each query falls into one of four groups according to whether both estimates hit, only Center hits, only Fine hits or neither hits. None of the eight configurations contains a query at exactly $d=R$. Panel~B compares positions when both systems select the correct cell on NL-\msNlN{}. Their questions may differ.

\paragraph{Moving the displayed estimate.}
In panel~C, we hold the candidates and five-turn dialogue fixed and change Fine only in the final prompt. The local 8B models use the same NF4 double-quantized backend and unseeded greedy decoding. After a $+6.00$\,m eastward shift, zero-shot Qwen3-VL-8B matches the new anchor on \pSixBShiftCopyQEight\% of queries and \pSixBShiftInBoundsQEight\% of the \pSixBInBoundsN{} in-bounds queries. Its median eastward displacement on the same cell is \pSixBShiftEastQEight\,m. SFT-Full and GRPO-Full match the shifted anchor on \pSixBShiftCopySft\% of queries. We did not shift the anchors for the 32B model or Astra.

\paragraph{Question objectives.}
Table~\ref{tab:phase6a-switch} compares $k\in\{0,3,5\}$ at fixed Val-Gated prior, grid, likelihood and budget $T=5$. It also reports how often $\arg\max_a U_a \neq \arg\max_a I_a$ at the same late-turn posterior and how many immediate hits change. We form intervals from 4,000 geographic resamples within domains, holding domain weights fixed. The discrete cluster distribution gives an asymmetric interval for Astra Direct. On KITTI the exact test over three drives gives $p=0.25$.

\paragraph{Correlated answer errors.}
At severity $0.30$, Table~\ref{tab:phase6a-stress} uses 66,330 C2F trajectories paired with 66,330 Joint~EIG trajectories. We count position misses conditional on high cell confidence ($m_{\max}\ge0.90$). For ten-bin expected calibration error, we instead match each score to its own event. We compare $m_{\max}$ with exact-cell correctness and $V(p_T)$ with a hit at radius $R$, reporting errors in percentage points.

\paragraph{Timing and indoor baselines.}
Table~\ref{tab:phase6a-latency-s3dis}A separates CPU selection (\msGateTime~ms per turn plus \pSixPrecompMean~ms mean grid preparation), single-item GPU decoding (\pSixGrpoBatchOne~ms per GRPO-Full turn), amortized VLM throughput and API timing (\mbox{214.78~ms} per Astra turn). The archive lacks server-side sampling settings. Panel~B compares Center, Fine and Gated before dialogue with five-turn policies on S3DIS TEST.

{\raggedright\footnotesize\paragraph{Prompt for KITTI query 084.}
For the example in Fig.~5 of the main paper, the open VLMs receive four UTF-8 header lines, \texttt{"Locate an observer among the listed candidate cells using five questions."}, \texttt{"Candidate-local meters, x east and y north. Nearest retained landmark to each cell center and count per category. Fine is the public neural estimate."}, \texttt{"Landmark categories (zero-based):} \texttt{["vegetation",\allowbreak"building",\allowbreak"wall",\allowbreak"pole",\allowbreak"fence",\allowbreak"garage",\allowbreak"box",\allowbreak"trash bin"]"}, and \texttt{"Candidate rows: [id, prior, side\_m, fine\_xy\_m, landmarks]. Landmark rows: [category, x\_m, y\_m, count]."}, followed by all $20$ permuted candidate rows (no spaces after commas in JSON, beginning \texttt{"[19,\allowbreak0.6357818,\allowbreak30.0,\allowbreak[-2.5,\allowbreak4.72],\allowbreak[[0,\allowbreak-4.72,\allowbreak3.82,\allowbreak2],\allowbreak[2,\allowbreak-0.95,\allowbreak-3.23,\allowbreak4],\allowbreak[3,\allowbreak-8.54,\allowbreak-2.15,\allowbreak1],\allowbreak[4,\allowbreak-7.74,\allowbreak-9.25,\allowbreak1]]]"}) and up to 40 numbered menu lines under \texttt{"Question menu (zero-based):"}, observed turn replies \texttt{"Observed replies: [...]"}, and ending with \texttt{"Choose one question to improve final position accuracy (within 5 m). Available indices: [...]. Return only its integer index."} on ask turns or \texttt{"Return only JSON \{"cell":ID,\allowbreak"xy":[X,Y]\} using a listed candidate ID and candidate-local meters."} at termination. The API did not expose its system prompt or server checkpoint. The native planners use all retained instances and node-specific likelihoods.\par}

{\rightskip=0pt plus 1.1em\paragraph{Coordinate diagnostics.}
Among correct-cell predictions, Qwen3-VL-32B matches Fine in \msLargeCopies/\msLargeCorrect{} cases and Astra in \msAstraCopies/\msAstraCorrect{}. Across all queries SFT-Full returns the origin \msSftOrigins/\msNlN{} times. Native C2F reaches \msStartAcc\% before asking a question, \msThreeAcc\% after three and \msGateAcc\% after five (\msGateOff\% off-center). Learned-Q reaches \msLearnAcc\% with the same decoder.\par}

\paragraph{Human evaluation.}
The prespecified \pSixPlanCN-query Core fixes the sample, counterbalanced order and primary endpoint of paired five-meter accuracy. Section~\ref{supp:human} reports the completed study. C2F and EIG score \msHumanPoolCtwof\% and \msHumanPoolEig\% across the pool, and \msHumanExtCtwof\% and \msHumanExtEig\% on the external subset.

\newpage
\paragraph{Likelihood.}
For state $z=(i,m)$ and question $a$, the signed margin $\delta(a,z)$ uses the nearest retained instance of the requested class in cell $i$. It is the east or north offset for a directional question and the threshold minus Euclidean distance for a distance question. We use $\beta=\sqrt{\max(\beta_{\min}, h_i/(\msGridDivisor\sqrt{2}))^2+\sigma_{\mathrm{pos}}^2}$ and $u_0=0.015$. When the class is present, $L_0(\mathrm{yes}\mid a,z)=(1-u_0)\,(1+e^{-\delta/\beta})^{-1}$, $L_0(\mathrm{no}\mid a,z)=(1-u_0)[1-(1+e^{-\delta/\beta})^{-1}]$ and $L_0(\mathrm{unknown}\mid a,z)=u_0$. Otherwise $L_0(\mathrm{yes}\mid a,z)=L_0(\mathrm{no}\mid a,z)=u_0$ and $L_0(\mathrm{unknown}\mid a,z)=1-2u_0$.

\paragraph{Learned-Q.}
This CPU policy imitates C2F with a single hidden layer of 24 $\tanh$ units. Its 21 public features encode the turn, cell and state entropies, the gap between the two largest cell masses, predicted answer probabilities and variances, support coverage, question history and predicate type. We minimize listwise cross-entropy on the domain training splits with early stopping on validation data. The belief update and final decoder are identical to those of C2F.

\paragraph{NL-\msNlN{} composition.}
The fixed TEST sample contains 100 KITTI queries (50 off-center, 3 drives), 50 NPM queries (all off-center, 26 tiles), and 50 nuScenes queries (25 off-center, 46 scenes). Domain weights are $0.50/0.25/0.25$.

\bibliographystyle{icml2027}
\bibliography{references}

\onecolumn
\linespread{1}\small
\raggedbottom
\setlength{\intextsep}{10pt}
\begingroup
\stepcounter{table}
\edef\BackboneSweepNumber{\thetable}
\edef\BackboneSweepCounter{\number\value{table}}
\providecommand{\theHtable}{\arabic{table}}
\renewcommand{\thetable}{\BackboneSweepNumber a}
\renewcommand{\theHtable}{phasefive.backbones.a}
\begin{table}[H]
\centering
\begin{threeparttable}
\caption{KITTI TEST. All frozen rankings in the primary sweep.}
\label{tab:backbones-a}
\footnotesize
\setlength{\tabcolsep}{2.2pt}
\renewcommand{\arraystretch}{1.08}
\begin{tabular*}{\textwidth}{@{\extracolsep{\fill}}lrrrrrrrrrrrrrrr@{}}
\toprule
\multirow{2}{*}{Ranking} & \multicolumn{3}{c}{Static Gated} & \multicolumn{3}{c}{Cell} & \multicolumn{3}{c}{Center-prior EIG} & \multicolumn{3}{c}{Val-Gated C2F} & \multirow{2}{*}{$\Delta$} & \multirow{2}{*}{$p_H$} & \multirow{2}{*}{$p_B$} \\
\cmidrule(lr){2-4}\cmidrule(lr){5-7}\cmidrule(lr){8-10}\cmidrule(lr){11-13}
 & All & Off & R@1 & All & Off & R@1 & All & Off & R@1 & All & Off & R@1 &  &  &  \\
\midrule
CMMLoc coarse & 25.92 & 0.04 & 30.50 & NM & NM & NM & NM & NM & NM & \textbf{54.68} & 38.90 & 53.01 & +28.76 & 1 & $2.29\!\times\!10^{-5}$ \\ 
CMMLoc SCAR & 40.08 & 0.04 & 46.48 & NM & NM & NM & NM & NM & NM & \textbf{64.53} & 49.30 & 60.70 & +24.45 & 1 & $2.29\!\times\!10^{-5}$ \\ 
Des4Pos* coarse & 29.37 & 21.64 & 23.67 & NM & NM & NM & NM & NM & NM & \textbf{57.78} & 49.00 & 46.00 & +28.41 & 1 & $2.29\!\times\!10^{-5}$ \\ 
Des4Pos* SCAR & 57.84 & 45.53 & 43.11 & NM & NM & NM & NM & NM & NM & \textbf{71.00} & 62.95 & 54.23 & +13.16 & 1 & $2.29\!\times\!10^{-5}$ \\ 
MambaPlace coarse & 31.98 & 23.90 & 24.55 & NM & NM & NM & NM & NM & NM & \textbf{59.04} & 51.64 & 45.10 & +27.07 & 1 & $2.29\!\times\!10^{-5}$ \\ 
MambaPlace SCAR & 53.25 & 39.84 & 44.64 & NM & NM & NM & NM & NM & NM & \textbf{70.71} & 62.19 & 54.95 & +17.46 & 1 & $2.29\!\times\!10^{-5}$ \\ 
MNCL SCAR & 59.73 & 44.82 & 48.90 & NM & NM & NM & NM & NM & NM & \textbf{78.28} & 69.69 & 62.55 & +18.55 & 1 & $2.29\!\times\!10^{-5}$ \\ 
PosEviLoc native & 43.46 & 0.00 & 53.07 & NM & NM & NM & NM & NM & NM & \textbf{66.01} & 51.26 & 65.55 & +22.56 & 1 & $2.29\!\times\!10^{-5}$ \\ 
Text2Loc coarse & 35.14 & 27.25 & 29.84 & NM & NM & NM & NM & NM & NM & \textbf{61.69} & 54.28 & 50.86 & +26.55 & 1 & $2.29\!\times\!10^{-5}$ \\ 
Text2Loc SCAR & 54.64 & 41.54 & 46.85 & NM & NM & NM & NM & NM & NM & \textbf{72.91} & 64.34 & 58.42 & +18.27 & 1 & $2.29\!\times\!10^{-5}$ \\ 
Text2Loc++ coarse & 43.72 & 33.81 & 35.00 & NM & NM & NM & NM & NM & NM & \textbf{68.32} & 59.52 & 54.42 & +24.60 & 1 & $2.29\!\times\!10^{-5}$ \\ 
Text2Loc++ SCAR & 60.54 & 46.74 & 47.99 & 50.40 & 0.00 & 60.87 & 64.96 & 48.77 & 61.84 & \textbf{77.10} & 68.26 & 60.50 & +16.56 & 1 & $2.29\!\times\!10^{-5}$ \\ 
\bottomrule
\end{tabular*}
\begin{tablenotes}[flushleft]\footnotesize
\item[] All and Off give metric localization accuracy (\%). R@1 gives exact-cell recall on all queries (\%). $\Delta$ is C2F minus Static Gated in percentage points. Bold indicates the highest available overall accuracy.
\item[] Hit radius is 5 m outdoors and 1.5 m indoors. Off uses distance to the annotated cell center $\geq$ the hit radius, except PandaSet ($>$). Indoor results use the repaired geometry and room-held-out VAL.
\item[] $p_H$ is the two-sided paired test on the full split, Holm-adjusted within dataset for this contrast. Units are KITTI drives, NPM tiles, nuScenes scenes, S3DIS rooms or PandaSet sequences.
\item[] $p_B$ repeats the KITTI test on the separate geographic-block subset, with a separate Holm family. The other KITTI columns use the full TEST split.
\item[] NM indicates a policy without a matched five-turn evaluation on that ranking.
\item[] Des4Pos* denotes the frozen paper reimplementation. The official release did not include runnable STE/CRA/Mamba code or author weights. Legacy exports are identified separately.
\item[] PosEviLoc native uses transferred validation temperature. The two exploratory cross-stack C-MLP transfers fall outside the frozen primary cohort.
\end{tablenotes}
\end{threeparttable}
\end{table}

\renewcommand{\thetable}{\BackboneSweepNumber b}
\renewcommand{\theHtable}{phasefive.backbones.b}
\begin{table}[H]
\centering
\begin{threeparttable}
\caption{NPM TEST. All frozen rankings in the primary sweep.}
\label{tab:backbones-b}
\footnotesize
\setlength{\tabcolsep}{2.2pt}
\renewcommand{\arraystretch}{1.08}
\begin{tabular*}{\textwidth}{@{\extracolsep{\fill}}lrrrrrrrrrrrrrr@{}}
\toprule
\multirow{2}{*}{Ranking} & \multicolumn{3}{c}{Static Gated} & \multicolumn{3}{c}{Cell} & \multicolumn{3}{c}{Center-prior EIG} & \multicolumn{3}{c}{Val-Gated C2F} & \multirow{2}{*}{$\Delta$} & \multirow{2}{*}{$p_H$} \\
\cmidrule(lr){2-4}\cmidrule(lr){5-7}\cmidrule(lr){8-10}\cmidrule(lr){11-13}
 & All & Off & R@1 & All & Off & R@1 & All & Off & R@1 & All & Off & R@1 &  &  \\
\midrule
Des4Pos* legacy coarse & 6.03 & 6.03 & 6.03 & NM & NM & NM & NM & NM & NM & \textbf{38.79} & 38.79 & 37.07 & +32.76 & $5.25\!\times\!10^{-6}$ \\ 
Des4Pos* legacy SCAR & 16.38 & 16.38 & 16.38 & NM & NM & NM & NM & NM & NM & \textbf{48.28} & 48.28 & 54.31 & +31.90 & 0.00193 \\ 
Des4Pos* SCAR & 23.28 & 23.28 & 27.59 & NM & NM & NM & NM & NM & NM & \textbf{41.38} & 41.38 & 45.69 & +18.10 & 0.0101 \\ 
MambaPlace coarse & 17.24 & 17.24 & 20.69 & NM & NM & NM & NM & NM & NM & \textbf{40.52} & 40.52 & 42.24 & +23.28 & 0.0101 \\ 
MambaPlace SCAR & 19.83 & 19.83 & 24.14 & NM & NM & NM & NM & NM & NM & \textbf{46.55} & 46.55 & 49.14 & +26.72 & 0.00178 \\ 
MNCL coarse & 4.31 & 4.31 & 6.03 & NM & NM & NM & NM & NM & NM & \textbf{28.45} & 28.45 & 31.03 & +24.14 & 0.00244 \\ 
MNCL SCAR & 12.93 & 12.93 & 17.24 & NM & NM & NM & NM & NM & NM & \textbf{45.69} & 45.69 & 49.14 & +32.76 & $8.37\!\times\!10^{-4}$ \\ 
Text2Loc coarse & 19.83 & 19.83 & 24.14 & NM & NM & NM & NM & NM & NM & \textbf{42.24} & 42.24 & 43.97 & +22.41 & 0.00451 \\ 
Text2Loc SCAR & 26.72 & 26.72 & 31.03 & 0.00 & 0.00 & 50.86 & 34.48 & 34.48 & 58.62 & \textbf{55.17} & 55.17 & 60.34 & +28.45 & 0.00153 \\ 
Text2Loc++ coarse & 9.48 & 9.48 & 11.21 & NM & NM & NM & NM & NM & NM & \textbf{43.97} & 43.97 & 47.41 & +34.48 & $7.63\!\times\!10^{-5}$ \\ 
Text2Loc++ SCAR & 16.38 & 16.38 & 19.83 & NM & NM & NM & NM & NM & NM & \textbf{43.97} & 43.97 & 45.69 & +27.59 & 0.00451 \\ 
\bottomrule
\end{tabular*}
\begin{tablenotes}[flushleft]\footnotesize
\item[] All and Off give metric localization accuracy (\%). R@1 gives exact-cell recall on all queries (\%). $\Delta$ is C2F minus Static Gated in percentage points. Bold indicates the highest available overall accuracy.
\item[] Hit radius is 5 m outdoors and 1.5 m indoors. Off uses distance to the annotated cell center $\geq$ the hit radius, except PandaSet ($>$). Indoor results use the repaired geometry and room-held-out VAL.
\item[] $p_H$ is the two-sided paired test on the full split, Holm-adjusted within dataset for this contrast. Units are KITTI drives, NPM tiles, nuScenes scenes, S3DIS rooms or PandaSet sequences.
\item[] NM indicates a policy without a matched five-turn evaluation on that ranking.
\item[] Des4Pos* denotes the frozen paper reimplementation. The official release did not include runnable STE/CRA/Mamba code or author weights. Legacy exports are identified separately.
\item[] MNCL uses temperature transferred from the corresponding KITTI ranking.
\end{tablenotes}
\end{threeparttable}
\end{table}

\renewcommand{\thetable}{\BackboneSweepNumber c}
\renewcommand{\theHtable}{phasefive.backbones.c}
\begin{table}[H]
\centering
\begin{threeparttable}
\caption{nuScenes TEST. All frozen rankings in the primary sweep.}
\label{tab:backbones-c}
\footnotesize
\setlength{\tabcolsep}{2.2pt}
\renewcommand{\arraystretch}{1.08}
\begin{tabular*}{\textwidth}{@{\extracolsep{\fill}}lrrrrrrrrrrrrrr@{}}
\toprule
\multirow{2}{*}{Ranking} & \multicolumn{3}{c}{Static Gated} & \multicolumn{3}{c}{Cell} & \multicolumn{3}{c}{Center-prior EIG} & \multicolumn{3}{c}{Val-Gated C2F} & \multirow{2}{*}{$\Delta$} & \multirow{2}{*}{$p_H$} \\
\cmidrule(lr){2-4}\cmidrule(lr){5-7}\cmidrule(lr){8-10}\cmidrule(lr){11-13}
 & All & Off & R@1 & All & Off & R@1 & All & Off & R@1 & All & Off & R@1 &  &  \\
\midrule
Des4Pos* SCAR & 52.51 & 0.00 & 60.11 & 62.62 & 0.00 & 71.88 & 65.07 & 32.36 & 72.17 & \textbf{65.49} & 32.91 & 72.39 & +12.98 & $3.98\!\times\!10^{-26}$ \\ 
MambaPlace coarse & 44.68 & 0.00 & 50.29 & NM & NM & NM & NM & NM & NM & \textbf{61.20} & 29.14 & 67.51 & +16.52 & $6.20\!\times\!10^{-42}$ \\ 
MambaPlace SCAR & 52.68 & 0.00 & 60.11 & NM & NM & NM & NM & NM & NM & \textbf{64.35} & 33.70 & 71.84 & +11.67 & $9.38\!\times\!10^{-24}$ \\ 
Text2Loc coarse & 44.63 & 11.63 & 50.61 & NM & NM & NM & NM & NM & NM & \textbf{61.11} & 34.72 & 67.49 & +16.48 & $1.07\!\times\!10^{-30}$ \\ 
Text2Loc SCAR & 54.75 & 14.69 & 62.18 & NM & NM & NM & NM & NM & NM & \textbf{65.58} & 37.23 & 72.89 & +10.83 & $1.20\!\times\!10^{-23}$ \\ 
Text2Loc seed1 coarse & 48.45 & 0.00 & 54.91 & NM & NM & NM & NM & NM & NM & \textbf{63.29} & 31.81 & 70.20 & +14.83 & $4.70\!\times\!10^{-30}$ \\ 
Text2Loc seed1 SCAR & 56.57 & 0.00 & 64.96 & NM & NM & NM & NM & NM & NM & \textbf{67.53} & 34.25 & 75.21 & +10.96 & $2.83\!\times\!10^{-25}$ \\ 
Text2Loc seed2 coarse & 37.73 & 0.00 & 43.39 & NM & NM & NM & NM & NM & NM & \textbf{55.99} & 27.65 & 61.68 & +18.26 & $3.20\!\times\!10^{-39}$ \\ 
Text2Loc seed2 SCAR & 47.55 & 0.00 & 55.48 & NM & NM & NM & NM & NM & NM & \textbf{61.68} & 32.60 & 68.70 & +14.13 & $2.48\!\times\!10^{-34}$ \\ 
Text2Loc++ coarse & 39.38 & 0.00 & 43.74 & NM & NM & NM & NM & NM & NM & \textbf{55.55} & 26.24 & 61.03 & +16.17 & $9.72\!\times\!10^{-31}$ \\ 
Text2Loc++ SCAR & 52.88 & 0.00 & 60.56 & NM & NM & NM & NM & NM & NM & \textbf{63.24} & 31.34 & 69.96 & +10.36 & $3.37\!\times\!10^{-22}$ \\ 
\bottomrule
\end{tabular*}
\begin{tablenotes}[flushleft]\footnotesize
\item[] All and Off give metric localization accuracy (\%). R@1 gives exact-cell recall on all queries (\%). $\Delta$ is C2F minus Static Gated in percentage points. Bold indicates the highest available overall accuracy.
\item[] Hit radius is 5 m outdoors and 1.5 m indoors. Off uses distance to the annotated cell center $\geq$ the hit radius, except PandaSet ($>$). Indoor results use the repaired geometry and room-held-out VAL.
\item[] $p_H$ is the two-sided paired test on the full split, Holm-adjusted within dataset for this contrast. Units are KITTI drives, NPM tiles, nuScenes scenes, S3DIS rooms or PandaSet sequences.
\item[] NM indicates a policy without a matched five-turn evaluation on that ranking.
\item[] Des4Pos* denotes the frozen paper reimplementation. The official release did not include runnable STE/CRA/Mamba code or author weights. Legacy exports are identified separately.
\end{tablenotes}
\end{threeparttable}
\end{table}

\renewcommand{\thetable}{\BackboneSweepNumber d}
\renewcommand{\theHtable}{phasefive.backbones.d}
\begin{table}[H]
\centering
\begin{threeparttable}
\caption{S3DIS VAL. All frozen rankings in the primary sweep.}
\label{tab:backbones-d}
\footnotesize
\setlength{\tabcolsep}{2.2pt}
\renewcommand{\arraystretch}{1.08}
\begin{tabular*}{\textwidth}{@{\extracolsep{\fill}}lrrrrrrrrrrrrrr@{}}
\toprule
\multirow{2}{*}{Ranking} & \multicolumn{3}{c}{Static Gated} & \multicolumn{3}{c}{Cell} & \multicolumn{3}{c}{Center-prior EIG} & \multicolumn{3}{c}{Val-Gated C2F} & \multirow{2}{*}{$\Delta$} & \multirow{2}{*}{$p_H$} \\
\cmidrule(lr){2-4}\cmidrule(lr){5-7}\cmidrule(lr){8-10}\cmidrule(lr){11-13}
 & All & Off & R@1 & All & Off & R@1 & All & Off & R@1 & All & Off & R@1 &  &  \\
\midrule
Des4Pos* legacy coarse & 5.88 & 6.00 & 8.82 & NM & NM & NM & NM & NM & NM & \textbf{16.91} & 13.00 & 25.92 & +11.03 & $2.39\!\times\!10^{-5}$ \\ 
Des4Pos* legacy SCAR & 24.08 & 8.00 & 34.19 & NM & NM & NM & NM & NM & NM & \textbf{32.72} & 22.50 & 42.28 & +8.64 & 0.00201 \\ 
Des4Pos* SCAR & 26.47 & 13.50 & 39.89 & NM & NM & NM & NM & NM & NM & \textbf{37.13} & 28.00 & 47.61 & +10.66 & $4.78\!\times\!10^{-5}$ \\ 
MambaPlace coarse & 6.25 & 4.50 & 10.48 & NM & NM & NM & NM & NM & NM & \textbf{15.44} & 9.50 & 25.00 & +9.19 & $6.01\!\times\!10^{-5}$ \\ 
MambaPlace SCAR & 22.43 & 9.00 & 37.13 & NM & NM & NM & NM & NM & NM & \textbf{29.23} & 17.50 & 40.99 & +6.80 & 0.0124 \\ 
MNCL coarse & 4.96 & 3.00 & 8.27 & NM & NM & NM & NM & NM & NM & \textbf{12.87} & 9.50 & 23.35 & +7.90 & $4.94\!\times\!10^{-5}$ \\ 
MNCL SCAR & 23.90 & 16.00 & 32.54 & NM & NM & NM & NM & NM & NM & \textbf{27.76} & 25.00 & 38.05 & +3.86 & 0.228 \\ 
Text2Loc coarse & 10.66 & 9.00 & 13.97 & NM & NM & NM & NM & NM & NM & \textbf{19.85} & 16.50 & 28.68 & +9.19 & 0.00393 \\ 
Text2Loc SCAR & 34.38 & 22.00 & 43.75 & NM & NM & NM & NM & NM & NM & \textbf{38.60} & 28.00 & 49.26 & +4.23 & 0.228 \\ 
Text2Loc seed1 coarse & 8.46 & 0.00 & 13.97 & NM & NM & NM & NM & NM & NM & \textbf{18.01} & 8.00 & 28.12 & +9.56 & $2.70\!\times\!10^{-4}$ \\ 
Text2Loc seed1 SCAR & 29.96 & 0.00 & 42.46 & NM & NM & NM & NM & NM & NM & \textbf{37.68} & 29.00 & 50.37 & +7.72 & 0.016 \\ 
Text2Loc seed2 coarse & 8.27 & 0.00 & 13.05 & NM & NM & NM & NM & NM & NM & \textbf{18.20} & 12.50 & 27.94 & +9.93 & $1.78\!\times\!10^{-5}$ \\ 
Text2Loc seed2 SCAR & 31.62 & 0.00 & 46.14 & NM & NM & NM & NM & NM & NM & \textbf{36.40} & 27.00 & 49.08 & +4.78 & 0.228 \\ 
Text2Loc++ coarse & 15.99 & 0.00 & 21.88 & NM & NM & NM & NM & NM & NM & \textbf{25.55} & 14.00 & 36.76 & +9.56 & 0.00106 \\ 
Text2Loc++ SCAR & 32.90 & 0.00 & 45.77 & 34.93 & 0.00 & 49.45 & 40.62 & 26.50 & 55.15 & \textbf{41.18} & 23.50 & 56.80 & +8.27 & 0.00546 \\ 
Text2Loc++ seed1 coarse & 14.15 & 0.00 & 19.49 & NM & NM & NM & NM & NM & NM & \textbf{24.08} & 11.50 & 33.64 & +9.93 & $4.02\!\times\!10^{-5}$ \\ 
Text2Loc++ seed1 SCAR & 31.25 & 0.00 & 45.40 & NM & NM & NM & NM & NM & NM & \textbf{42.28} & 26.00 & 55.70 & +11.03 & 0.00106 \\ 
Text2Loc++ seed2 coarse & 14.89 & 0.00 & 18.38 & NM & NM & NM & NM & NM & NM & \textbf{26.29} & 13.50 & 36.21 & +11.40 & $1.78\!\times\!10^{-5}$ \\ 
Text2Loc++ seed2 SCAR & 33.09 & 0.00 & 47.06 & NM & NM & NM & NM & NM & NM & \textbf{39.15} & 29.50 & 50.18 & +6.07 & 0.124 \\ 
\bottomrule
\end{tabular*}
\begin{tablenotes}[flushleft]\footnotesize
\item[] All and Off give metric localization accuracy (\%). R@1 gives exact-cell recall on all queries (\%). $\Delta$ is C2F minus Static Gated in percentage points. Bold indicates the highest available overall accuracy.
\item[] Hit radius is 5 m outdoors and 1.5 m indoors. Off uses distance to the annotated cell center $\geq$ the hit radius, except PandaSet ($>$). Indoor results use the repaired geometry and room-held-out VAL.
\item[] $p_H$ is the full-split, two-sided paired test, Holm-adjusted across configurations within this dataset.
\item[] NM indicates a policy without a matched five-turn evaluation on that ranking.
\item[] Des4Pos* denotes the frozen paper reimplementation. The official release did not include runnable STE/CRA/Mamba code or author weights. Legacy exports are identified separately.
\end{tablenotes}
\end{threeparttable}
\end{table}

\renewcommand{\thetable}{\BackboneSweepNumber e}
\renewcommand{\theHtable}{phasefive.backbones.e}
\begin{table}[H]
\centering
\begin{threeparttable}
\caption{PandaSet TEST. All frozen rankings in the primary sweep.}
\label{tab:backbones-e}
\footnotesize
\setlength{\tabcolsep}{2.2pt}
\renewcommand{\arraystretch}{1.08}
\begin{tabular*}{\textwidth}{@{\extracolsep{\fill}}lrrrrrrrrrrrrrr@{}}
\toprule
\multirow{2}{*}{Ranking} & \multicolumn{3}{c}{Static Gated} & \multicolumn{3}{c}{Cell} & \multicolumn{3}{c}{Center-prior EIG} & \multicolumn{3}{c}{Val-Gated C2F} & \multirow{2}{*}{$\Delta$} & \multirow{2}{*}{$p_H$} \\
\cmidrule(lr){2-4}\cmidrule(lr){5-7}\cmidrule(lr){8-10}\cmidrule(lr){11-13}
 & All & Off & R@1 & All & Off & R@1 & All & Off & R@1 & All & Off & R@1 &  &  \\
\midrule
Des4Pos* coarse & 23.30 & 0.00 & 28.10 & 50.10 & 0.00 & 55.00 & 51.80 & 16.96 & 56.15 & \textbf{51.95} & 19.20 & 55.70 & +28.65 & $1.67\!\times\!10^{-6}$ \\ 
Des4Pos* legacy coarse & 2.05 & 0.00 & 2.20 & 17.80 & 0.00 & 18.70 & \textbf{18.65} & 7.14 & 19.10 & 18.50 & 5.36 & 19.20 & +16.45 & $2.86\!\times\!10^{-5}$ \\ 
Des4Pos* legacy SCAR & 15.75 & 0.00 & 16.25 & 26.75 & 0.00 & 27.95 & \textbf{28.30} & 8.04 & 28.50 & 28.20 & 7.59 & 28.65 & +12.45 & $1.00\!\times\!10^{-5}$ \\ 
Des4Pos* SCAR & 36.60 & 0.00 & 41.55 & 51.65 & 0.00 & 56.55 & 55.10 & 16.96 & 59.25 & \textbf{56.00} & 17.41 & 59.95 & +19.40 & $1.67\!\times\!10^{-6}$ \\ 
MambaPlace coarse & 18.45 & 0.00 & 19.80 & 42.40 & 0.00 & 44.60 & 43.50 & 15.18 & 45.25 & \textbf{43.95} & 13.84 & 45.05 & +25.50 & $1.67\!\times\!10^{-6}$ \\ 
MambaPlace legacy SCAR & 29.05 & 0.00 & 30.45 & 46.15 & 0.00 & 48.75 & 49.10 & 14.73 & 52.10 & \textbf{49.85} & 16.96 & 51.50 & +20.80 & $5.36\!\times\!10^{-6}$ \\ 
MambaPlace SCAR & 28.25 & 0.00 & 29.50 & 46.90 & 0.00 & 48.95 & 49.20 & 13.84 & 51.60 & \textbf{49.80} & 14.73 & 52.55 & +21.55 & $5.36\!\times\!10^{-6}$ \\ 
MNCL (0) coarse & 44.50 & 0.00 & 46.05 & 58.35 & 0.00 & 63.65 & 61.10 & 24.11 & 66.45 & \textbf{61.60} & 23.66 & 66.50 & +17.10 & $1.00\!\times\!10^{-5}$ \\ 
MNCL (0) HF none & 5.00 & 2.23 & 5.65 & \textbf{7.00} & 0.00 & 7.70 & 6.95 & 4.91 & 6.85 & 6.60 & 4.02 & 6.95 & +1.60 & 0.0557 \\ 
MNCL (0) HF pin & 37.95 & 0.00 & 39.55 & 55.35 & 0.00 & 60.10 & 57.70 & 19.20 & 62.35 & \textbf{58.05} & 20.98 & 62.70 & +20.10 & $5.36\!\times\!10^{-6}$ \\ 
MNCL (0) SCAR & 44.25 & 0.00 & 47.85 & 59.65 & 0.00 & 66.10 & 63.65 & 28.57 & 68.50 & \textbf{64.10} & 29.46 & 68.90 & +19.85 & $5.36\!\times\!10^{-6}$ \\ 
MNCL (1) coarse & 40.35 & 0.00 & 42.40 & 58.30 & 0.00 & 63.60 & 61.70 & 21.43 & 65.80 & \textbf{62.25} & 20.98 & 66.50 & +21.90 & $1.67\!\times\!10^{-6}$ \\ 
MNCL (1) HF none & 4.45 & 3.57 & 4.70 & \textbf{7.20} & 0.00 & 7.95 & 7.10 & 4.91 & 7.20 & 7.15 & 5.80 & 7.30 & +2.70 & $7.32\!\times\!10^{-4}$ \\ 
MNCL (1) HF pin & 38.00 & 0.00 & 39.50 & 55.00 & 0.00 & 58.70 & 57.45 & 20.09 & 60.65 & \textbf{58.15} & 20.98 & 60.65 & +20.15 & $7.15\!\times\!10^{-6}$ \\ 
MNCL (1) SCAR & 41.75 & 0.00 & 43.90 & 59.50 & 0.00 & 64.60 & 62.60 & 27.68 & 66.90 & \textbf{63.10} & 26.34 & 66.85 & +21.35 & $1.67\!\times\!10^{-6}$ \\ 
MNCL (2) coarse & 41.90 & 0.00 & 47.15 & 59.20 & 0.00 & 64.80 & 62.25 & 24.11 & 66.65 & \textbf{62.90} & 25.45 & 67.95 & +21.00 & $5.36\!\times\!10^{-6}$ \\ 
MNCL (2) HF none & 4.55 & 0.00 & 4.85 & 6.80 & 0.00 & 7.50 & \textbf{6.95} & 5.36 & 7.05 & 6.55 & 4.91 & 6.90 & +2.00 & 0.0469 \\ 
MNCL (2) HF pin & 38.85 & 0.00 & 40.40 & 56.00 & 0.00 & 60.45 & 58.35 & 21.43 & 61.90 & \textbf{59.35} & 24.11 & 62.35 & +20.50 & $5.36\!\times\!10^{-6}$ \\ 
MNCL (2) SCAR & 45.80 & 0.00 & 50.75 & 57.90 & 0.00 & 63.55 & \textbf{61.55} & 18.30 & 65.50 & \textbf{61.55} & 20.09 & 65.90 & +15.75 & $5.36\!\times\!10^{-6}$ \\ 
PosEviLoc no-direction & 5.00 & 0.00 & 9.95 & 14.95 & 0.00 & 19.15 & 15.25 & 9.82 & 19.10 & \textbf{15.95} & 11.16 & 19.60 & +10.95 & $6.10\!\times\!10^{-5}$ \\ 
Text2Loc (0) coarse & 42.50 & 0.00 & 45.05 & 61.45 & 0.00 & 66.05 & 65.05 & 23.66 & 68.85 & \textbf{65.70} & 23.66 & 68.75 & +23.20 & $2.26\!\times\!10^{-6}$ \\ 
Text2Loc (0) SCAR & 44.95 & 5.80 & 52.35 & 63.40 & 0.00 & 69.55 & \textbf{66.05} & 25.00 & 72.30 & 66.00 & 24.11 & 73.25 & +21.05 & $2.26\!\times\!10^{-6}$ \\ 
Text2Loc (1) coarse & 45.80 & 0.00 & 51.05 & 64.00 & 0.00 & 70.10 & 67.50 & 25.89 & 73.75 & \textbf{68.30} & 25.45 & 73.60 & +22.50 & $1.67\!\times\!10^{-6}$ \\ 
Text2Loc (1) SCAR & 51.25 & 0.00 & 56.75 & 67.95 & 0.00 & 74.85 & 69.65 & 26.79 & 76.40 & \textbf{70.00} & 26.79 & 76.85 & +18.75 & $1.67\!\times\!10^{-6}$ \\ 
Text2Loc (2) coarse & 47.70 & 0.00 & 53.65 & 62.00 & 0.00 & 68.10 & 66.10 & 23.66 & 71.35 & \textbf{67.15} & 23.66 & 71.90 & +19.45 & $2.26\!\times\!10^{-6}$ \\ 
Text2Loc (2) SCAR & 49.90 & 7.59 & 57.05 & 62.25 & 0.00 & 68.55 & 66.25 & 25.89 & 72.15 & \textbf{66.60} & 26.79 & 72.35 & +16.70 & $2.26\!\times\!10^{-6}$ \\ 
Text2Loc++ coarse & 39.55 & 0.00 & 41.15 & 59.25 & 0.00 & 63.75 & 61.60 & 24.11 & 65.65 & \textbf{62.25} & 24.11 & 66.00 & +22.70 & $1.67\!\times\!10^{-6}$ \\ 
Text2Loc++ SCAR & 47.05 & 0.00 & 49.10 & 62.30 & 0.00 & 67.20 & 65.30 & 22.77 & 69.80 & \textbf{66.20} & 24.55 & 70.00 & +19.15 & $1.67\!\times\!10^{-6}$ \\ 
\bottomrule
\end{tabular*}
\begin{tablenotes}[flushleft]\footnotesize
\item[] All and Off give metric localization accuracy (\%). R@1 gives exact-cell recall on all queries (\%). $\Delta$ is C2F minus Static Gated in percentage points. Bold indicates the highest available overall accuracy.
\item[] Hit radius is 5 m outdoors and 1.5 m indoors. Off uses distance to the annotated cell center $\geq$ the hit radius, except PandaSet ($>$). Indoor results use the repaired geometry and room-held-out VAL.
\item[] $p_H$ is the full-split, two-sided paired test, Holm-adjusted across configurations within this dataset.
\item[] Parentheses identify backbone checkpoints. PandaSet PosEviLoc uses the released no-direction ablation. Its upstream layout refiner had access to VAL objects.
\item[] Des4Pos* denotes the frozen paper reimplementation. The official release did not include runnable STE/CRA/Mamba code or author weights. Legacy exports are identified separately.
\end{tablenotes}
\end{threeparttable}
\end{table}

\setcounter{table}{\BackboneSweepCounter}
\endgroup

\begin{table}[H]
\centering
\begin{threeparttable}
\caption{Calibrated image probe on the frozen, unfiltered GeoQA TEST draw (100 questions).}\label{tab:probe}
\scriptsize\setlength{\tabcolsep}{2.6pt}\renewcommand{\arraystretch}{1.10}
\begin{tabular*}{\textwidth}{@{\extracolsep{\fill}}llrrrrrrrr@{}}
\toprule
Model & Input & All (100) & KITTI (43) & NPM (57) & Q1 (49) & Q2 (11) & Q3 (18) & Q4 (22) & Invalid \\
\midrule
GPT-6.2 Astra & No image & 42.0/34.0 & 37.2/34.9 & 45.6/51.8 & 20.4/27.8 & 81.8/50.0 & 50.0/25.0 & 63.6/33.3 & 0 \\ 
GPT-6.2 Astra & Five images & \textbf{77.0/83.8} & 69.8/77.4 & 82.5/86.2 & 63.3/63.1 & 72.7/83.3 & 88.9/88.9 & 100.0/100.0 & 0 \\ 
\addlinespace
Qwen3-VL-8B & No image & 40.0/44.2 & 44.2/46.7 & 36.8/37.4 & 30.6/26.6 & 72.7/83.3 & 16.7/11.8 & 63.6/55.1 & 0 \\ 
Qwen3-VL-8B & Five images & 38.0/47.4 & 37.2/41.7 & 38.6/43.0 & 32.7/28.0 & 72.7/83.3 & 16.7/17.4 & 50.0/61.0 & 0 \\ 
\addlinespace
InternVL3-8B & No image & 25.0/33.2 & 30.2/31.2 & 21.1/30.1 & 20.4/19.6 & 72.7/83.3 & 16.7/11.8 & 18.2/18.1 & 0 \\ 
InternVL3-8B & Five images & 19.0/26.5 & 16.3/19.9 & 21.1/23.5 & 22.4/22.0 & 63.6/77.8 & 5.6/6.2 & 0.0/0.0 & 32 \\ 
\addlinespace
Qwen3-VL-32B & No image & 26.0/30.7 & 30.2/31.0 & 22.8/13.7 & 14.3/15.8 & 18.2/50.0 & 16.7/23.6 & 63.6/33.3 & 0 \\ 
Qwen3-VL-32B & Five images & 23.0/27.3 & 23.3/29.4 & 22.8/17.5 & 22.4/21.7 & 9.1/25.0 & 16.7/17.4 & 36.4/45.1 & 0 \\ 
\bottomrule
\end{tabular*}
\begin{tablenotes}[flushleft]\footnotesize
\item[] Cells show accuracy / balanced accuracy (\%). Balanced accuracy averages recalls across answer classes within each task, then across tasks. Q1 classes use the rank of the correct metric choice. Invalid responses count as misses.
\item[] Five images comprise a bird's-eye view and two RGB/depth pairs. Astra used a native blind session with grouped image sheets and a sealed text arm. Open VLMs used independent greedy decoding.
\end{tablenotes}
\end{threeparttable}
\end{table}

\begin{table}[H]
\centering
\begin{threeparttable}
\caption{Indoor scale diagnosis, ranking-level paired effects and independent S3DIS evaluation.}
\label{tab:s3dis-diagnosis}
\footnotesize
\setlength{\tabcolsep}{4pt}
\renewcommand{\arraystretch}{1.00}
\begin{tabular*}{\textwidth}{@{\extracolsep{\fill}}lrrrrrr@{}}
\toprule
\multicolumn{7}{l}{\textbf{A. Text2Loc++ SCAR, Area 5 VAL}} \\
Setting & Queries & Hits & Acc (\%) & Cell hits & R@1 (\%) &  \\
\midrule
Static Gated & 544 & 179 & 32.90 & 249 & 45.77 &  \\ 
Frozen outdoor settings & 544 & 54 & 9.93 & 289 & 53.12 &  \\ 
Beta floor only & 544 & 55 & 10.11 & 282 & 51.84 &  \\ 
Clearance only & 544 & 213 & 39.15 & 301 & 55.33 &  \\ 
Clearance and beta floor & 544 & 224 & \textbf{41.18} & 309 & 56.80 &  \\ 
\midrule
\multicolumn{7}{l}{\textbf{B. Paired effects across the Area 5 VAL rankings}} \\
Contrast & Wins/total & Raw sig. & Holm sig. & Mean (pp) & 95\% CI (pp) & Room $p$ \\
\midrule
Repaired $-$ gated & 19/19 & 16 & 15 & +8.41 & [+6.42, +10.41] & $1.08\!\times\!10^{-12}$ \\ 
Frozen $-$ gated & 1/19 & 0 & 0 & $-$13.39 & [$-$16.52, $-$10.32] & $5.50\!\times\!10^{-12}$ \\ 
Repaired $-$ frozen & 19/19 & 19 & 19 & +21.80 & [+18.99, +24.64] & $8.13\!\times\!10^{-20}$ \\ 
Repaired $-$ Fine & 9/9 & 6 & 6 & +7.17 & [+5.00, +9.29] & $6.75\!\times\!10^{-9}$ \\ 
Repaired $-$ Fine/center & 19/19 & 15 & 14 & +8.04 & [+6.08, +10.00] & $8.20\!\times\!10^{-12}$ \\ 
R@1: repaired $-$ static & 19/19 & 16 & 14 & +10.70 & [+7.68, +13.84] & $1.50\!\times\!10^{-10}$ \\ 
R@1: frozen $-$ static & 19/19 & 10 & 9 & +7.90 & [+4.63, +11.35] & $1.08\!\times\!10^{-5}$ \\ 
R@1: repaired $-$ frozen & 19/19 & 9 & 1 & +2.80 & [+1.87, +3.75] & $1.38\!\times\!10^{-7}$ \\ 
\midrule
\multicolumn{7}{l}{\textbf{C. Text2Loc++ SCAR, independent TEST}} \\
Prior and subset & Queries & Hits & Acc (\%) & Cell hits & R@1 (\%) &  \\
\midrule
Center-only, overall & 542 & 237 & 43.73 & 313 & 57.75 &  \\ 
Center-only, off & 210 & 59 & 28.10 & 100 & 47.62 &  \\ 
Fine-only, overall & 542 & 241 & 44.46 & 309 & 57.01 &  \\ 
Fine-only, off & 210 & 67 & 31.90 & 107 & 50.95 &  \\ 
Val-Gated, overall & 542 & 241 & \textbf{44.46} & 309 & 57.01 &  \\ 
Val-Gated, off & 210 & 67 & \textbf{31.90} & 107 & 50.95 &  \\ 
\bottomrule
\end{tabular*}
\begin{tablenotes}[flushleft]\footnotesize
\item[] Acc is the fraction localized within 1.5 m. Panel A changes the grid clearance and the observation-model beta floor separately and jointly.
\item[] In panel B, the first five contrasts measure metric accuracy and the final three measure exact-cell recall. Raw and Holm columns count significant positive changes. Room $p$ and the interval describe the mean effect across rankings, with rooms shared across rankings. Fine-only comparisons use the subset with genuine archived Fine.
\item[] Panel C holds the noisy five-turn policy fixed. The independent TEST gate chose Fine on full VAL. The VAL sweep uses its original room-held-out gates. Off denotes center distance of at least 1.5 m.
\end{tablenotes}
\end{threeparttable}
\end{table}

\begin{table}[H]
\centering
\begin{threeparttable}
\caption{Candidate-pool and grid ablation. KITTI (Text2Loc++ SCAR).}\label{tab:pool-grid}
\scriptsize\setlength{\tabcolsep}{2.6pt}\renewcommand{\arraystretch}{1.10}
\begin{tabular*}{\textwidth}{@{\extracolsep{\fill}}rlrrrrcrrrrc@{}}
\toprule
\multicolumn{12}{l}{\textbf{KITTI}} \\
 & & \multicolumn{5}{c}{VAL (diagnosis, $n=3187$)} & \multicolumn{5}{c}{TEST (primary, $n=11505$)} \\
\cmidrule(lr){3-7}\cmidrule(lr){8-12}
$K$ & Grid & All & Off & R@1 & ms/turn & ND & All & Off & R@1 & ms/turn & ND \\
\midrule
5 & coarse & 77.75 & 69.20 & 62.79 & 0.2020 & \textbf{Y} & 75.34 & 65.55 & 60.14 & 0.1954 & \textbf{Y} \\ 
5 & default & 78.48 & 72.05 & 62.16 & 0.2946 & \textbf{Y} & 76.37 & 67.66 & 59.95 & 0.2947 & \textbf{Y} \\ 
5 & fine & 79.13 & 70.83 & 62.63 & 0.4906 & \textbf{Y} & 76.81 & 67.09 & 60.17 & 0.4864 & \textbf{Y} \\ 
10 & coarse & 78.13 & 69.06 & 63.85 & 0.4552 & N & 76.65 & 65.70 & 60.47 & 0.3994 & \textbf{Y} \\ 
10 & default & 79.67 & 71.51 & 64.20 & 0.9303 & \textbf{Y} & 77.37 & 68.00 & 60.63 & 0.8431 & \textbf{Y} \\ 
10 & fine & 80.42 & 73.00 & 64.07 & 1.8604 & \textbf{Y} & 77.66 & 68.30 & 60.51 & 1.7530 & \textbf{Y} \\ 
15 & coarse & 78.76 & 69.88 & 64.92 & 0.9931 & N & 76.33 & 67.02 & 60.94 & 0.8281 & N \\ 
15 & default & 80.01 & 72.86 & 64.51 & 1.9369 & N & 77.64 & 68.71 & 61.01 & 1.7133 & \textbf{Y} \\ 
15 & fine & 80.29 & 72.46 & 64.45 & 3.1369 & N & 77.98 & 68.79 & 61.02 & 2.6900 & \textbf{Y} \\ 
20 & coarse & 78.22 & 69.47 & 63.82 & 1.6902 & N & 76.19 & 66.83 & 60.27 & 1.4808 & N \\ 
20 & default & 79.57 & 73.13 & 63.57 & 2.7576 & N & 77.10 & 68.26 & 60.50 & 2.3197 & N \\ 
20 & fine & 80.89 & 73.95 & 63.51 & 4.4580 & \textbf{Y} & 77.67 & 69.02 & 60.49 & 3.6865 & N \\ 
25 & coarse & 77.31 & 68.93 & 64.10 & 2.1730 & N & 76.17 & 66.45 & 59.96 & 1.8632 & N \\ 
25 & default & 79.51 & 72.73 & 65.05 & 3.5165 & N & 77.19 & 68.87 & 60.49 & 2.9337 & N \\ 
25 & fine & 80.39 & 73.68 & 64.42 & 5.7226 & N & 77.62 & 69.05 & 60.00 & 4.6274 & N \\ 
\bottomrule
\end{tabular*}
\begin{tablenotes}[flushleft]\footnotesize
\item[] All and Off are hit rates (\%) at 5.0\,m. R@1 is overall cell recall (\%). CPU time covers only question selection after candidate retrieval and map construction. Y and N indicate whether the configuration lies on the within-split accuracy--latency frontier. See Table~S8A for native, GPU, and API timing protocols.
\end{tablenotes}
\end{threeparttable}
\end{table}

\begin{table}[H]
\centering
\begin{threeparttable}
\noindent\textbf{Table~\ref{tab:pool-grid} (continued).} Candidate-pool and grid ablation. NPM (Text2Loc SCAR).\par\smallskip
\footnotesize\setlength{\tabcolsep}{2.6pt}\renewcommand{\arraystretch}{1.18}
\begin{tabular*}{\textwidth}{@{\extracolsep{\fill}}rlrrrrcrrrrc@{}}
\toprule
\multicolumn{12}{l}{\textbf{NPM}} \\
 & & \multicolumn{5}{c}{VAL (diagnosis, $n=128$)} & \multicolumn{5}{c}{TEST (primary, $n=116$)} \\
\cmidrule(lr){3-7}\cmidrule(lr){8-12}
$K$ & Grid & All & Off & R@1 & ms/turn & ND & All & Off & R@1 & ms/turn & ND \\
\midrule
5 & coarse & 38.28 & 38.28 & 41.41 & 0.0349 & \textbf{Y} & 48.28 & 48.28 & 52.59 & 0.0423 & \textbf{Y} \\ 
5 & default & 43.75 & 43.75 & 43.75 & 0.0444 & N & 49.14 & 49.14 & 54.31 & 0.0581 & \textbf{Y} \\ 
5 & fine & 42.19 & 42.19 & 41.41 & 0.0695 & N & 48.28 & 48.28 & 51.72 & 0.1041 & N \\ 
10 & coarse & 46.09 & 46.09 & 45.31 & 0.0401 & \textbf{Y} & 47.41 & 47.41 & 54.31 & 0.0531 & N \\ 
10 & default & 44.53 & 44.53 & 46.09 & 0.0783 & N & 49.14 & 49.14 & 52.59 & 0.1163 & N \\ 
10 & fine & 43.75 & 43.75 & 45.31 & 0.1551 & N & 50.86 & 50.86 & 55.17 & 0.2499 & N \\ 
15 & coarse & 47.66 & 47.66 & 50.00 & 0.0652 & \textbf{Y} & 48.28 & 48.28 & 53.45 & 0.0943 & N \\ 
15 & default & 46.88 & 46.88 & 49.22 & 0.1232 & N & 56.03 & 56.03 & 58.62 & 0.1813 & \textbf{Y} \\ 
15 & fine & 49.22 & 49.22 & 51.56 & 0.2782 & N & 56.90 & 56.90 & 58.62 & 0.4616 & \textbf{Y} \\ 
20 & coarse & 50.00 & 50.00 & 50.00 & 0.0810 & \textbf{Y} & 53.45 & 53.45 & 58.62 & 0.1140 & \textbf{Y} \\ 
20 & default & 45.31 & 45.31 & 50.00 & 0.1799 & N & 55.17 & 55.17 & 60.34 & 0.2870 & N \\ 
20 & fine & 50.00 & 50.00 & 52.34 & 0.3975 & N & 56.03 & 56.03 & 58.62 & 0.7135 & N \\ 
25 & coarse & 46.09 & 46.09 & 46.88 & 0.1022 & N & 50.86 & 50.86 & 55.17 & 0.1426 & N \\ 
25 & default & 48.44 & 48.44 & 50.00 & 0.2343 & N & 51.72 & 51.72 & 57.76 & 0.3708 & N \\ 
25 & fine & 45.31 & 45.31 & 46.09 & 0.6656 & N & 56.90 & 56.90 & 59.48 & 1.1127 & N \\ 
\bottomrule
\end{tabular*}
\begin{tablenotes}[flushleft]\footnotesize
\item[] All and Off are hit rates (\%) at 5.0\,m. R@1 is overall cell recall (\%). CPU time covers only question selection after candidate retrieval and map construction. Y and N indicate whether the configuration lies on the within-split accuracy--latency frontier. See Table~S8A for native, GPU, and API timing protocols.
\end{tablenotes}
\end{threeparttable}
\end{table}

\begin{table}[H]
\centering
\begin{threeparttable}
\noindent\textbf{Table~\ref{tab:pool-grid} (continued).} Candidate-pool and grid ablation. nuScenes (Des4Pos* SCAR).\par\smallskip
\footnotesize\setlength{\tabcolsep}{2.6pt}\renewcommand{\arraystretch}{1.18}
\begin{tabular*}{\textwidth}{@{\extracolsep{\fill}}rlrrrrcrrrrc@{}}
\toprule
\multicolumn{12}{l}{\textbf{nuScenes}} \\
 & & \multicolumn{5}{c}{VAL (diagnosis, $n=7635$)} & \multicolumn{5}{c}{TEST (primary, $n=7403$)} \\
\cmidrule(lr){3-7}\cmidrule(lr){8-12}
$K$ & Grid & All & Off & R@1 & ms/turn & ND & All & Off & R@1 & ms/turn & ND \\
\midrule
5 & coarse & 68.68 & 33.28 & 75.53 & 0.1092 & \textbf{Y} & 64.57 & 26.87 & 71.70 & 0.1037 & \textbf{Y} \\ 
5 & default & 67.75 & 33.95 & 75.39 & 0.1478 & N & 64.10 & 30.79 & 71.48 & 0.1387 & N \\ 
5 & fine & 68.16 & 35.45 & 75.43 & 0.2317 & N & 64.30 & 32.60 & 71.46 & 0.2126 & N \\ 
10 & coarse & 70.14 & 34.11 & 76.71 & 0.2678 & \textbf{Y} & 65.84 & 29.14 & 72.94 & 0.2361 & \textbf{Y} \\ 
10 & default & 69.64 & 36.20 & 76.59 & 0.5071 & N & 66.01 & 33.94 & 73.12 & 0.4507 & \textbf{Y} \\ 
10 & fine & 69.38 & 37.96 & 76.50 & 0.9471 & N & 66.50 & 35.35 & 73.24 & 0.8921 & \textbf{Y} \\ 
15 & coarse & 69.51 & 32.36 & 76.32 & 0.6256 & N & 66.20 & 29.54 & 72.85 & 0.5461 & \textbf{Y} \\ 
15 & default & 68.96 & 35.62 & 76.37 & 1.1398 & N & 65.77 & 33.15 & 72.58 & 1.0770 & N \\ 
15 & fine & 69.17 & 36.87 & 76.54 & 1.7832 & N & 65.22 & 33.31 & 72.54 & 1.6861 & N \\ 
20 & coarse & 69.27 & 31.94 & 76.53 & 1.0678 & N & 65.39 & 27.02 & 72.46 & 1.0043 & N \\ 
20 & default & 69.13 & 35.79 & 76.29 & 1.7210 & N & 65.49 & 32.91 & 72.39 & 1.6262 & N \\ 
20 & fine & 68.78 & 36.71 & 76.19 & 2.6320 & N & 65.45 & 32.29 & 72.43 & 2.5096 & N \\ 
25 & coarse & 69.61 & 30.69 & 76.53 & 1.4562 & N & 65.91 & 29.30 & 73.13 & 1.3934 & N \\ 
25 & default & 69.18 & 34.70 & 76.27 & 2.2769 & N & 65.74 & 32.60 & 73.01 & 2.1803 & N \\ 
25 & fine & 69.65 & 36.71 & 76.59 & 3.4471 & N & 65.58 & 33.31 & 73.16 & 3.2849 & N \\ 
\bottomrule
\end{tabular*}
\begin{tablenotes}[flushleft]\footnotesize
\item[] All and Off are hit rates (\%) at 5.0\,m. R@1 is overall cell recall (\%). CPU time covers only question selection after candidate retrieval and map construction. Y and N indicate whether the configuration lies on the within-split accuracy--latency frontier. See Table~S8A for native, GPU, and API timing protocols.
\item[] Des4Pos* denotes the independently trained and frozen paper-based reproduction. The official runnable STE/CRA/Mamba implementation and weights were unavailable.
\end{tablenotes}
\end{threeparttable}
\end{table}

\begin{table}[H]
\centering
\begin{threeparttable}
\noindent\textbf{Table~\ref{tab:pool-grid} (continued).} Candidate-pool and grid ablation. S3DIS (Text2Loc++ SCAR).\par\smallskip
\footnotesize\setlength{\tabcolsep}{2.6pt}\renewcommand{\arraystretch}{1.18}
\begin{tabular*}{\textwidth}{@{\extracolsep{\fill}}rlrrrrcrrrrc@{}}
\toprule
\multicolumn{12}{l}{\textbf{S3DIS}} \\
 & & \multicolumn{5}{c}{VAL (primary, $n=544$)} & \multicolumn{5}{c}{TEST (diagnosis, $n=542$)} \\
\cmidrule(lr){3-7}\cmidrule(lr){8-12}
$K$ & Grid & All & Off & R@1 & ms/turn & ND & All & Off & R@1 & ms/turn & ND \\
\midrule
5 & coarse & 39.89 & 27.00 & 60.11 & 0.3674 & \textbf{Y} & 40.59 & 28.57 & 56.83 & 0.1446 & \textbf{Y} \\ 
5 & default & 43.75 & 28.50 & 60.85 & 0.4236 & \textbf{Y} & 47.42 & 30.95 & 58.49 & 0.1827 & \textbf{Y} \\ 
5 & fine & 47.24 & 34.50 & 60.29 & 0.5265 & \textbf{Y} & 48.34 & 31.43 & 58.49 & 0.2549 & \textbf{Y} \\ 
10 & coarse & 38.97 & 25.00 & 56.07 & 0.6887 & N & 43.73 & 30.48 & 58.30 & 0.2808 & N \\ 
10 & default & 42.28 & 25.50 & 56.62 & 0.8162 & N & 47.60 & 30.48 & 58.49 & 0.4064 & N \\ 
10 & fine & 43.57 & 25.50 & 56.80 & 1.0990 & N & 49.26 & 34.29 & 57.93 & 0.6194 & \textbf{Y} \\ 
15 & coarse & 38.60 & 25.50 & 56.25 & 0.9860 & N & 42.44 & 34.29 & 58.30 & 0.4771 & N \\ 
15 & default & 44.85 & 31.00 & 56.80 & 1.2771 & N & 49.26 & 36.67 & 59.41 & 0.7275 & N \\ 
15 & fine & 46.32 & 32.00 & 56.62 & 1.6919 & N & 50.74 & 35.24 & 60.33 & 1.1489 & \textbf{Y} \\ 
20 & coarse & 38.24 & 23.50 & 54.41 & 1.3196 & N & 41.51 & 30.00 & 55.90 & 0.6834 & N \\ 
20 & default & 41.18 & 23.50 & 56.80 & 1.7345 & N & 44.46 & 31.90 & 57.01 & 1.0405 & N \\ 
20 & fine & 44.30 & 28.00 & 57.54 & 2.4437 & N & 46.49 & 34.76 & 58.67 & 1.6291 & N \\ 
25 & coarse & 38.05 & 27.00 & 54.78 & 1.6581 & N & 40.41 & 30.48 & 57.01 & 0.8328 & N \\ 
25 & default & 41.18 & 28.00 & 55.33 & 2.1905 & N & 46.31 & 31.90 & 55.90 & 1.2782 & N \\ 
25 & fine & 42.83 & 29.00 & 56.07 & 3.1124 & N & 51.11 & 36.19 & 60.52 & 2.0921 & \textbf{Y} \\ 
\bottomrule
\end{tabular*}
\begin{tablenotes}[flushleft]\footnotesize
\item[] All and Off are hit rates (\%) at 1.5\,m. R@1 is overall cell recall (\%). CPU time covers only question selection after candidate retrieval and map construction. Y and N indicate whether the configuration lies on the within-split accuracy--latency frontier. See Table~S8A for native, GPU, and API timing protocols.
\end{tablenotes}
\end{threeparttable}
\end{table}

\begin{table}[H]
\centering
\begin{threeparttable}
\noindent\textbf{Table~\ref{tab:pool-grid} (continued).} Candidate-pool and grid ablation. PandaSet (Text2Loc (checkpoint 1) SCAR).\par\smallskip
\footnotesize\setlength{\tabcolsep}{2.6pt}\renewcommand{\arraystretch}{1.18}
\begin{tabular*}{\textwidth}{@{\extracolsep{\fill}}rlrrrrcrrrrc@{}}
\toprule
\multicolumn{12}{l}{\textbf{PandaSet}} \\
 & & \multicolumn{5}{c}{VAL (diagnosis, $n=2000$)} & \multicolumn{5}{c}{TEST (primary, $n=2000$)} \\
\cmidrule(lr){3-7}\cmidrule(lr){8-12}
$K$ & Grid & All & Off & R@1 & ms/turn & ND & All & Off & R@1 & ms/turn & ND \\
\midrule
5 & coarse & 66.70 & 28.68 & 73.15 & 0.1423 & \textbf{Y} & 69.60 & 18.30 & 75.25 & 0.1301 & \textbf{Y} \\ 
5 & default & 67.75 & 33.21 & 73.60 & 0.1992 & \textbf{Y} & 68.90 & 22.77 & 75.05 & 0.1821 & N \\ 
5 & fine & 67.05 & 34.34 & 73.35 & 0.3122 & N & 69.30 & 25.45 & 75.25 & 0.2804 & N \\ 
10 & coarse & 68.35 & 27.55 & 74.50 & 0.3076 & \textbf{Y} & 70.60 & 20.54 & 76.50 & 0.2816 & \textbf{Y} \\ 
10 & default & 69.50 & 33.21 & 75.05 & 0.6595 & \textbf{Y} & 70.90 & 25.00 & 76.20 & 0.5838 & \textbf{Y} \\ 
10 & fine & 69.00 & 32.45 & 74.70 & 1.2307 & N & 70.60 & 25.00 & 76.40 & 1.0919 & N \\ 
15 & coarse & 68.65 & 29.81 & 75.20 & 0.7275 & N & 71.00 & 22.77 & 76.35 & 0.6564 & \textbf{Y} \\ 
15 & default & 69.05 & 34.34 & 75.25 & 1.3568 & N & 70.50 & 23.66 & 76.45 & 1.2627 & N \\ 
15 & fine & 69.80 & 38.49 & 74.80 & 2.1069 & \textbf{Y} & 70.65 & 25.89 & 76.40 & 1.9722 & N \\ 
20 & coarse & 67.70 & 26.04 & 74.65 & 1.2195 & N & 71.00 & 19.20 & 77.25 & 1.1426 & N \\ 
20 & default & 68.10 & 33.58 & 73.75 & 1.9590 & N & 70.00 & 26.79 & 76.85 & 1.8394 & N \\ 
20 & fine & 68.40 & 35.47 & 74.60 & 3.0574 & N & 70.60 & 25.45 & 77.50 & 2.8853 & N \\ 
25 & coarse & 68.40 & 25.66 & 74.60 & 1.6314 & N & 69.25 & 19.20 & 75.75 & 1.5377 & N \\ 
25 & default & 67.80 & 30.57 & 74.80 & 2.5935 & N & 69.30 & 28.12 & 75.65 & 2.4529 & N \\ 
25 & fine & 68.70 & 34.34 & 74.50 & 4.0094 & N & 69.40 & 26.34 & 74.95 & 3.8276 & N \\ 
\bottomrule
\end{tabular*}
\begin{tablenotes}[flushleft]\footnotesize
\item[] All and Off are hit rates (\%) at 5.0\,m. R@1 is overall cell recall (\%). CPU time covers only question selection after candidate retrieval and map construction. Y and N indicate whether the configuration lies on the within-split accuracy--latency frontier. See Table~S8A for native, GPU, and API timing protocols.
\end{tablenotes}
\end{threeparttable}
\end{table}

\begin{table}[H]
\centering
\begin{threeparttable}
\caption{Static center-contribution ledger, same-predicted-cell geometric gains, and frozen-dialogue terminal Fine interventions (Section~4.1 and Section~4.2).}
\label{tab:phase6a-ledger}
\scriptsize\setlength{\tabcolsep}{2.0pt}\renewcommand{\arraystretch}{1.18}
\begin{tabular*}{\textwidth}{@{\extracolsep{\fill}}lrrrrrrrrr@{}}
\toprule
\multicolumn{10}{@{}l}{\textbf{A. Static center-contribution ledger (top-1 cell) and Cell $\rightarrow$ C2F intersection on identical reported final cells}} \\
Configuration & $N$ & Both & Center & Fine & Neither & Same $n$ & R/B & Net (pp) & $\Delta$Med (m) \\
\midrule
KITTI TEST & 11,505 & 4,315 & 451 & 2,650 & 4,089 & 8,039 & 2,104/294 & +22.52 & 1.63 \\
NPM TEST & 116 & 0 & 0 & 31 & 85 & 79 & 47/0 & +59.49 & 3.60 \\
nuScenes TEST (Des4Pos*) & 7,403 & 2,842 & 1,045 & 226 & 3,290 & 6,235 & 395/246 & +2.39 & 0.00 \\
nuScenes TEST (Text2Loc) & 7,403 & 3,865 & 123 & 188 & 3,227 & 6,173 & 435/258 & +2.87 & 0.00 \\
S3DIS VAL & 544 & 162 & 17 & 39 & 326 & 346 & 32/31 & +0.29 & 0.00 \\
S3DIS TEST & 542 & 177 & 6 & 37 & 322 & 328 & 39/22 & +5.18 & 0.14 \\
PandaSet TEST & 2,000 & 923 & 102 & 28 & 947 & 1,682 & 65/61 & +0.24 & 0.00 \\
Outdoor NL-200 & 200 & 34 & 1 & 33 & 132 & 126 & 44/1 & +34.13 & 1.82 \\
\bottomrule
\end{tabular*}\par\smallskip
\begin{tabular*}{\textwidth}{@{\extracolsep{\fill}}lrrrrrrr@{}}
\toprule
\multicolumn{8}{@{}l}{\textbf{B. Outdoor NL-200 intersection where Val-Gated C2F and baseline report identical correct cells}} \\
Baseline & $n$ & C2F (\%) & Base (\%) & R/B & $\Delta$ [95\% CI] & $p$ & $\Delta$Med (m) \\
\midrule
Qwen3-VL-32B Direct & 53 & 49 (92.5) & 43 (81.1) & 8/2 & +11.32 [3.30, 22.64] & 0.1094 & 0.45 \\
GPT-6.2 Astra Direct & 70 & 64 (91.4) & 53 (75.7) & 13/2 & +15.71 [7.14, 27.13] & 0.007385 & 0.57 \\
Qwen3-VL-8B GRPO-Full Direct & 45 & 42 (93.3) & 28 (62.2) & 15/1 & +31.11 [17.43, 49.28] & 0.0005188 & 1.02 \\
Qwen3-VL-32B + Bayes & 65 & 60 (92.3) & 56 (86.2) & 6/2 & +6.15 [$-$0.71, 16.95] & 0.2891 & 0.00 \\
GPT-6.2 Astra + Bayes & 84 & 77 (91.7) & 64 (76.2) & 15/2 & +15.48 [8.97, 23.75] & 0.00235 & 0.00 \\
Qwen3-VL-8B GRPO-Full + Bayes & 76 & 69 (90.8) & 64 (84.2) & 7/2 & +6.58 [$-$0.51, 13.72] & 0.1797 & 0.00 \\
\bottomrule
\end{tabular*}\par\smallskip
\begin{tabular*}{\textwidth}{@{\extracolsep{\fill}}llrrrrrr@{}}
\toprule
\multicolumn{8}{@{}l}{\textbf{C. Frozen-dialogue terminal Fine interventions on NL-200 (NF4 same-backend control, $+$6.00\,m east shift)}} \\
Model & Arm & Orig.\ (\%) & Shift\ (\%) & Acc@5m\ (\%) & $\Delta$ (pp) & Med (m) & $\Delta E$ (m) \\
\midrule
Qwen3-VL-8B zero-shot & Hide-Fine & 0.00 & NA & 0.50 & $-$3.00 & 453.32 & 1.46 \\
Qwen3-VL-8B zero-shot & Perturb-Fine & 0.00 & 98.00 & 1.50 & $-$2.00 & 450.02 & 6.00 \\
SFT-Full-8B & Hide-Fine & 0.00 & NA & 12.50 & $-$1.50 & 54.15 & 0.00 \\
SFT-Full-8B & Perturb-Fine & 0.00 & 0.00 & 15.00 & +1.00 & 36.76 & 0.00 \\
GRPO-Full-8B & Hide-Fine & 0.00 & NA & 15.00 & +1.50 & 36.69 & 0.00 \\
GRPO-Full-8B & Perturb-Fine & 0.00 & 0.00 & 15.00 & +1.50 & 38.45 & 0.00 \\
\bottomrule
\end{tabular*}
\begin{tablenotes}[flushleft]\footnotesize
\item[] Exact-boundary queries ($d=R$) equal zero across all eight audited configurations. Rescued/Broken (R/B) counts discordant transitions sharing identical reported final cells (Panel~A: Cell vs.\ C2F) or shared correct cells (Panel~B). Panel~C reuses the frozen 200 dialogues under NF4 dual-quantized same-backend controls (Acc@5\,m: 3.50\%, 14.00\%, 13.50\%; original Fine copy: 94.00\%, 0.00\%, 0.00\%; median error: 531.87, 39.13, 46.09\,m) with greedy terminal decoding without a fixed seed. NA indicates that Hide-Fine supplies no shifted coordinate. Over the $n=175$ queries whose $+$6.00\,m shifted candidates remain within bounds, shifted copying and same-cell east shift $\Delta E$ are 97.71\% / 6.00\,m (zero-shot) vs.\ 0.00\% / 0.00\,m (SFT-Full) and 0.00\% / 0.00\,m (GRPO-Full). On S3DIS VAL, the full Fine coordinates yield 201/544 hits and Center yields 179/544. Tables~2 and~S1d use the original room-held-out gates.
\end{tablenotes}
\end{threeparttable}
\end{table}

\begin{table}[H]
\centering
\begin{threeparttable}
\caption{Matched-prior switch timing ($k=3$ vs.\ $k=0,5$) and real-posterior action divergence between $U_a$ and $I_a$.}
\label{tab:phase6a-switch}
\scriptsize\setlength{\tabcolsep}{2.2pt}\renewcommand{\arraystretch}{1.18}
\begin{tabular*}{\textwidth}{@{\extracolsep{\fill}}lrrrrrr@{}}
\toprule
Configuration & $N$ (clust.) & $k=3$ vs.\ $k=0$ [95\% CI] & $k=3$ vs.\ $k=5$ [95\% CI] & $p$ ($k=5$) & Turn 4 div.\ (R/B) & Turn 5 div.\ (R/B) \\
\midrule
KITTI TEST & 11,505 (3) & $-$0.63 [$-$0.81, $-$0.53] & +1.48 [1.26, 1.69] & $1.80\!\times\!10^{-8}$ & 72.3\% (401/311) & 78.3\% (335/222) \\
NPM TEST & 116 (29) & +4.31 [0.84, 8.62] & +1.72 [$-$1.72, 5.17] & 0.625 & 58.6\% (4/2) & 60.3\% (1/0) \\
nuScenes TEST & 7,403 (210) & +0.39 [$-$0.20, 1.02] & +0.42 [$-$0.01, 0.85] & 0.09081 & 51.6\% (150/102) & 61.8\% (105/90) \\
S3DIS VAL & 544 (68) & $-$0.55 [$-$4.04, 2.76] & +0.55 [$-$2.39, 3.31] & 0.7982 & 64.0\% (28/18) & 76.8\% (18/18) \\
S3DIS TEST & 542 (68) & $-$4.61 [$-$7.41, $-$1.84] & $-$0.18 [$-$2.58, 2.22] & 1 & 66.4\% (20/15) & 76.9\% (16/19) \\
PandaSet TEST & 2,000 (25) & +0.40 [$-$0.80, 1.60] & +0.35 [$-$0.45, 1.15] & 0.576 & 59.6\% (49/30) & 66.8\% (37/36) \\
Outdoor NL-200 & 200 (75) & $-$0.50 [$-$4.49, 10.52] & +2.50 [$-$6.57, 6.10] & 0.4244 & 62.0\% (8/6) & 65.0\% (7/5) \\
\bottomrule
\end{tabular*}
\begin{tablenotes}[flushleft]\footnotesize
\item[] All arms share the identical Val-Gated prior, interior node grid, likelihood channel, $T=5$ budget, and Bayes decoder. Turn 4 and Turn 5 columns give the percentage of queries where $\arg\max_a U_a \neq \arg\max_a I_a$ on the same posterior state, followed by immediate one-step hit transitions (Rescued/Broken). $p$ ($k=5$) is the two-sided exact query-level McNemar p-value; cluster CIs resample geographic units. Cluster CIs use domain-weighted geographic resampling (4,000 draws; Astra Direct's asymmetric [15.00, 38.51] CI reflects discrete domain clusters). KITTI spans 3 drives (exact drive-level $p=0.25$), so narrow bootstrap CIs reflect drive weight rather than cross-drive significance.
\end{tablenotes}
\end{threeparttable}
\end{table}

\begin{table}[H]
\centering
\begin{threeparttable}
\caption{Correlated human-error stress (severity 0.30): accuracy, cross-event pose misses, and same-event cell/pose calibration.}
\label{tab:phase6a-stress}
\scriptsize\setlength{\tabcolsep}{1.5pt}\renewcommand{\arraystretch}{1.18}
\begin{tabular*}{\textwidth}{@{\extracolsep{\fill}}llrrrrrrrr@{}}
\toprule
Configuration & Stress (0.30) & All (\%) & vs.\ St. & vs.\ EIG & $P(\mathrm{miss}_p\!\mid\!m\!\ge\!.9)$ & Cell ECE & $P(\mathrm{err}_c\!\mid\!m\!\ge\!.9)$ & Pose ECE & $P(\mathrm{miss}_p\!\mid\!V\!\ge\!.9)$ \\
\midrule
KITTI TEST & Persistent confusion & 64.45 & +3.91 & +1.50 & 27.93\% & 25.25 & 27.85\% & 15.11 & 20.95\% \\
KITTI TEST & Heading rotation & 68.42 & +7.88 & +1.89 & 22.23\% & 24.75 & 26.24\% & 12.16 & 13.75\% \\
KITTI TEST & Occluded unknown & 65.64 & +5.10 & +2.75 & 18.13\% & 30.47 & 33.33\% & 7.54 & 6.21\% \\
NPM TEST & Persistent confusion & 43.10 & +16.38 & +0.86 & 47.37\% & 17.27 & 31.58\% & 16.87 & 0.00\% \\
NPM TEST & Heading rotation & 51.72 & +25.00 & $-$0.86 & 31.82\% & 13.08 & 18.18\% & 12.78 & NA \\
NPM TEST & Occluded unknown & 37.93 & +11.21 & +1.72 & 52.94\% & 21.54 & 35.29\% & 13.81 & NA \\
nuScenes TEST & Persistent confusion & 52.02 & $-$0.49 & +0.28 & 31.06\% & 11.81 & 9.85\% & 8.39 & 20.80\% \\
nuScenes TEST & Heading rotation & 59.57 & +7.06 & +0.20 & 22.07\% & 10.07 & 7.97\% & 4.64 & 15.50\% \\
nuScenes TEST & Occluded unknown & 50.05 & $-$2.46 & +1.22 & 19.09\% & 18.96 & 13.57\% & 9.30 & 5.56\% \\
S3DIS VAL & Persistent confusion & 30.51 & $-$2.39 & +0.92 & 45.12\% & 19.70 & 9.76\% & 21.89 & 18.18\% \\
S3DIS VAL & Heading rotation & 35.85 & +2.94 & 0.00 & 38.69\% & 18.89 & 11.90\% & 18.25 & 0.00\% \\
S3DIS VAL & Occluded unknown & 34.38 & +1.47 & +4.60 & 44.03\% & 27.81 & 25.37\% & 12.28 & 0.00\% \\
S3DIS TEST & Persistent confusion & 34.13 & $-$5.35 & +2.77 & 50.58\% & 20.74 & 22.67\% & 23.18 & 6.25\% \\
S3DIS TEST & Heading rotation & 43.17 & +3.69 & +1.66 & 32.20\% & 17.79 & 15.82\% & 14.82 & 21.05\% \\
S3DIS TEST & Occluded unknown & 37.64 & $-$1.85 & +5.35 & 41.07\% & 29.83 & 29.17\% & 15.03 & 8.33\% \\
PandaSet TEST & Persistent confusion & 59.80 & +8.55 & +0.45 & 25.47\% & 9.47 & 8.64\% & 10.55 & 18.24\% \\
PandaSet TEST & Heading rotation & 64.70 & +13.45 & +0.55 & 19.02\% & 9.33 & 8.94\% & 7.01 & 9.43\% \\
PandaSet TEST & Occluded unknown & 55.15 & +3.90 & +0.60 & 19.64\% & 14.97 & 12.88\% & 7.46 & 4.65\% \\
\bottomrule
\end{tabular*}
\begin{tablenotes}[flushleft]\footnotesize
\item[] Fixed position noise (1.0\,m outdoors, 0.2\,m indoors) and 15\% landmark dropout; i.i.d.\ flips are replaced by persistent confusion, 180$^\circ$ heading rotation, or occluded-unknown replies at fixed decoder $\epsilon=0.10$. Columns vs.\ St.\ and vs.\ EIG give percentage-point differences; $\mathrm{miss}_p$ denotes pose miss and $\mathrm{err}_c$ denotes cell error. Calibration ECE uses 10 equal-width bins (in percentage points) across 66,330 C2F trajectories (paired with 66,330 Joint~EIG trajectories, 132,660 total): cell calibration pairs top-cell mass $m_{\max}$ with exact-cell correctness, whereas pose calibration pairs optimal ball mass $V(p_T)$ with Acc@$R$. NA indicates zero high-confidence queries. High-confidence denominators ($\ge 0.90$) are small on NPM ($m_{\max}$: $n\in\{17,19,22\}$; $V(p_T)$: $n\in\{0,1\}$) vs.\ KITTI ($m_{\max}$: $n\in\{4{,}204,5{,}674,5{,}807\}$; $V(p_T)$: $n\in\{1{,}916,3{,}155,3{,}681\}$, e.g., 661/3,155 = 20.95\% under persistent confusion).
\end{tablenotes}
\end{threeparttable}
\end{table}

\begin{table}[H]
\centering
\begin{threeparttable}
\caption{Separated latency regimes on outdoor NL-200 and zero-turn vs.\ five-turn S3DIS TEST benchmarks.}
\label{tab:phase6a-latency-s3dis}
\scriptsize\setlength{\tabcolsep}{4.0pt}\renewcommand{\arraystretch}{1.18}
\begin{tabular*}{\textwidth}{@{\extracolsep{\fill}}lrrrr@{}}
\toprule
\multicolumn{5}{@{}l}{\textbf{A. Question-selection latency separated by execution regime (ms/turn)}} \\
Method & CPU kernel & Batch-1 GPU & Batch-amortized GPU & Session-amortized API \\
\midrule
Cell & 0.02 & NA & NA & NA \\
Joint EIG ($k=5$) & 0.12 & NA & NA & NA \\
Learned-Q & 0.41 & NA & NA & NA \\
\textbf{Val-Gated C2F} & 1.56 & NA & NA & NA \\
Qwen3-VL-8B low-SFT & NA & 579.41 & NM & NA \\
Qwen3-VL-8B low-GRPO & NA & 598.06 & NM & NA \\
Qwen3-VL-8B SFT-Full & NA & 714.97 & NM & NA \\
Qwen3-VL-8B GRPO-Full & NA & 687.80 & NM & NA \\
InternVL3-8B & NA & NM & 372.05 & NA \\
Qwen3-VL-8B zero-shot & NA & NM & 433.80 & NA \\
Qwen3-VL-32B & NA & NM & 1688.75 & NA \\
GPT-6.2 Astra & NA & NA & NA & 214.78 \\
\bottomrule
\end{tabular*}\par\smallskip
\begin{tabular*}{\textwidth}{@{\extracolsep{\fill}}lrrrr@{}}
\toprule
\multicolumn{5}{@{}l}{\textbf{B. Independent S3DIS TEST ($n=542$, 210 off-center, Text2Loc++ SCAR)}} \\
Method & Turns & All hits / 542 (\%) & Off hits / 210 (\%) & Cell R@1 (\%) \\
\midrule
Static Center & 0 & 183/542 (33.76) & 0/210 (0.00) & 48.15 \\
Static Fine & 0 & 214/542 (39.48) & 37/210 (17.62) & 48.15 \\
Static Gated & 0 & 214/542 (39.48) & 37/210 (17.62) & 48.15 \\
Center-prior Joint EIG & 5 & 237/542 (43.73) & 57/210 (27.14) & 58.12 \\
\textbf{Val-Gated C2F} & 5 & 241/542 (44.46) & 67/210 (31.90) & 57.01 \\
\bottomrule
\end{tabular*}
\begin{tablenotes}[flushleft]\footnotesize
\item[] NM denotes a GPU batch regime without a timing measurement. NA denotes a different execution backend. CPU kernels time question selection with precomputed geometry. The final CPU coordinate decision takes 0.023, 0.082, 0.111, 0.129\,ms per query for Cell, EIG, Learned-Q, and C2F, respectively. GPU times include retries at the observed batch size (adapters: 1, Qwen-32B: 4, other open models: 8 or 12). API time divides session display-to-submit wall time by batch size and includes tool overhead. Upstream retrieval is excluded. One-time CPU map and initial-weight precomputation from in-memory candidates averages 34.41\,ms (median 36.19\,ms, 95th percentile 50.84\,ms) per NL-200 query. S3DIS TEST Val-Gated C2F vs.\ Static Gated yields +4.98\,pp overall ($p=0.0414$) and +14.29\,pp off-center (95\% room-cluster CI [7.39, 20.91], McNemar $p=0.000135$).
\end{tablenotes}
\end{threeparttable}
\end{table}

\clearpage
\setlength{\intextsep}{6pt}
\section{Human Replies to Adaptive Questions}
\label{supp:human}

\paragraph{Task.}
Readers used an offline browser interface with bilingual instructions and an overhead map centered on the observer. Each of five questions concerned the nearest landmark of a specified class. Readers chose \emph{yes}, \emph{no} or \emph{unknown}. The policy used the reply to select the next question. The task measures reasoning from a supplied map. It excludes speech recognition and live street perception.

\paragraph{Assignment.}
The Core contains eight queries in each of five outdoor strata defined by domain and center offset. Within each stratum, four queries use policy order AB and four use BA. Readers completed the two policies in separate passes, with the query order changed in the second pass.

P0 completed the Core and two additional disjoint sets with the same stratification. Each external reader (P1--P4) completed ten Core queries under both policies, one AB and one BA per stratum. Together they covered the Core once. The resulting 120 distinct queries yield 160 within-reader pairs, 320 policy episodes and 1,600 replies. Each Core query contributes a pair from P0 and a pair from one external reader. The external set is part of the pooled sample.

\paragraph{Masking and replay.}
The offline page contained anonymous query handles and adaptive question trees. We found no explicit policy, method, internal query ID or oracle-answer field in the HTML or embedded JSON. We reconstructed the schedule from the original Core manifest and decoded the separately stored policy key. Before applying each recorded reply, we checked that the planner selected the displayed question. We scored each final prediction in the official map frame at 5\,m.

The interface hid policy labels from readers. Handles linked repeated views, and someone with the internal hashing procedure and query inventory could recover an ID. Readers could also infer the offset from the displayed boundaries of the true cell. The policy received only the selected answer. These checks do not establish analyst masking, independent authentication of identities or absence of recognition across passes.

\par\smallskip\noindent
\begin{minipage}[c]{.535\linewidth}
\paragraph{Paired localization.}
The table reports hits. SG and SF denote the static gated and static Fine baselines. W and L count pairs where only C2F or only EIG hits, respectively. A two-sided exact McNemar test conditions on these discordant pairs. C2F gains \pSevenPoolDelta~pp in the pool ($p=\pSevenPoolP$) and \pSevenExtDelta~pp externally ($p=\pSevenExtP$). Neither difference reaches the 0.05 level.

Resampling geographic units within domains gives 95\% intervals of [\pSevenPoolLo, \pSevenPoolHi] and [\pSevenExtLo, \pSevenExtHi] pp, respectively (4,000 draws, paired policies, fixed readers). All three discordant external pairs favor C2F. Resampling them cannot produce a loss, so the positive lower bound is conditional on the observed units. Repeated readers and queries limit independence and preclude inference about a wider population of speakers.
\end{minipage}\hfill
\begin{minipage}[c]{.442\linewidth}
\centering\footnotesize\setlength{\tabcolsep}{3pt}
\begin{tabular}{@{}lrrrrrr@{}}\toprule
Set & Pairs & C2F & EIG & SG/SF & W/L & $p$\\\midrule
Pooled & 160 & 88 & 84 & 54/58 & 7/3 & 0.344\\
External Core & 40 & 19 & 16 & 12/13 & 3/0 & 0.250\\
P0 on Core & 40 & 21 & 20 & 12/13 & 1/0 & 1.000\\
P0 & 120 & 69 & 68 & 42/45 & 4/3 & 1.000\\
P1 & 10 & 4 & 3 & 3/4 & 1/0 & 1.000\\
P2 & 10 & 8 & 7 & 3/3 & 1/0 & 1.000\\
P3 & 10 & 3 & 3 & 3/3 & 0/0 & 1.000\\
P4 & 10 & 4 & 3 & 3/3 & 1/0 & 1.000\\
\bottomrule\end{tabular}

\end{minipage}\par

\par\smallskip\noindent
\begin{minipage}[c]{.535\linewidth}
\paragraph{Answer accuracy and confidence.}
For both policies combined, Direction and Distance count exact matches to the noiseless geometric answer out of all questions of that type. For C2F, we compare maximum cell mass with cell correctness and maximum five-meter ball mass with five-meter hits. Expected calibration error (ECE) averages the absolute gap between confidence and accuracy across ten equal-width bins, weighted by bin counts and expressed in percentage points. Miss counts position errors among predictions with cell confidence at least 0.90. Rates are \pSevenPoolHigh\% in the pool and \pSevenExtHigh\% externally. Each external reader contributes just ten C2F episodes, so individual estimates are descriptive.
\end{minipage}\hfill
\begin{minipage}[c]{.442\linewidth}
\centering\footnotesize\setlength{\tabcolsep}{2.5pt}
\begin{tabular}{@{}lrrrrr@{}}\toprule
Set & Dir. & Dist. & Cell & Pose & Miss\\\midrule
Pooled & 942/978 & 578/622 & 25.24 & 9.27 & 12/47\\
External Core & 219/248 & 121/152 & 36.23 & 16.89 & 5/11\\
P0 on Core & 247/250 & 143/150 & 35.05 & 13.89 & 3/11\\
P0 & 723/730 & 457/470 & 21.57 & 8.16 & 7/36\\
P1 & 63/69 & 29/31 & 49.82 & 19.35 & 1/1\\
P2 & 63/63 & 36/37 & 30.02 & 23.03 & 0/5\\
P3 & 51/62 & 26/38 & 44.59 & 38.38 & 1/2\\
P4 & 42/54 & 30/46 & 41.07 & 28.76 & 3/3\\
\bottomrule\end{tabular}

\end{minipage}\par

\par\smallskip\noindent
\begin{minipage}[c]{.535\linewidth}
\paragraph{Agreement on the Core.}
For each query and policy we match P0 to the assigned external reader. Of 400 answer opportunities per rater, we first compare replies to questions that occurred on both paths, even if they occurred at different turns. The stricter comparison also requires the same turn index. The last two rows compare the final hit indicators by policy. Cohen's $\kappa$ uses the two observed marginal label distributions. The four external readers cover disjoint items, so we can compare their combined responses with P0 but cannot measure agreement among them.
\end{minipage}\hfill
\begin{minipage}[c]{.442\linewidth}
\centering\footnotesize\setlength{\tabcolsep}{3pt}
\begin{tabular}{@{}lrrrr@{}}\toprule
Agreement target & Agree & Total & \% & $\kappa$\\\midrule
Shared questions & 305 & 348 & 87.6 & 0.807\\
Same question and turn & 278 & 318 & 87.4 & 0.804\\
C2F pose hit & 38 & 40 & 95.0 & 0.900\\
EIG pose hit & 36 & 40 & 90.0 & 0.800\\
\bottomrule\end{tabular}

\end{minipage}\par

P0 supplied three quarters of the pairs and matched the oracle more often than the external readers even on the Core. Earlier replies affect which questions follow, so restricting agreement to shared questions can favor easier cases. The convenience sample, unequal workloads, repeated scenes and possible learning across passes limit generalization. \EthicsFull

\clearpage
\begingroup
\setlength{\intextsep}{3.0pt}
\captionsetup[table]{skip=2pt}
\setlength{\aboverulesep}{1.4pt}
\setlength{\belowrulesep}{1.6pt}
\section{Sensitivity to the Scoring Radius}\label{supp:oral-radii}
We rescore fixed predictions at five radii on one representative TEST ranking per domain. Each active policy asks five questions. C2F and EIG share a validation-selected prior and decoder. The planner and final decoder always use the original task radius. Only the evaluation threshold changes.

The empirical CDF gives the percentage of all queries within each radius. A prediction in a different map frame has error $+\infty$ for the all-query median and misses at every finite radius. The within-frame median excludes these cases. Each paired comparison counts a rescue when only C2F hits and a break when only the baseline hits. Net equals rescues minus breaks.

The effect depends on the requested precision. On KITTI, C2F gains 345 hits over EIG at 3\,m and 170 at 5\,m. On nuScenes, C2F loses 650 hits to the static baseline at 1\,m but gains 961 at 5\,m. These changes arise from rescoring the same coordinates.
\begin{table}[H]\centering
\caption{KITTI TEST. Fixed-prediction accuracy and paired changes at five scoring radii ($n=11,505$).}
\label{tab:oral-radii-kitti}
\scriptsize\renewcommand{\arraystretch}{.93}\setlength{\tabcolsep}{4pt}
\begin{tabular*}{\textwidth}{@{\extracolsep{\fill}}lrrrrrrr@{}}\toprule
 & \multicolumn{4}{c}{Empirical CDF (\%)} & \multicolumn{3}{c}{C2F vs. baseline (rescued / broken / net)} \\
\cmidrule(lr){2-5}\cmidrule(lr){6-8}
Radius (m) & Static & Cell-only & EIG & C2F & Static & Cell-only & EIG \\
\midrule
1 & 7.12 & 2.65 & 9.79 & 10.28 & 1,041 / 677 / +364 & 1,154 / 276 / +878 & 512 / 455 / +57 \\
2 & 21.69 & 9.62 & 30.15 & 32.09 & 2,507 / 1,310 / +1,197 & 3,226 / 641 / +2,585 & 1,186 / 963 / +223 \\
3 & 37.81 & 20.59 & 51.47 & 54.47 & 3,080 / 1,163 / +1,917 & 4,653 / 755 / +3,898 & 1,166 / 821 / +345 \\
5 & 60.54 & 50.40 & 75.62 & 77.10 & 2,470 / 565 / +1,905 & 3,608 / 537 / +3,071 & 538 / 368 / +170 \\
10 & 75.93 & 79.25 & 86.01 & 86.60 & 1,487 / 260 / +1,227 & 1,166 / 321 / +845 & 223 / 155 / +68 \\
\midrule
Median (m) & 3.93 & 4.98 & 2.94 & 2.78 & \multicolumn{3}{c}{} \\
Within-frame median (m) & 3.61 & 4.85 & 2.83 & 2.70 & \multicolumn{3}{c}{} \\
Within-frame queries & 10,642 & 10,967 & 11,057 & 11,072 & \multicolumn{3}{c}{} \\
\bottomrule\end{tabular*}\end{table}

\begin{table}[H]\centering
\caption{NPM TEST. Fixed-prediction accuracy and paired changes at five scoring radii ($n=116$).}
\label{tab:oral-radii-npm}
\scriptsize\renewcommand{\arraystretch}{.93}\setlength{\tabcolsep}{4pt}
\begin{tabular*}{\textwidth}{@{\extracolsep{\fill}}lrrrrrrr@{}}\toprule
 & \multicolumn{4}{c}{Empirical CDF (\%)} & \multicolumn{3}{c}{C2F vs. baseline (rescued / broken / net)} \\
\cmidrule(lr){2-5}\cmidrule(lr){6-8}
Radius (m) & Static & Cell-only & EIG & C2F & Static & Cell-only & EIG \\
\midrule
1 & 7.76 & 0.00 & 6.03 & 7.76 & 7 / 7 / +0 & 9 / 0 / +9 & 4 / 2 / +2 \\
2 & 22.41 & 0.00 & 14.66 & 21.55 & 18 / 19 / -1 & 25 / 0 / +25 & 13 / 5 / +8 \\
3 & 24.14 & 0.00 & 47.41 & 48.28 & 35 / 7 / +28 & 56 / 0 / +56 & 6 / 5 / +1 \\
5 & 26.72 & 0.00 & 53.45 & 55.17 & 39 / 6 / +33 & 64 / 0 / +64 & 3 / 1 / +2 \\
10 & 37.93 & 56.90 & 62.07 & 64.66 & 40 / 9 / +31 & 14 / 5 / +9 & 4 / 1 / +3 \\
\midrule
Median (m) & 21.54 & 5.66 & 4.11 & 3.40 & \multicolumn{3}{c}{} \\
Within-frame median (m) & 21.54 & 5.66 & 4.11 & 3.40 & \multicolumn{3}{c}{} \\
Within-frame queries & 116 & 116 & 116 & 116 & \multicolumn{3}{c}{} \\
\bottomrule\end{tabular*}\end{table}

\begin{table}[H]\centering
\caption{nuScenes TEST. Fixed-prediction accuracy and paired changes at five scoring radii ($n=7,403$).}
\label{tab:oral-radii-nuscenes}
\scriptsize\renewcommand{\arraystretch}{.93}\setlength{\tabcolsep}{4pt}
\begin{tabular*}{\textwidth}{@{\extracolsep{\fill}}lrrrrrrr@{}}\toprule
 & \multicolumn{4}{c}{Empirical CDF (\%)} & \multicolumn{3}{c}{C2F vs. baseline (rescued / broken / net)} \\
\cmidrule(lr){2-5}\cmidrule(lr){6-8}
Radius (m) & Static & Cell-only & EIG & C2F & Static & Cell-only & EIG \\
\midrule
1 & 22.76 & 28.22 & 13.83 & 13.98 & 448 / 1,098 / -650 & 299 / 1,353 / -1,054 & 207 / 196 / +11 \\
2 & 26.64 & 32.70 & 26.22 & 26.50 & 1,100 / 1,110 / -10 & 899 / 1,358 / -459 & 344 / 323 / +21 \\
3 & 34.26 & 41.12 & 46.74 & 47.01 & 1,581 / 637 / +944 & 1,179 / 743 / +436 & 303 / 283 / +20 \\
5 & 52.51 & 62.62 & 65.07 & 65.49 & 1,388 / 427 / +961 & 706 / 494 / +212 & 173 / 142 / +31 \\
10 & 60.49 & 72.35 & 72.85 & 73.09 & 1,169 / 236 / +933 & 386 / 331 / +55 & 109 / 91 / +18 \\
\midrule
Median (m) & 4.69 & 3.81 & 3.32 & 3.28 & \multicolumn{3}{c}{} \\
Within-frame median (m) & 2.80 & 2.66 & 2.73 & 2.73 & \multicolumn{3}{c}{} \\
Within-frame queries & 4,837 & 5,665 & 5,663 & 5,681 & \multicolumn{3}{c}{} \\
\bottomrule\end{tabular*}\end{table}

\begin{table}[H]\centering
\caption{S3DIS TEST. Fixed-prediction accuracy and paired changes at five scoring radii ($n=542$).}
\label{tab:oral-radii-s3dis}
\scriptsize\renewcommand{\arraystretch}{.93}\setlength{\tabcolsep}{4pt}
\begin{tabular*}{\textwidth}{@{\extracolsep{\fill}}lrrrrrrr@{}}\toprule
 & \multicolumn{4}{c}{Empirical CDF (\%)} & \multicolumn{3}{c}{C2F vs. baseline (rescued / broken / net)} \\
\cmidrule(lr){2-5}\cmidrule(lr){6-8}
Radius (m) & Static & Cell-only & EIG & C2F & Static & Cell-only & EIG \\
\midrule
0.5 & 22.32 & 12.36 & 12.92 & 13.84 & 53 / 99 / -46 & 69 / 61 / +8 & 24 / 19 / +5 \\
1 & 34.50 & 24.54 & 34.87 & 34.69 & 84 / 83 / +1 & 113 / 58 / +55 & 27 / 28 / -1 \\
1.5 & 39.48 & 35.61 & 44.65 & 44.46 & 95 / 68 / +27 & 96 / 48 / +48 & 24 / 25 / -1 \\
2 & 41.51 & 40.96 & 49.26 & 49.82 & 95 / 50 / +45 & 90 / 42 / +48 & 19 / 16 / +3 \\
5 & 45.94 & 47.42 & 55.17 & 54.80 & 99 / 51 / +48 & 83 / 43 / +40 & 14 / 16 / -2 \\
\midrule
Median (m) & $+\infty$ & $+\infty$ & 2.09 & 2.06 & \multicolumn{3}{c}{} \\
Within-frame median (m) & 0.55 & 1.02 & 0.85 & 0.84 & \multicolumn{3}{c}{} \\
Within-frame queries & 261 & 269 & 310 & 307 & \multicolumn{3}{c}{} \\
\bottomrule\end{tabular*}\end{table}

\begin{table}[H]\centering
\caption{PandaSet TEST. Fixed-prediction accuracy and paired changes at five scoring radii ($n=2,000$).}
\label{tab:oral-radii-pandaset}
\scriptsize\renewcommand{\arraystretch}{.93}\setlength{\tabcolsep}{4pt}
\begin{tabular*}{\textwidth}{@{\extracolsep{\fill}}lrrrrrrr@{}}\toprule
 & \multicolumn{4}{c}{Empirical CDF (\%)} & \multicolumn{3}{c}{C2F vs. baseline (rescued / broken / net)} \\
\cmidrule(lr){2-5}\cmidrule(lr){6-8}
Radius (m) & Static & Cell-only & EIG & C2F & Static & Cell-only & EIG \\
\midrule
1 & 13.85 & 19.30 & 8.95 & 9.45 & 142 / 230 / -88 & 119 / 316 / -197 & 55 / 45 / +10 \\
2 & 26.85 & 35.35 & 29.65 & 30.90 & 339 / 258 / +81 & 265 / 354 / -89 & 130 / 105 / +25 \\
3 & 35.15 & 45.85 & 51.40 & 52.50 & 504 / 157 / +347 & 326 / 193 / +133 & 111 / 89 / +22 \\
5 & 51.25 & 67.95 & 69.65 & 70.00 & 469 / 94 / +375 & 167 / 126 / +41 & 61 / 54 / +7 \\
10 & 58.65 & 77.70 & 78.90 & 79.60 & 482 / 63 / +419 & 121 / 83 / +38 & 42 / 28 / +14 \\
\midrule
Median (m) & 4.74 & 3.30 & 2.89 & 2.79 & \multicolumn{3}{c}{} \\
Within-frame median (m) & 3.22 & 2.89 & 2.70 & 2.69 & \multicolumn{3}{c}{} \\
Within-frame queries & 1,491 & 1,787 & 1,801 & 1,804 & \multicolumn{3}{c}{} \\
\bottomrule\end{tabular*}\end{table}
\endgroup

\clearpage
\begingroup
\setlength{\floatsep}{4pt}
\setlength{\textfloatsep}{4pt}
\setlength{\intextsep}{4pt}
\section{Which Predictions Should a System Retain?}\label{sec:oral-risk}
We rank the same five-turn C2F predictions by two scores. The maximum cell mass $m_{\max}$ measures confidence in the reported cell. The maximum ball mass $V(p_T)$ measures confidence in a hit at the predicted position. We replay the representative rankings with 15\% landmark dropout and 10\% independent reply errors. Every position and cell hit indicator matches the archive. The four outdoor TEST splits use $R=5$\,m. S3DIS VAL and the independent S3DIS TEST run use $R=1.5$\,m. The human sample contains 160 C2F dialogues on 120 distinct outdoor queries.

\begin{figure}[H]
\centering
\includegraphics[width=.92\linewidth]{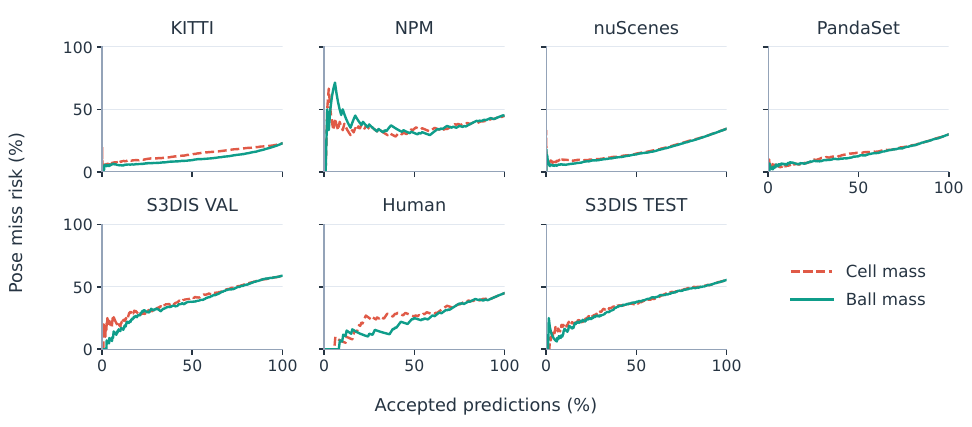}
\caption{Fraction of accepted predictions outside the hit radius as coverage increases. At full coverage both rankings accept every pose.}\label{fig:oral-risk}
\end{figure}

\noindent For coverage $c$, retain the $k=\lceil cn\rceil$ highest scores. Risk $r_k$ is the fraction of misses among these predictions, averaged over uniform orderings of ties. Discrete AURC equals $n^{-1}\sum_{k=1}^{n}r_k$. Excess AURC subtracts the minimum for the observed outcomes, attained when every hit precedes every miss~\citep{geifman2019}. A threshold for a new population requires separate validation.

\begin{table}[H]
\centering\footnotesize\setlength{\tabcolsep}{3.5pt}
\caption{Cell / ball confidence rankings. AURC and excess AURC are unitless; pose risks are percentages. On the \pSevenExtN{} external C2F dialogues, AURC was \pSevenExtAurcCell{} / \pSevenExtAurcBall{}.}\label{tab:oral-selective}
\begin{tabular*}{\textwidth}{@{\extracolsep{\fill}}lrrrrrrrr@{}}
\toprule
 & & & & \multicolumn{5}{c}{Pose miss risk at coverage (\%)}\\
\cmidrule(l){5-9}
Split & $n$ & AURC & Excess & 50 & 70 & 80 & 90 & 100\\
\midrule
KITTI & 11,505 & 0.141/0.106 & 0.113/0.077 & 14.0/9.4 & 17.3/12.5 & 19.1/14.7 & 20.4/18.0 & 22.9/22.9 \\
NPM & 116 & 0.359/0.379 & 0.237/0.257 & 34.5/31.0 & 36.6/35.4 & 38.7/37.6 & 41.0/41.9 & 44.8/44.8 \\
nuScenes & 7,403 & 0.170/0.160 & 0.102/0.092 & 14.6/14.0 & 20.9/20.4 & 25.1/24.6 & 29.3/29.3 & 34.5/34.5 \\
PandaSet & 2,000 & 0.149/0.141 & 0.099/0.091 & 15.0/12.5 & 18.1/17.9 & 21.3/21.1 & 25.3/25.1 & 30.0/30.0 \\
S3DIS VAL & 544 & 0.401/0.376 & 0.177/0.152 & 41.2/37.9 & 48.0/47.8 & 52.5/51.8 & 56.1/56.3 & 58.8/58.8 \\
Human & 160 & 0.272/0.235 & 0.149/0.112 & 26.2/25.0 & 33.9/32.1 & 39.1/38.3 & 40.3/39.6 & 45.0/45.0 \\
S3DIS TEST & 542 & 0.362/0.354 & 0.166/0.158 & 36.9/38.0 & 45.8/45.3 & 49.3/48.6 & 51.4/51.4 & 55.5/55.5 \\
\bottomrule

\end{tabular*}
\end{table}

\noindent Absolute and relative reductions use unrounded risks, $100(r_{\rm cell}-r_{\rm ball})$ and $100(r_{\rm cell}-r_{\rm ball})/r_{\rm cell}$. At 70\% human coverage, cell and ball rankings retain 38 and 36 misses among 112 predictions. Ball mass lowers AURC on four of five representative splits. On NPM the curves cross and cell mass has lower integrated risk~\citep{traub2024}.
\endgroup
\begin{table}[H]
\centering\footnotesize\setlength{\tabcolsep}{5pt}
\caption{Pose-risk reduction from switching the acceptance score to ball mass. Positive values favor ball mass.}\label{tab:oral-reductions}
\begin{tabular*}{\textwidth}{@{\extracolsep{\fill}}lrrrrr@{}}
\toprule
 & \multicolumn{5}{c}{Reduction in pose miss risk at equal coverage (pp / relative \%)}\\
\cmidrule(l){2-6}
Split & 50\% & 70\% & 80\% & 90\% & 100\%\\
\midrule
KITTI & +4.59/+32.8 & +4.88/+28.1 & +4.36/+22.9 & +2.39/+11.7 & +0.00/+0.0 \\
NPM & +3.45/+10.0 & +1.22/+3.3 & +1.08/+2.8 & -0.95/-2.3 & +0.00/+0.0 \\
nuScenes & +0.59/+4.1 & +0.48/+2.3 & +0.49/+2.0 & +0.06/+0.2 & +0.00/+0.0 \\
PandaSet & +2.50/+16.7 & +0.21/+1.2 & +0.25/+1.2 & +0.17/+0.7 & +0.00/+0.0 \\
S3DIS VAL & +3.31/+8.0 & +0.26/+0.5 & +0.69/+1.3 & -0.20/-0.4 & +0.00/+0.0 \\
Human & +1.25/+4.8 & +1.79/+5.3 & +0.78/+2.0 & +0.69/+1.7 & +0.00/+0.0 \\
S3DIS TEST & -1.11/-3.0 & +0.53/+1.1 & +0.69/+1.4 & +0.00/+0.0 & +0.00/+0.0 \\
\bottomrule

\end{tabular*}
\end{table}

\clearpage
\linespread{1.085}\small\setlength{\parskip}{5pt}
\setlength{\intextsep}{9pt}
\renewcommand{\arraystretch}{1.18}
\section{Sources of C2F Errors}\label{sec:oral-fail}
We score the final position in the official map frame and classify only the misses. First we check whether the annotated source cell appears among the top 20 candidates. When it does, we distinguish queries where the reported cell is wrong from those where the correct cell still yields a position error above 5\,m. Percentages use the number of misses in each column.

\begin{table}[H]
\centering\footnotesize\setlength{\tabcolsep}{3pt}
\caption{Five-turn pose failures by reported cell. External is a subset of Human.}\label{tab:oral-funnel}
\begin{tabular*}{\textwidth}{@{\extracolsep{\fill}}lrrr@{}}
\toprule
 & NL-200 & Human & External\\
\midrule
Evaluated & 200 & 160 & 40\\
Pose misses & 86 & 72 & 21\\
\midrule
Source absent & 31 (36\%) & 29 (40\%) & 9 (43\%)\\
Wrong cell & 48 (56\%) & 39 (54\%) & 12 (57\%)\\
Correct cell & 7 (8\%) & 4 (6\%) & 0 (0\%)\\
\bottomrule
\end{tabular*}
\end{table}

\paragraph{Two cell identifiers.}
The reported cell maximizes marginal posterior probability. The coordinate decoder instead selects a grid node whose scoring ball may cover parts of several adjacent cells. The node's cell supplies the transformation to world coordinates. These two cell identifiers differ on 124 of 200 NL-200 queries. Of 114 hits, 21 report the wrong cell and 79 use a node from a cell other than the source. Grouping misses by the node's cell would give 31, 50 and 5 in table order. The pooled and external counts remain unchanged under either grouping.

\paragraph{Human replies and errors.}
For each of five turns, we compare the reader's reply with the noiseless geometric answer to the question on that path. At least one mismatch occurs in 20/72 pooled C2F misses (27.8\%) and 8/88 hits (9.1\%). Counts by failure category are 10/29, 10/39 and 0/4. In the external subset the respective rates are 14/21 among misses (66.7\%) and 5/19 among hits (26.3\%). Seven of nine source-absent failures and seven of twelve wrong-cell failures include a mismatch. A reply error can coincide with a missing source cell. These counts alone cannot identify which caused the miss.

\section{Matching the Planner's Inputs and the Decoder}
\label{app:scar}
\paragraph{Giving the planner the same scene summary.}
Summary-C2F reads the candidate IDs, rounded priors, side lengths, local Fine offsets, landmark rows and question menu displayed to the VLMs. The menu contains \scarMinMenu{}--\scarMaxMenu{} actions and reaches the maximum on \scarFullMenuCount{} episodes. Each category has a count and one displayed coordinate. The likelihood uses that coordinate, and only visible landmarks constrain clearance. Each candidate has a separate local frame. A fixed lookup matches the displayed footprint and class vocabulary to training signatures to recover the validation gate and spatial scale. All selected calibrations agree with the full planner's.

\paragraph{Holding the questions fixed.}
Summary-C2F selects three questions by information gain and two by expected hit-mass gain, receiving one simulator reply after each selection. We decode the resulting dialogue twice. The summary decoder stays in local frames until the scorer converts its output to a world coordinate. The full decoder has aligned frames, all retained instances, the corresponding feasible nodes and unrounded values. This comparison changes several aspects of map representation together.

\paragraph{Reading the paired comparisons.}
Table~\ref{tab:summary-parity} counts gains and losses of the named summary condition relative to each reference. We resample geographic units within domains at fixed domain weights. Two-sided exact McNemar tests use discordant queries without multiplicity adjustment. The three successive gains sum to the end-to-end change, but each depends on substitution order. In the lower panel, the questions and replies stay fixed for each model. The Direct reference measures the effect of Bayesian decoding on the displayed summary. The Full reference measures the difference between summary and full geometry, including frame alignment.

\clearpage
\begin{table}[H]
\centering\footnotesize
\caption{Decoder comparisons on NL-200. Summary-C2F reaches \scarSummaryAcc\% All and \scarSummaryOff\% Off with full geometry, and \scarLocalAcc\% and \scarLocalOff\% with summary geometry. On frozen GRPO-Full trajectories, summary-only Bayes scores \scarGrpoFrozenAllHits/\scarGrpoFrozenAllN{} (\scarGrpoFrozenAllAcc\%) All and \scarGrpoFrozenOffHits/\scarGrpoFrozenOffN{} (\scarGrpoFrozenOffAcc\%) Off. On Astra it scores \scarAstraFrozenAllHits/\scarAstraFrozenAllN{} (\scarAstraFrozenAllAcc\%) and \scarAstraFrozenOffHits/\scarAstraFrozenOffN{} (\scarAstraFrozenOffAcc\%), respectively.}
\label{tab:summary-parity}
\begin{tabular*}{\textwidth}{@{\extracolsep{\fill}}llrrrrr@{}}
\toprule
Decoder & Reference & Split & Rescued & Broken & $\Delta$ pp [95\% CI] & $p$ \\
\midrule
Shared & GRPO-Full + Bayes & All & \scarSharedGrpoAllRescued{} & \scarSharedGrpoAllBroken{} & $\scarSharedGrpoAllDelta{}$ [$\scarSharedGrpoAllLo{}$, $\scarSharedGrpoAllHi{}$] & \scarSharedGrpoAllP{} \\
Shared & GRPO-Full + Bayes & Off & \scarSharedGrpoOffRescued{} & \scarSharedGrpoOffBroken{} & $\scarSharedGrpoOffDelta{}$ [$\scarSharedGrpoOffLo{}$, $\scarSharedGrpoOffHi{}$] & \scarSharedGrpoOffP{} \\
Shared & Astra + Bayes & All & \scarSharedAstraAllRescued{} & \scarSharedAstraAllBroken{} & $\scarSharedAstraAllDelta{}$ [$\scarSharedAstraAllLo{}$, $\scarSharedAstraAllHi{}$] & \scarSharedAstraAllP{} \\
Shared & Astra + Bayes & Off & \scarSharedAstraOffRescued{} & \scarSharedAstraOffBroken{} & $\scarSharedAstraOffDelta{}$ [$\scarSharedAstraOffLo{}$, $\scarSharedAstraOffHi{}$] & \scarSharedAstraOffP{} \\
Shared & Full-grid C2F & All & \scarSharedFullAllRescued{} & \scarSharedFullAllBroken{} & $\scarSharedFullAllDelta{}$ [$\scarSharedFullAllLo{}$, $\scarSharedFullAllHi{}$] & \scarSharedFullAllP{} \\
Shared & Full-grid C2F & Off & \scarSharedFullOffRescued{} & \scarSharedFullOffBroken{} & $\scarSharedFullOffDelta{}$ [$\scarSharedFullOffLo{}$, $\scarSharedFullOffHi{}$] & \scarSharedFullOffP{} \\
\midrule
Summary & GRPO-Full + Bayes & All & \scarSummaryGrpoAllRescued{} & \scarSummaryGrpoAllBroken{} & $\scarSummaryGrpoAllDelta{}$ [$\scarSummaryGrpoAllLo{}$, $\scarSummaryGrpoAllHi{}$] & \scarSummaryGrpoAllP{} \\
Summary & GRPO-Full + Bayes & Off & \scarSummaryGrpoOffRescued{} & \scarSummaryGrpoOffBroken{} & $\scarSummaryGrpoOffDelta{}$ [$\scarSummaryGrpoOffLo{}$, $\scarSummaryGrpoOffHi{}$] & \scarSummaryGrpoOffP{} \\
Summary & Astra + Bayes & All & \scarSummaryAstraAllRescued{} & \scarSummaryAstraAllBroken{} & $\scarSummaryAstraAllDelta{}$ [$\scarSummaryAstraAllLo{}$, $\scarSummaryAstraAllHi{}$] & \scarSummaryAstraAllP{} \\
Summary & Astra + Bayes & Off & \scarSummaryAstraOffRescued{} & \scarSummaryAstraOffBroken{} & $\scarSummaryAstraOffDelta{}$ [$\scarSummaryAstraOffLo{}$, $\scarSummaryAstraOffHi{}$] & \scarSummaryAstraOffP{} \\
Summary & Full-grid C2F & All & \scarSummaryFullAllRescued{} & \scarSummaryFullAllBroken{} & $\scarSummaryFullAllDelta{}$ [$\scarSummaryFullAllLo{}$, $\scarSummaryFullAllHi{}$] & \scarSummaryFullAllP{} \\
Summary & Full-grid C2F & Off & \scarSummaryFullOffRescued{} & \scarSummaryFullOffBroken{} & $\scarSummaryFullOffDelta{}$ [$\scarSummaryFullOffLo{}$, $\scarSummaryFullOffHi{}$] & \scarSummaryFullOffP{} \\
\midrule
\multicolumn{7}{l}{\textit{Fixed VLM trajectories: summary-only Bayes relative to each endpoint decoder}} \\
GRPO-Full summary & Direct & All & \scarGrpoFrozenDirectAllRescued{} & \scarGrpoFrozenDirectAllBroken{} & $\scarGrpoFrozenDirectAllDelta{}$ [$\scarGrpoFrozenDirectAllLo{}$, $\scarGrpoFrozenDirectAllHi{}$] & $\scarGrpoFrozenDirectAllP{}$ \\
GRPO-Full summary & Direct & Off & \scarGrpoFrozenDirectOffRescued{} & \scarGrpoFrozenDirectOffBroken{} & $\scarGrpoFrozenDirectOffDelta{}$ [$\scarGrpoFrozenDirectOffLo{}$, $\scarGrpoFrozenDirectOffHi{}$] & $\scarGrpoFrozenDirectOffP{}$ \\
GRPO-Full summary & Full & All & \scarGrpoFrozenFullAllRescued{} & \scarGrpoFrozenFullAllBroken{} & $\scarGrpoFrozenFullAllDelta{}$ [$\scarGrpoFrozenFullAllLo{}$, $\scarGrpoFrozenFullAllHi{}$] & $\scarGrpoFrozenFullAllP{}$ \\
GRPO-Full summary & Full & Off & \scarGrpoFrozenFullOffRescued{} & \scarGrpoFrozenFullOffBroken{} & $\scarGrpoFrozenFullOffDelta{}$ [$\scarGrpoFrozenFullOffLo{}$, $\scarGrpoFrozenFullOffHi{}$] & $\scarGrpoFrozenFullOffP{}$ \\
Astra summary & Direct & All & \scarAstraFrozenDirectAllRescued{} & \scarAstraFrozenDirectAllBroken{} & $\scarAstraFrozenDirectAllDelta{}$ [$\scarAstraFrozenDirectAllLo{}$, $\scarAstraFrozenDirectAllHi{}$] & $\scarAstraFrozenDirectAllP{}$ \\
Astra summary & Direct & Off & \scarAstraFrozenDirectOffRescued{} & \scarAstraFrozenDirectOffBroken{} & $\scarAstraFrozenDirectOffDelta{}$ [$\scarAstraFrozenDirectOffLo{}$, $\scarAstraFrozenDirectOffHi{}$] & $\scarAstraFrozenDirectOffP{}$ \\
Astra summary & Full & All & \scarAstraFrozenFullAllRescued{} & \scarAstraFrozenFullAllBroken{} & $\scarAstraFrozenFullAllDelta{}$ [$\scarAstraFrozenFullAllLo{}$, $\scarAstraFrozenFullAllHi{}$] & $\scarAstraFrozenFullAllP{}$ \\
Astra summary & Full & Off & \scarAstraFrozenFullOffRescued{} & \scarAstraFrozenFullOffBroken{} & $\scarAstraFrozenFullOffDelta{}$ [$\scarAstraFrozenFullOffLo{}$, $\scarAstraFrozenFullOffHi{}$] & $\scarAstraFrozenFullOffP{}$ \\
\bottomrule
\end{tabular*}
\end{table}

\subsection{Learning to Select Questions Under a Shared Decoder}
\label{sec:learner-families}
We reconstruct the Learned-Q teacher trajectories on each training split. At a given state, all learners receive the same candidate actions and features describing the posterior and dialogue history. Logistic regression, random forests and histogram gradient boosting predict a binary label for each available action indicating whether the teacher chose it. The archived MLP uses a listwise loss and the checkpoint selected on validation data.

At evaluation, each learner selects its own five questions, so later states can differ. All use the same Bayesian update and terminal coordinate rule. Across the four prespecified families in Table~\ref{tab:learner-families}, overall accuracy ranges from \LearnerMinAll\% to \LearnerMaxAll\%. Learned-Q corrects \LearnerMlpRescued{} C2F misses and loses \LearnerMlpBroken{} C2F hits.

\begin{table}[H]\centering
\caption{Question learners under a shared posterior and decoder on NL-200. Rescued and broken count queries on which the learner alone or native C2F alone hits, respectively.}
\label{tab:learner-families}
\small
\begin{tabular*}{\textwidth}{@{\extracolsep{\fill}}lrrrr@{}}
\toprule
Question policy & All (\%) & Off (\%) & Rescued & Broken \\
\midrule
Logistic regression & \LearnerLogisticAll & \LearnerLogisticOff & \LearnerLogisticRescued & \LearnerLogisticBroken \\
Random forest & \LearnerForestAll & \LearnerForestOff & \LearnerForestRescued & \LearnerForestBroken \\
Histogram gradient boosting & \LearnerBoostedAll & \LearnerBoostedOff & \LearnerBoostedRescued & \LearnerBoostedBroken \\
Listwise MLP (Learned-Q) & \LearnerMlpAll & \LearnerMlpOff & \LearnerMlpRescued & \LearnerMlpBroken \\
\midrule
Native C2F & \LearnerGateAll & \LearnerGateOff & --- & --- \\
\bottomrule
\end{tabular*}
\end{table}

\clearpage
\renewcommand{\arraystretch}{1.11}
\section{Paired Comparisons of Priors, Questions and Decoders}

Changing the prior and changing the question objective answer different experimental questions. With the C2F rule fixed, the validation-selected prior improves accuracy over the center prior by \contrastKittiPrior~pp on KITTI and \contrastNpmPrior~pp on NPM. With the prior and decoder fixed, switching from EIG to C2F changes accuracy by 1.48 and 1.72~pp, respectively.

The final panel isolates the decoder by replaying identical dialogues. Returning the center of the cell selected after five C2F questions gives \contrastcenterBase\% on NL-200. Choosing the coordinate with the most posterior mass within five meters gives \contrastcenterBall\%. The Cell policy in the upper panel asks its own questions, so its score need not equal the fixed-dialogue center baseline.
\begin{table}[H]\centering\small
\caption{Changing the spatial prior and the question rule has different effects across domains. The final panel holds the question--answer transcript fixed to measure the decoder contribution on NL-200.}\label{tab:module-contrasts}
\begin{tabular*}{\textwidth}{@{\extracolsep{\fill}}lrrrrrrr@{}}\toprule
 & Prior & \multicolumn{4}{c}{Endpoint hit rate (\%)} & \multicolumn{2}{c}{Cell and C2F agree} \\
\cmidrule(lr){3-6}\cmidrule(lr){7-8}
Cohort & $\Delta$ (pp) & Zero & Cell & EIG & C2F & $n$ & R/B (net) \\\midrule
KITTI & \contrastKittiPrior & \contrastKittiZero & \contrastKittiCell & \contrastKittiEig & \contrastKittiCtwof & \contrastKittiSame & \contrastKittiPair \\
NPM & \contrastNpmPrior & \contrastNpmZero & \contrastNpmCell & \contrastNpmEig & \contrastNpmCtwof & \contrastNpmSame & \contrastNpmPair \\
nuScenes & \contrastNuPrior & \contrastNuZero & \contrastNuCell & \contrastNuEig & \contrastNuCtwof & \contrastNuSame & \contrastNuPair \\
S3DIS & \contrastIndoorPrior & \contrastIndoorZero & \contrastIndoorCell & \contrastIndoorEig & \contrastIndoorCtwof & \contrastIndoorSame & \contrastIndoorPair \\
PandaSet & \contrastPandaPrior & \contrastPandaZero & \contrastPandaCell & \contrastPandaEig & \contrastPandaCtwof & \contrastPandaSame & \contrastPandaPair \\
NL-200 & \contrastNlPrior & \contrastNlZero & \contrastNlCell & \contrastNlEig & \contrastNlCtwof & \contrastNlSame & \contrastNlPair \\
KITTI (\contrastStrictRadius\,m) & -- & \contrastStrictZero & \contrastStrictCell & \contrastStrictEig & \contrastStrictCtwof & -- & -- \\
\midrule\multicolumn{8}{@{}l}{\textbf{Decoder interventions on identical NL-200 dialogues}}\\
\multicolumn{3}{@{}l}{Question policy} & \multicolumn{2}{c}{Reference (\%)} & Ball (\%) & \multicolumn{2}{c}{Rescued/broken}\\
\multicolumn{3}{@{}l}{GRPO-Full} & \multicolumn{2}{c}{Direct \contrastGRPOBase} & \contrastGRPOBall & \multicolumn{2}{c}{\contrastGRPOPair}\\
\multicolumn{3}{@{}l}{Astra} & \multicolumn{2}{c}{Direct \contrastAstraBase} & \contrastAstraBall & \multicolumn{2}{c}{\contrastAstraPair}\\
\multicolumn{3}{@{}l}{C2F} & \multicolumn{2}{c}{Cell center \contrastcenterBase} & \contrastcenterBall & \multicolumn{2}{c}{\contrastcenterPair}\\
\bottomrule\end{tabular*}
\par\smallskip\begin{minipage}{\textwidth}\footnotesize The five domain rows use the representative TEST rankings. Prior is Val-Gated minus Center-only for the same five-turn C2F rule. Zero is static gated on the five domains and the initial C2F Bayes decision on NL-200. Cell asks five questions and returns a cell center. EIG and C2F share the prior, grid and Bayes-ball decoder. The two rightmost columns give the number of equal reported marginal cell IDs, and rescues/breaks (net) for C2F versus Cell on those queries. Their dialogues may differ. The default radii are 5\,m outdoors and 1.5\,m on S3DIS. At \contrastStrictRadius\,m the frozen KITTI EIG and C2F endpoints score \contrastStrictEig\% and \contrastStrictCtwof\% (\contrastStrictRescued{} rescued, \contrastStrictBroken{} broken). In the decoder panel, the C2F reference returns the center of its reported marginal cell. Ball selects the highest-mass pose ball, which can overlap adjacent cells. Dashes mark contrasts without a matched record for that cohort and radius.\end{minipage}\end{table}
\begin{figure}[H]\centering\includegraphics[width=\textwidth]{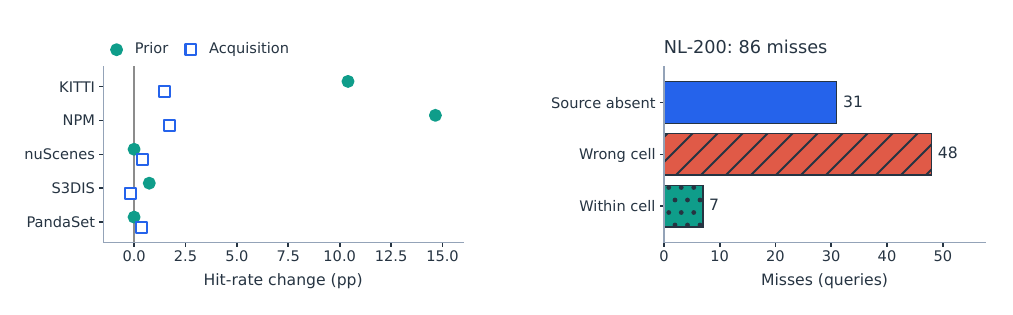}
\caption{Left, accuracy changes on matched representative TEST cohorts. The prior contrast holds the C2F rule fixed, and the acquisition contrast holds the Val-Gated prior and decoder fixed. Right, counts of C2F metric misses on NL-200 by source availability and reported marginal cell. Of the \contrastCorrectN{} correctly reported cells, \contrastCorrectHits{} yield a metric hit.}\label{fig:module-contrasts}\end{figure}